\newif\iffarstyle
\farstyletrue
\iffarstyle
\documentclass{styles/far/amazonfar}
\else
\documentclass{article}
\fi
\usepackage{amsmath}
\usepackage{amssymb}
\usepackage{bm} %
\usepackage{enotez}
\usepackage{graphicx}
\usepackage{booktabs}
\usepackage{subcaption}
\usepackage[table]{xcolor}
\usepackage{tikz}
\usepackage{xspace}
\usepackage{tocloft}

\usetikzlibrary{arrows.meta}

\makeatletter
\providecommand*\@endnotemark{\textsuperscript{\@theenmark}}
\makeatother

\iffarstyle
\usepackage{environ}
\makeatletter
\RenewEnviron{abstract}{\global\let\far@abstract\BODY}
\titleformat{\paragraph}[runin]
  {\sffamily\bfseries\normalsize\color{farink}}{}{}{}
\makeatother
\setlist{beginpenalty=10000}
\else
\usepackage[colorlinks]{hyperref}
\hypersetup{
  citecolor=green!45!black,
  linkcolor=red!60!black,
  urlcolor=blue!60!black,
}
\usepackage{cleveref}

\makeatletter
\renewcommand{\paragraph}{%
  \@startsection{paragraph}{4}%
  {\z@}{-0.5em}{-0.5em}%
  {\normalfont\normalsize\bfseries}%
}
\makeatother
\fi

\crefname{figure}{Figure}{Figures}
\crefname{subfigure}{Figure}{Figures}

\newcommand{\notzeroshot}[1]{\cellcolor{gray!10}\textcolor{gray!95}{#1}}
\newcommand{\notzeroshottext}[1]{\colorbox{gray!10}{\textcolor{gray!95}{#1}}}

\newcommand{\na}{--\xspace}

\newcommand{\camAligned}{\ensuremath{*}}          %
\newcommand{\noPose}{\ensuremath{\dagger}}        %
\newcommand{\depthRange}{\ensuremath{\P}}         %
\newcommand{\dataSubset}{\ensuremath{\diamond}} %

\makeatletter
\DeclareRobustCommand\onedot{\futurelet\@let@token\@onedot}
\def\@onedot{\ifx\@let@token.\else.\null\fi\xspace}
\def\eg{\emph{e.g}\onedot} 
\def\ie{\emph{i.e}\onedot} 
 
 \def\vs{\emph{vs}\onedot}

\makeatother

\DeclareMathAlphabet{\mathcmcal}{OMS}{cmsy}{m}{n}
\newcommand{\JFmetric}{\ensuremath{\mathcmcal{J}\&\mathcmcal{F}}\xspace}

\title{FAR-1: a robotics-native omni-model}
\author{FAR Technical Staff}
\date{December 4, 2026}

\begin{document}

\iffarstyle
\begin{abstract}
We introduce FAR-1, a state-of-the-art foundation model for robotics and physical intelligence.
FAR-1 is an autoregressive any-to-any model that natively supports text, images, depth maps, segmentation masks, and robot actions.
It achieves state-of-the-art performance across many perception and understanding capabilities critical to robotics, and across a range of compute settings, from real-time to multimodal reasoning.
Among perception tasks, FAR-1 outperforms specialist models like SAM 3 and DepthAnything3, and is competitive with frontier models like GPT-6 Astra, Gemini 4 Carbon, and Claude Fable 5.2 at a lower compute budget.
On visual understanding, embodied reasoning and visual grounding, FAR-1 significantly outperforms the VLM backbones of popular robot manipulation and navigation policies, and also outperforms open-weight VLMs with similar per-token compute.
We also demonstrate that FAR-1 can perform visual generation for world modeling applications without hurting its perception or understanding capabilities.
We motivate FAR-1's design and showcase it as a powerful base model for a wide range of robotic capabilities, to be explored in future work.
\end{abstract}

\maketitle
\else
\maketitle
\begin{abstract}
We introduce FAR-1, a state-of-the-art foundation model for robotics and physical intelligence.
FAR-1 is an autoregressive any-to-any model that natively supports text, images, depth maps, segmentation masks, and robot actions.
It achieves state-of-the-art performance across many perception and understanding capabilities critical to robotics, and across a range of compute settings, from real-time to multimodal reasoning.
Among perception tasks, FAR-1 outperforms specialist models like SAM 3 and DepthAnything3, and is competitive with frontier models like GPT-6 Astra, Gemini 4 Carbon, and Claude Fable 5.2 at a lower compute budget.
On visual understanding, embodied reasoning and visual grounding, FAR-1 significantly outperforms the VLM backbones of popular robot manipulation and navigation policies, and also outperforms open-weight VLMs with similar per-token compute.
We also demonstrate that FAR-1 can perform visual generation for world modeling applications without hurting its perception or understanding capabilities.
We motivate FAR-1's design and showcase it as a powerful base model for a wide range of robotic capabilities, to be explored in future work.
\end{abstract}

\fi

\tableofcontents
\clearpage

\section{Introduction}%
\label{sec:introduction}

Robots need to understand the physical world through many lenses, including object recognition, scene geometry, temporal understanding, and natural language.
They also need to synthesize these capabilities in a cohesive way to make decisions about how to act.
In recent years, foundation models have set new records across various perception capabilities by training on large amounts of data.
These models can generalize to open-world inputs, but many are still specialized to a single task.
For example, SAM 3 can perform segmentation with arbitrary images and text prompts, but lacks geometric understanding~\citep{carion2026sam3}.
FoundationStereo excels at depth estimation for any rectified stereo pair, but cannot do monocular or many-view reconstruction~\citep{wen25foundationstereo:}.
Vision-language models (VLMs) excel at open-ended text-based understanding and reasoning tasks, but even the latest frontier models have not yet solved perception---as we will investigate in this work, they still struggle with dense perception tasks requiring spatial or geometric understanding~\citep{rasheed2026frontiervision}.

We believe that robotics requires a generalist model that can excel at all perception capabilities.
This model should be able to leverage disparate capabilities in a unified, cohesive way, in order to enable complex reasoning and emergent behaviors.
We also believe that this generalist model should excel at both visual generation and understanding, as this allows us to leverage large-scale, rich-but-unstructured training data that encompasses the edge cases of the real world.
However, additional capabilities compete for limited model capacity and can lead to worse performance on all of them~\citep{wu25janus:}, and generalist models usually underperform their specialized counterparts on individual tasks. This tension makes building a performant and truly generalist model difficult.

In this work, we introduce FAR-1, a single natively-multimodal foundation model for robotics and physical AI that demonstrates the feasibility of the generalist approach.
We showcase FAR-1's capabilities across a broad suite of perception and visual understanding tasks; as we will show in subsequent work, FAR-1 can be leveraged for state-of-the-art performance in robotic applications like navigation and manipulation.
FAR-1 significantly outperforms existing generalist models like Vision Banana~\citep{gabeur26image}, and rivals or surpasses best-in-class specialist models like SAM 3~\citep{carion2026sam3}, DepthAnything3 (DA3)~\citep{lin25depth}, and FoundationStereo~\cite{wen25foundationstereo:} on their respective benchmarks.
On perception benchmarks, FAR-1 achieves performance similar to or better than frontier VLMs like GPT-6 Astra, Claude Fable 5.2, and Gemini 4 Carbon, with considerably less compute.
It also outperforms the VLM backbones of popular robot manipulation and navigation policies, as well as open-weight VLMs with similar per-token compute.

Some of our key results are:
\begin{itemize}
\item FAR-1 establishes a new state of the art for open-vocabulary instance segmentation, outperforming SAM 3 and frontier VLMs.
It is competitive with SAM 3 on video segmentation and tracking tasks, where frontier models fall short, and is competitive with frontier models on reasoning segmentation, where SAM 3 struggles.

\item FAR-1 achieves state-of-the-art performance on depth estimation with a simplified formulation that unifies the monocular, stereo, multi-view, and dynamic-scene paradigms.
It sets a new state of the art on any-view depth estimation.
It significantly outperforms other geometric foundation models on rectified stereo, and is competitive with FoundationStereo and Fast-FoundationStereo despite its generalized formulation.
It is also competitive on monocular depth estimation.
FAR-1 outperforms frontier VLMs across all settings of depth estimation. 

\item FAR-1 is competitive with other geometric foundation models on camera pose estimation, excelling at metric-scale reconstruction and on dynamic scenes.
Frontier VLMs are among the best approaches when tools and coding are allowed, but underperform on their own.

\item FAR-1 significantly outperforms the VLMs most commonly used in robot manipulation and navigation policies at general-purpose visual understanding, embodied reasoning and visual grounding.
In addition, it outperforms open-weight VLMs with similar or higher per-token compute, and stays competitive with those that use about 10$\times$ as much.

\item FAR-1 is best-in-class at trading off intelligence and effort across a range of capabilities.
On the perception benchmarks we studied, it is significantly cheaper than frontier models for similar or better performance.

\item FAR-1 can be trained to perform visual generation for world modeling without harming its perception or understanding capabilities.
This can be accomplished using high-bit-rate discrete tokens.
\end{itemize}

\begin{figure}[t!]
\centering
\begin{subfigure}{0.52\textwidth}
\centering
\includegraphics[width=\linewidth]{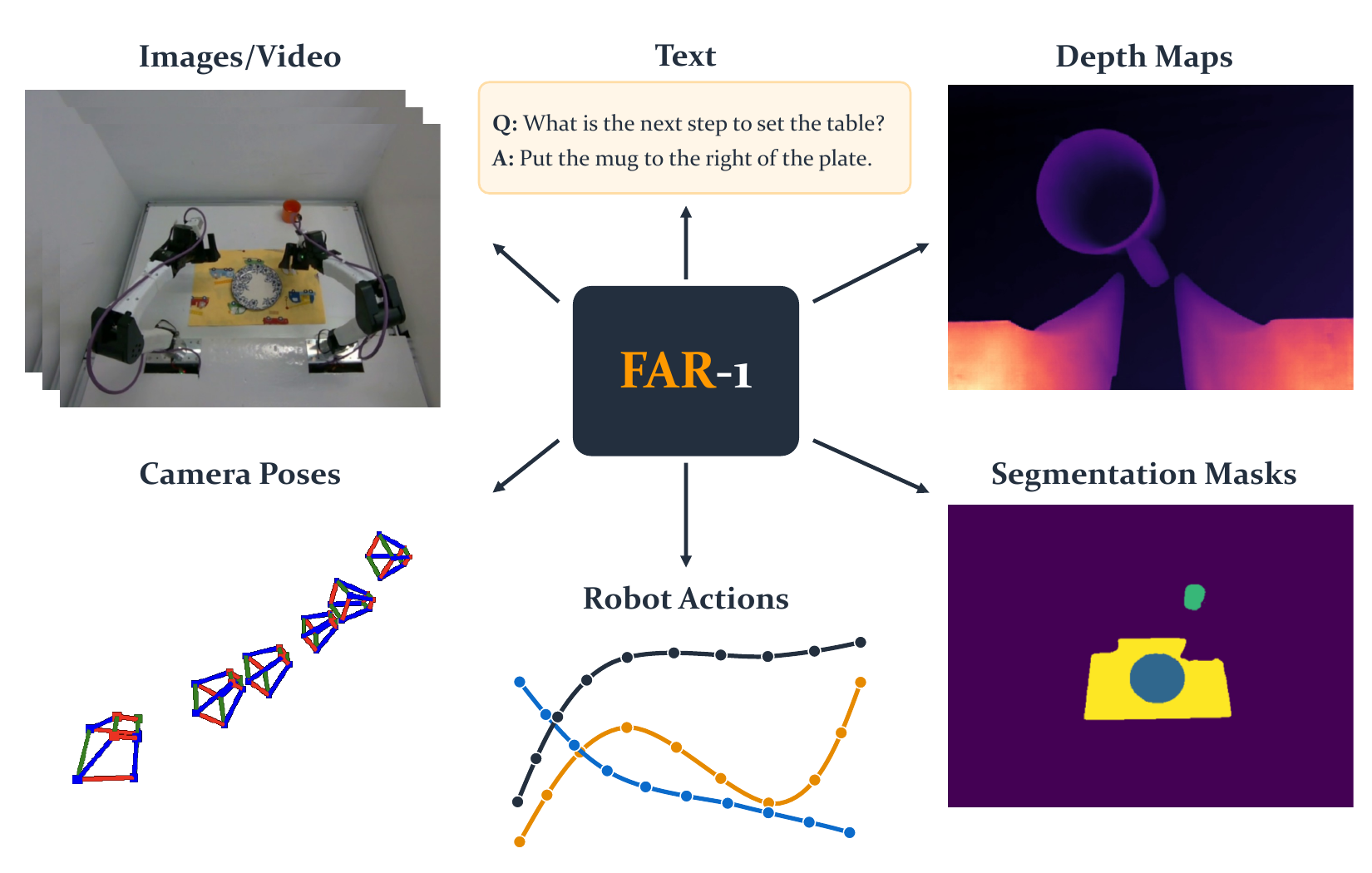}
\end{subfigure}
\hfill
\begin{subfigure}{0.475\textwidth}
\centering
\includegraphics[width=\linewidth]{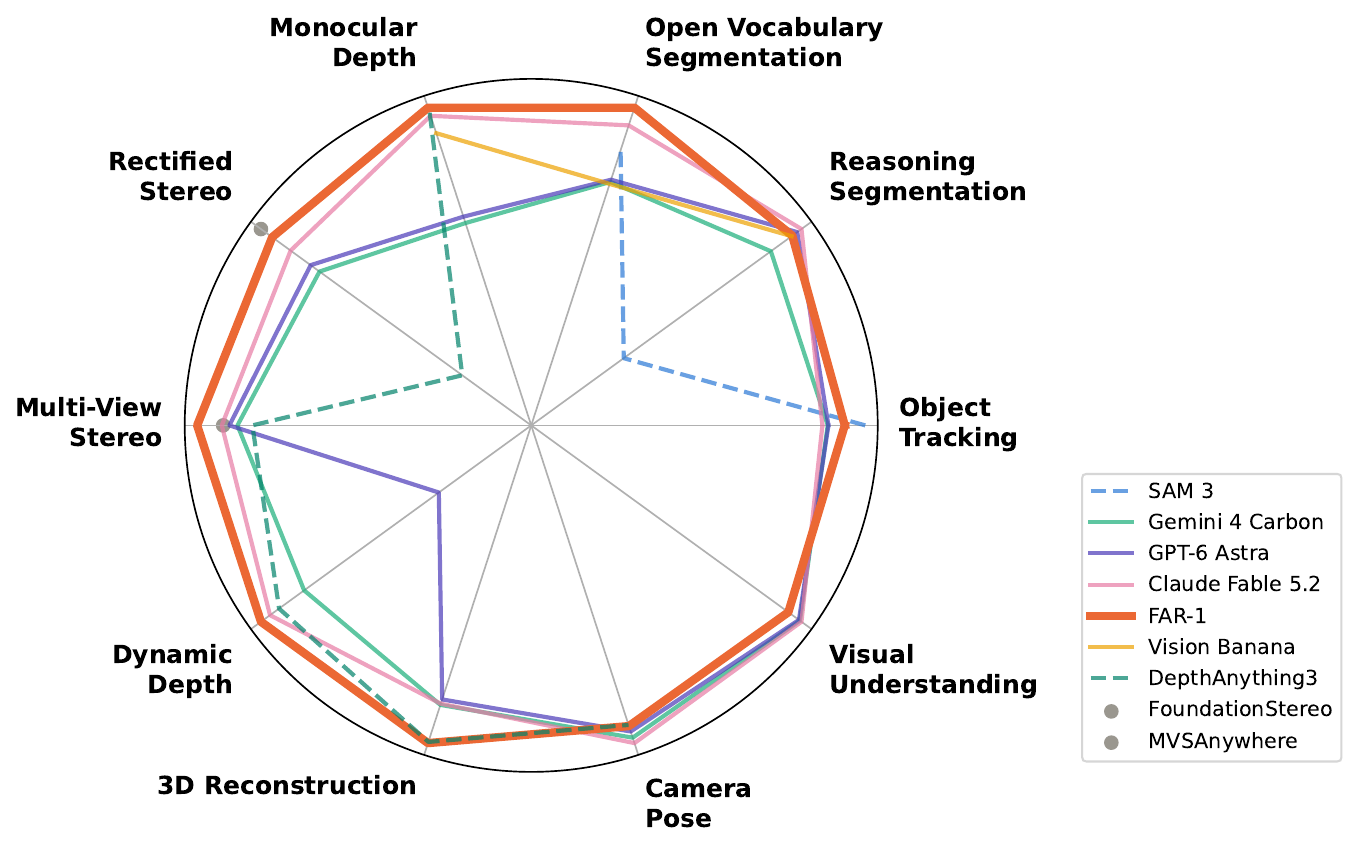}
\end{subfigure}
\caption{
FAR-1 supports any-to-any autoregressive prediction for many modalities, including text,  RGB images/video, depth maps, segmentation masks, camera poses, and robot actions.
It is a strong generalist that performs well across a broad range of capabilities, competitive with or surpassing both specialist models and frontier VLMs.
\protect\endnote{Images from \href{https://abc.bot/}{ABC-130k}~\citep{abc2026} (\href{https://www.apache.org/licenses/LICENSE-2.0.txt}{Apache 2.0})}
}%
\label{fig:overview}
\end{figure}

\section{The FAR-1 Model}%
\label{sec:architectures}

\newcommand{\encvis}{\Phi}
\newcommand{\encdpt}{\Phi_\text{depth}}
\newcommand{\encmsk}{\Phi_\text{mask}}

\newcommand{\dec}{\Psi_0}
\newcommand{\decvis}{\Psi}
\newcommand{\decdpt}{\Psi_\text{depth}}
\newcommand{\decmsk}{\Psi_\text{mask}}

\newcommand{\headvis}{\tilde \Psi}
\newcommand{\headdpt}{\tilde \Psi_\text{depth}}
\newcommand{\headmsk}{\tilde \Psi_\text{mask}}

\newcommand{\Fvis}{F}
\newcommand{\Fdpt}{F_\text{depth}}
\newcommand{\Fmsk}{F_\text{mask}}

\newcommand{\Fvisappr}{{\hat F}}
\newcommand{\Fdptappr}{{\hat F}_\text{depth}}
\newcommand{\Fmskappr}{{\hat F}_\text{mask}}

\newcommand{\Fvisbar}{{\bar F}}

\newcommand{\quantvis}{\mathcal{Q}}
\newcommand{\quantdpt}{\mathcal{Q}_\text{depth}}
\newcommand{\quantmsk}{\mathcal{Q}_\text{mask}}
\newcommand{\dequantvis}{\mathcal{Q}^\dagger}
\newcommand{\dequantdpt}{\mathcal{Q}^\dagger_\text{depth}}
\newcommand{\dequantmsk}{\mathcal{Q}^\dagger_\text{mask}}
\newcommand{\Qvis}{Q}
\newcommand{\Qdpt}{Q_\text{depth}}
\newcommand{\Qmsk}{Q_\text{mask}}

\newcommand{\promptins}{\Pi}
\newcommand{\promptsem}{\Gamma}

\newcommand{\predgeom}{\mathcal{G}}

\newcommand{\psize}{p}
\newcommand{\predseg}{\mathcal{S}}

FAR-1 is an autoregressive any-to-any model with 62B parameters.
Besides the core 60B mixture-of-experts (MoE) Transformer, it also includes a 1B-parameter vision encoder, a learned discrete codebook, and a collection of vision decoders totaling 1B parameters.
This design was motivated by two key considerations:

\paragraph{First-class multimodal support:}

FAR-1 explicitly supports several modalities, including text, RGB, depth maps, segmentation masks, and robot actions.
Its discrete vocabulary is split among these modalities, and the model is trained for any-to-any generation.
See \cref{fig:overview} for an illustration of the different modalities.

\paragraph{Scalable intelligence \vs effort tradeoff:}

\begin{figure}[t!]
\centering
\includegraphics[width=\linewidth]{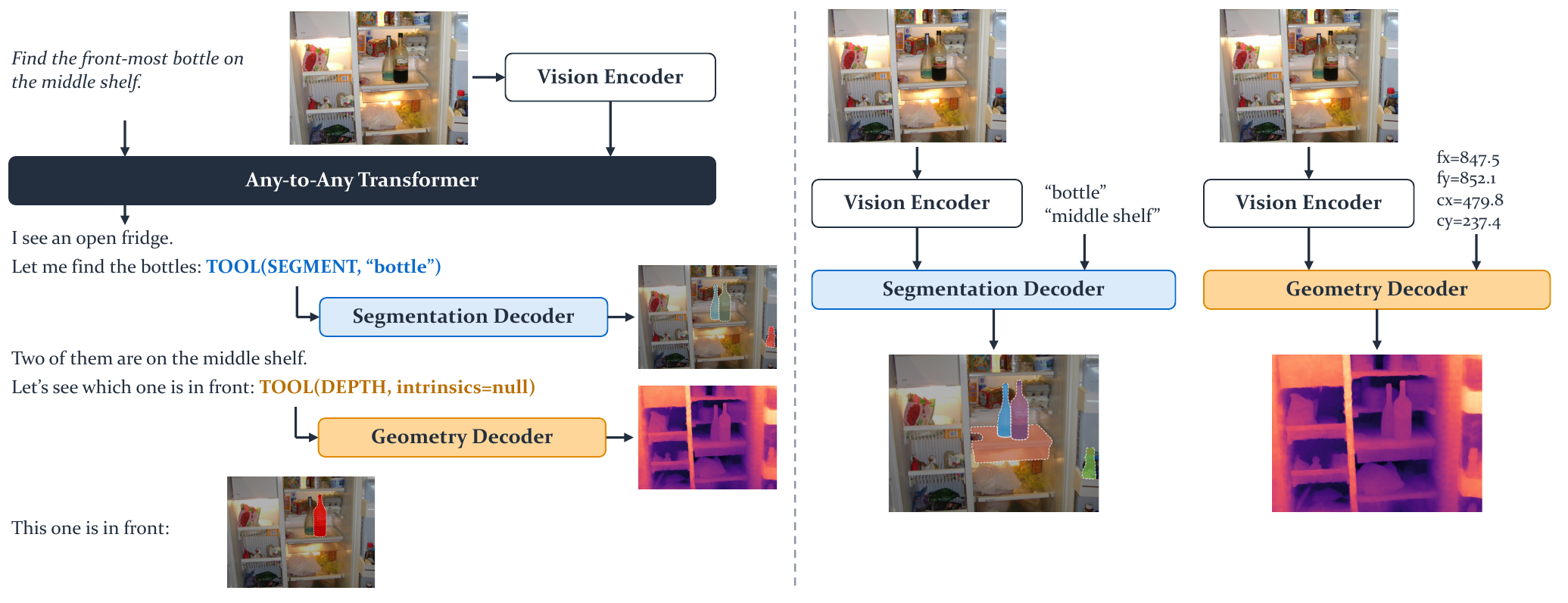}
\caption{
FAR-1 supports flexible inference for different latency or compute budgets, as illustrated here for segmentation.
As seen on the left, it can call its own vision decoders as tools to perform complex multimodal reasoning.
As shown on the right, the vision decoders can also be used standalone for faster inference in edge settings or when less effort is required.
\endnote{Images (modified: cropped) from MS-COCO~\citep{lin14microsoft} (\href{https://creativecommons.org/licenses/by/4.0/}{CC BY 4.0})}
}%
\label{fig:thinking_vs_non_thinking}
\end{figure}

The model supports flexible use depending on the FLOPS and latency requirements of its deployment configuration.
For latency-sensitive or FLOPS-limited use cases, FAR-1 can perform a subset of tasks with only the vision encoder and decoders.
In this regime, it uses compute comparable to that of specialist models like SAM 3 or DepthAnything3.
When more effort is required for open-ended, complex tasks, the full model can perform multimodal reasoning (\eg, with thinking and tool calls) similar to frontier VLMs.
When thinking, FAR-1's own vision decoders can be invoked as tools (in addition to external tools).
See \cref{fig:thinking_vs_non_thinking} for an illustration of these two inference modes.

The rest of this section describes each component in turn.
\Cref{sec:vision_encoder} introduces the vision encoder, which maps images and videos to continuous patch features.
\Cref{sec:moe_transformer} describes the any-to-any Transformer at the core of the model.
Finally, \cref{sec:vision_decoders} presents the vision decoders for images, segmentation, geometry, and text, which can run directly on the encoder features or be called as tools by the MoE Transformer.
We describe the model concisely and highlight significant design decisions, referring the reader to the appendix for more technical details (\cref{sec:technical_details}).

\subsection{Vision Encoder}%
\label{sec:vision_encoder}

FAR-1 processes input images with a vision encoder, which develops the rich feature representation needed for all downstream tasks.
The vision encoder can accept a single image, multiview images (captured simultaneously by multiple cameras), a video stream (several frames captured by the same, potentially moving camera), or multiview video (several frames captured by multiple, potentially moving cameras).

The encoder is a Vision Transformer (ViT)~\citep{dosovitskiy21an-image} based on the ViT-g architecture (1.1B parameters total).
Given $T$ frames of shape $H \times W$, each frame is divided into $\psize \times \psize$ patches and processed into a feature map $F \in \mathbb{R}^{T\times D\times \frac{H}{\psize}\times\frac{W}{\psize}}$.
To combine information across frames, the ViT blocks alternate between per-frame attention and multi-frame attention~\citep{wang25vggt}.
This allows the model to be aware of different frames in a permutation-equivariant manner, without introducing new layers or weights.
The attention pattern can be changed at inference time to support different operating modes: global attention, where all tokens of all frames attend to each other, which is equivariant to frame permutations; frame-causal attention, where each frame attends to itself and to previous frames, which is thus sensitive to the frame order in streaming applications; or per-frame attention, to process the images independently.

The network accepts inputs with any resolution and aspect ratio as long as their height and width are multiples of the patch size.
This is implemented efficiently using the variable-length attention kernels of FlashAttention, which operate on packed sequences without padding~\citep{dao24flashattention-2:}.

Instead of a single learnable class token across multiple frames, we prepend a learnable register to each frame~\citep{darcet24vision}.
The input value of this token is identical for all frames; frames are distinguished only by the attention pattern.
We found that this leads to significantly better generalization to sequences longer than those seen during training.
We use a 2D axial sinusoidal embedding that is added to each input patch.

\subsection{Any-to-Any MoE Transformer}%
\label{sec:moe_transformer}

The core of FAR-1 is a 60B MoE multimodal any-to-any Transformer.
It autoregressively predicts discrete tokens representing multiple modalities, including text, RGB, depth maps, segmentation masks, and robot actions.

FAR-1 is fully discrete instead of using the popular Transfusion-style approach~\citep{zhou25transfusion:, deng2025emergingpropertiesunifiedmultimodal}.
A fully discrete model is conceptually and practically simpler; for example, there is no need for specialized attention kernels like FlexAttention~\citep{dong2024flexattention}.
We believe that a more unified representation will ultimately lead to better generalization and more synergy between generation and understanding, and we explore this in \cref{sec:joint_gen_und}.

We use a split codebook with different token ranges for each modality, as this enables inference optimizations such as structured generation that are critical for RL and model serving.

In naive implementations, vocabulary sizes are typically limited to 18 bits (vocabulary size 262144) or fewer so that they fit in a standard LM head, which can pose a significant information bottleneck compared to understanding-only models that use continuous features without a bottleneck.
We address this by scaling up the bit rate of the RGB codebook, up to a vocabulary size of $2^{64}$, and predicting these tokens with a masked bit modeling (MBM) head~\citep{yu2026autoregressive}.
As more bits are used, performance gradually approaches that of using our vision encoder's continuous features directly, while the discrete tokens also enable visual generation.
See \cref{sec:high_bit_rate} for more details.
The MBM loss is only used for the high-bit-rate RGB tokens; other modalities use ordinary cross-entropy loss.

We train the RGB codebook on top of features from our vision encoder using Binary Spherical Quantization (BSQ;~\cite{zhao25image}).
The segmentation mask and depth map codebooks use 14 and 15 bits, respectively, and are trained using Vector Quantization (VQ;~\cite{oord17neural}).

\subsection{Vision Decoders}%
\label{sec:vision_decoders}

We train a collection of vision decoders to enable flexible inference.
These can be used with continuous features from the vision encoder or as tool calls from the MoE Transformer.
The model contains four decoders:
the image decoder (\cref{sec:decoder_image}), which renders images and videos from their discrete tokens;
the segmentation decoder (\cref{sec:decoder_segmentation}), which detects and segments the object instances that match a list of text or image prompts;
the geometry decoder (\cref{sec:decoder_geometry}), which reconstructs depth, normals, and cameras from one or more views;
and the text decoder (\cref{sec:decoder_text}), a lightweight language model for OCR, captioning, and VQA\@.

\subsubsection{Image Decoder}%
\label{sec:decoder_image}

Given discrete tokens $\{0,1\}^{T\times N_{\text{bits}} \times\frac{H}{\psize}\times\frac{W}{\psize}}$, our image decoder first projects them back to continuous features.
Next, a 3D axial sinusoidal embedding is added to each token before the tokens are processed by a series of ViT blocks.
The image decoder follows the ViT-B configuration but uses global attention (e.g. to jointly decode video frames).
After the final ViT block, a linear layer decodes each output token into a $\psize \times \psize$ patch.
We reuse the image decoder for other dense modalities, such as depth maps and segmentation masks; the final linear head is modality-specific to support variable patch sizes and output channels, but the remaining parameters are all shared.
Like the vision encoder, the decoder processes packed sequences of frames, so it can reconstruct images at any resolution and aspect ratio.
We can also condition the decoder on a reference frame when decoding video, which we find improves visual consistency in long-range decoding.
The decoder is trained with a combination of per-pixel L1/L2, perceptual LPIPS, and adversarial GAN losses.
See \cref{sec:training_recipe} for more details.

\subsubsection{Segmentation Decoder}%
\label{sec:decoder_segmentation}

Our segmentation decoder detects instances in an image based on a list of prompts.
We designed it to seamlessly handle images or videos and to efficiently process multiple prompts in parallel.
It takes two inputs: a feature map $F_t$ corresponding to a particular RGB frame, and a matrix of prompt embeddings ($\mathbb{R}^{N_{\text{prompt}} \times D_{\text{prompt}}}$).
The decoder segments frames independently, although $F_t$ can contain information shared across frames by the vision encoder.

\begin{figure}[t]
\centering
\includegraphics[width=\linewidth]{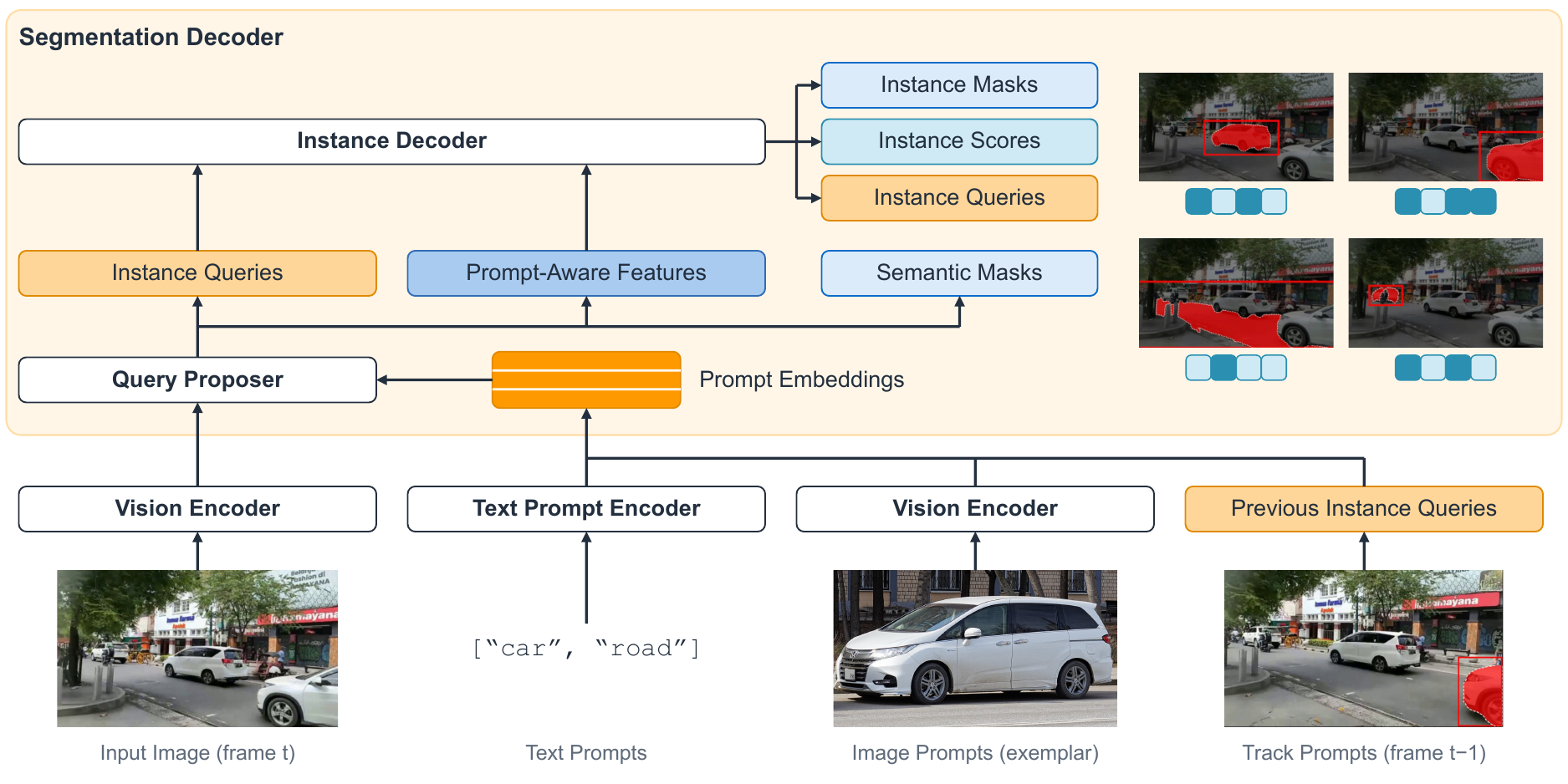}
\vspace{-3mm}
\caption{
An overview of the FAR-1 segmentation decoder.
Text, image, or track prompts are all supported, and the model can segment multiple prompts in a single forward pass.
The segmentation decoder runs on features from a single frame, but these contain contextual information through multi-frame attention in the vision encoder.
\protect\endnote{Images (unmodified) from SA-V~\citep{ravi2025sam2} (\href{https://creativecommons.org/licenses/by/4.0/}{CC BY 4.0})}
}%
\label{fig:segm_decoder}
\end{figure}

We use a two-stage detection pipeline that first proposes queries and then decodes them into instances~\citep{carion20end-to-end,cheng22masked-attention,ren15faster,zhang23dino:}.
See \cref{fig:segm_decoder} for an overview.
The first stage jointly encodes the image features and prompts, and proposes query embeddings for candidate instances.
The second stage decodes the proposals into a set of $K$ instances; for each instance $k$, it produces a $\{0, 1\}^{H \times W}$ binary mask, bounding box, per-prompt binary scores $[0, 1]^{N_{\text{prompt}}}$, and an output embedding  $\mu_t^{(k)} \in \mathbb{R}^{D_{\text{prompt}}}$.
Note that the scores are \emph{not} normalized over the prompts, as an instance can match an arbitrary subset of prompts.
For example, one instance may be positive for ``animal'' and ``cat'', but negative for ``cat on top of the table'' and ``dog''.

Text, image, and track prompts are all supported; all are encoded into an $\mathbb{R}^{D_{\text{prompt}}}$ embedding vector regardless of the source.
Text prompts are encoded by a small Transformer encoder.
Image prompts, such as exemplars of a category or reference photos of a product, are encoded by our vision encoder.
Track prompts refer to a specific instance from a different frame of a video.
If an instance was detected on frame $s < t$ of a video, we can use the instance embeddings $\mu_{s}$ from that frame as prompt embeddings on frame $t$.
This lets us perform object tracking in our segmentation framework without introducing any additional components.

\paragraph{Relation to prior work.}

Prior methods in promptable image segmentation take different routes to integrate the language and image modalities.
Grounding-DINO~\citep{liu2024grounding} fuses a BERT~\citep{devlin2019bert} text encoder with image features through cross-modal attention layers, and uses language-guided queries to output boxes, which, paired with SAM~\citep{kirillov2023segment}, yield segmentation masks.
LISA~\citep{lai2024lisa} extends a VLM, namely LLaVA~\citep{liu23visual}, with a special \texttt{[SEG]} token whose hidden state is projected into a prompt embedding for SAM's mask decoder.
LISA++~\citep{yang2023lisa++} extends LISA from one mask per query to instance-level segmentation by emitting several \texttt{[SEG]} tokens, one for each object instance to which it refers.
SAM 3~\citep{carion2026sam3} is the closest model architecture to our approach.
However, we made two significant design choices that differ from SAM 3, and as illustrated in \cref{fig:segm_tracking_runtime_comparison}, these design choices improve FAR-1's scaling behavior during inference:

\begin{enumerate}
\item Multiple prompts: our segmentation decoder can process multiple prompts in a single forward pass, unlike SAM 3, which requires a separate forward pass for each prompt.
Since the proposals are selected over all the prompts, the cost of the query decoder does not grow with their number.
When used for object tracking, SAM 3 additionally requires a separate memory bank for each track, whereas we only store a list of prompt embeddings for each track.
Our approach enables the inference compute to scale much better with the number of prompts/tracks, which is especially favorable for deployment scenarios.
\item Unified segmentation/tracking: our segmentation decoder uses exactly the same architecture for prompt-based segmentation and object tracking (the tracks are just prompts, and temporal context comes from multi-frame attention in the vision encoder), while SAM 3 has separate explicit components for detection, track propagation, and the memory bank.
We hypothesize that our approach leads to more synergy between single images and videos, and between segmentation and other multi-image tasks.
\end{enumerate}

\subsubsection{Geometry Decoder}%
\label{sec:decoder_geometry}

The geometry decoder takes the features computed by the vision encoder from the input images (\cref{sec:vision_encoder}) and outputs, for each image, depth, normal, and confidence maps as well as the camera parameters.
Crucially, depth and camera poses are predicted in metric scale, as required for robots to operate reliably in the physical world.
Optionally, the decoder also takes as input camera parameters (extrinsic and/or intrinsic), which are often available in robotic applications.
The input images can come from any of the camera setups common in robotics, such as a monocular camera, a stereo camera, a multi-camera rig, or a moving camera or rig in a static or dynamic scene.
Rather than designing for any one of these setups, we keep the decoder free of configuration-specific inductive biases and rely on large-scale training to learn the relevant geometric priors from data.

\begin{figure}[t]
\centering
\includegraphics[width=\linewidth]{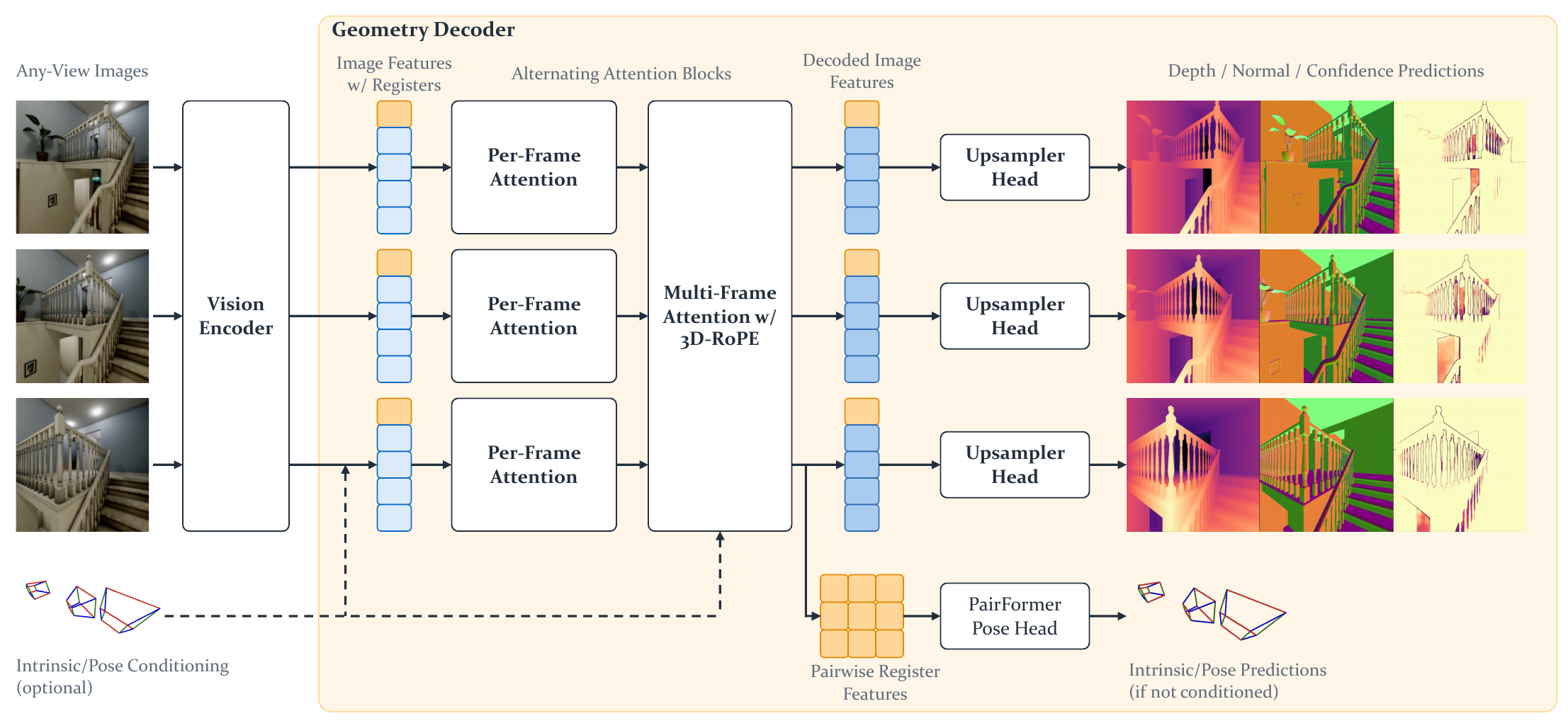}
\caption{
An overview of the FAR-1 geometry decoder.
Given any-view input, it predicts depth, normal, and confidence maps, as well as camera intrinsics and pose, for each view.
All predictions are in metric scale.
Our geometry decoder is competitive on all of these geometric perception tasks in a single model without any task-specific inductive biases.
\endnote{Images (unmodified) from TartanGround~\citep{patel25tartanground:} (\href{https://creativecommons.org/licenses/by/4.0/}{CC BY 4.0})}
}%
\label{fig:geometry_decoder}
\nocite{patel25tartanground:}
\end{figure}

\Cref{fig:geometry_decoder} gives an overview of the architecture.
The decoder first aggregates the image features across views with a multi-view transformer that uses the same alternating attention pattern as our vision encoder, following recent feed-forward 3D reconstruction models~\citep{wang25vggt,wang26vggt-omega,wang26pi3:,lin25depth}, and then applies a lightweight upsampling head to decode per-pixel depth, normal, and confidence maps.
To decode camera intrinsics and poses, we use a new design based on a variant of the Pairformer of AlphaFold~3~\citep{abramson24accurate}.
Our Pairformer pose head concatenates the register tokens from each pair of views and then alternates between row-wise and column-wise attention.
From these tokens, it predicts the relative pose of each pair, the intrinsics of each view, and a scale that makes the poses metric.

Camera conditioning is optional and uses the viewing ray of each patch, computed from the given poses and intrinsics.
The rays enter the global attention layers through a 3D extension of RoPE~\citep{su24roformer:}, which rotates the queries and keys based on a point along the ray of each patch.
This style of position embedding allows the geometry decoder to implicitly perform correspondence matching across views without a specialized architecture.
More details can be found in \cref{sec:geometry_camera_conditioning_apx}.

\paragraph{Relation to prior work.}

Prior work on geometric perception, including both specialist and foundation models, is especially fragmented.
Specialist models are each designed or optimized for a specific input configuration.
Monocular models such as the MoGe family~\citep{wang24moge:,wang25moge-2:,kong26moge-3:} and Metric3D~v2~\citep{hu24metric3d} estimate depth from a single image only.
Multiview stereo models such as MVSFormer++~\citep{fu2024mvsformer++} and MVSAnywhere~\citep{izquierdo25mvsanywhere:} build inductive biases such as plane-sweep cost volumes into their architecture, which restrict them to accurately posed and calibrated images of scenes that remain static across the views.
Stereo models such as FoundationStereo~\citep{wen25foundationstereo:} and WAFT-Stereo~\citep{wang2026waft} are further restricted to supporting only rectified image pairs.
Geometric foundation models such as VGGT-$\Omega$~\citep{wang26vggt-omega}, DepthAnything3~\citep{lin25depth}, MapAnything~\citep{keetha26mapanything:}, and Pi3X~\citep{wang26pi3:} support more general configurations, but some predict only relative depth (\eg, VGGT-$\Omega$), and all remain far from specialist performance on tasks critical to robotics, such as rectified stereo, which discourages deploying a single model across different robot platforms.

We believe that there is sufficient synergy across these input configurations to train a single model that excels on all of them, and that specialized inductive biases such as epipolar geometry can be learned from data.
FAR-1's geometry decoder is therefore designed without input-configuration-specific inductive biases: it supports any number of views, static and dynamic scenes, and posed and unposed inputs, and demonstrates strong metric-scale prediction performance across all these configurations (\cref{sec:experiments_geometry}).

\subsubsection{Mini Text Decoder}%
\label{sec:decoder_text}

The mini text decoder is a small language model that generates text about images.
Similar to SigLIP2~\citep{tschannen2025siglip2}, we train this decoder jointly with the vision encoder to improve the underlying feature representation.
Like the other vision decoders, it can be used standalone during inference, but it is generally less capable than the full FAR-1 model.

We train the mini text decoder to perform Optical Character Recognition (OCR) and image captioning.
Image features are prepended to the text sequence, and we train using next-token prediction on the text tokens.

\section{Training and Inference}%
\label{sec:training_inference}

\subsection{Training Recipe}%
\label{sec:training_recipe}

This section gives an overview of the FAR-1 training recipe.

\paragraph{Stage 1 - Vision Encoder \& Decoders:}
First, we train the vision encoder and decoders without any codebook or discrete optimization.
We train on a range of tasks including segmentation, object tracking, monocular depth, multiview depth, pose estimation, image-text and image-image contrastive learning, OCR, captioning, VQA, and reconstruction.

\paragraph{Stage 2 - Discrete Codebook:}
After Stage 1, the vision encoder has learned a strong continuous feature representation that includes both visual and semantic information.
We now compress these features into a discrete representation suitable for any-to-any multimodal learning.
We freeze the encoder, insert the codebook between the encoder and decoders, and train it on the same tasks as in Stage~1.

By requiring the decoders to solve their Stage~1 tasks from the quantized tokens, we push the codebook to keep the semantic and geometric content that a naive quantization could discard. For example, if the tokens of an image can still be decoded into its segmentation masks and depth map, they must encode its objects and geometry.

In this stage, we also introduce a discriminator and GAN loss for RGB reconstruction, as this significantly improves the visual sharpness of our generations, and extend the maximum video length for joint decoding to 32 frames.

\paragraph{Stage 3 - Pre-Training:}
Once the codebooks are frozen, we pre-train the MoE Transformer on about 10T discrete tokens of all modalities, spanning text, images, segmentation masks, depth maps, and robot actions.
The data mixture consists of text, image-text pairs, and interleaved documents that mix text with the other modalities.
It covers perception tasks such as VQA, OCR, segmentation, depth, and pose estimation, and adds reasoning, visual generation, world modeling, and robot action prediction.

\paragraph{Stage 4 - Mid-Training:}
After pre-training, a mid-training stage of around 100B tokens teaches the model to follow instructions and prepares it for reinforcement learning (Stage~5).
Its mixture combines high-quality task-specific data in chat format, much like supervised fine-tuning, with a high-quality subset of the pre-training data that keeps the model close to the pre-training distribution.
The mixture contains both thinking and non-thinking responses and teaches FAR-1 a reasoning toggle~\cite{yang2025qwen3technicalreport}: a short flag in the user message switches between the \texttt{thinking} and \texttt{nothink} modes of \cref{sec:inference}.
Mid-training also teaches FAR-1 to call its own segmentation decoder as a tool while thinking.
For the world-model results (\cref{sec:visual_generation}), we instead run a separate mid-training stage that upweights robot video sequences, starting from the final pre-training checkpoint.

\paragraph{Stage 5 - Post-Training (Reinforcement Learning):}
We post-train FAR-1 in a single multi-task reinforcement learning (RL) stage.
We construct a collection of environments with verifiable rewards covering general-purpose visual understanding, grounding, and segmentation.
All rewards are computed by rules that compare the response with a reference answer, for example mask overlap for segmentation.
We use Group Relative Policy Optimization (GRPO;~\cite{shao2024deepseekmathpushinglimitsmathematical}) and train in both \texttt{thinking} and \texttt{nothink} modes, so that the final model can run in either.

\subsection{Infrastructure}%
\label{sec:infrastructure}

\subsubsection{Training}%
\label{sec:training_infra}

The MoE Transformer of FAR-1 was pre-trained on a cluster of NVIDIA B200 GPUs using an in-house framework for large-scale training.
Because FAR-1 is fully discrete and trained with any-to-any next-token prediction (\cref{sec:moe_transformer}), we can carry over most of the infrastructure of large-scale text-only LLM training, from parallelism strategies to optimized kernels.

Training uses sequence packing and document masking, with attention computed by variable-length FlashAttention-4 ~\citep{zadouri2026flashattention4}.
The packing algorithm balances the load across data-parallel ranks by attention cost for higher throughput.
The expert layers run on SonicMoE~\citep{guo2025sonicmoe} for memory-efficient training, and the output projection and loss are computed in sequence chunks with the Liger cross-entropy kernel~\citep{hsu2024liger} to avoid materializing the full output logits.

\subsubsection{Inference}%
\label{sec:inference}

FAR-1 can be served in three modes: the vision encoder and decoders alone (\texttt{fast} mode), non-thinking generation (\texttt{nothink} mode), and thinking generation that can invoke the decoders as tools (\texttt{thinking} mode).
We serve FAR-1 with an in-house stack optimized for single-request decoding, which dominates interactive use and is limited by memory latency and kernel launch overhead rather than by bandwidth or compute.

Our expert kernels hide memory latency by issuing all weight loads of a warp before any arithmetic, and fuse the gate and up projections with SiLU and the down projection with the expert reduction.
All operations between consecutive attention layers run as a single persistent kernel, which removes most launch overhead.
Expert weights can be stored in FP8 or NVFP4 and dequantized in registers while activations stay in 16-bit precision, which avoids activation quantization error and lets NVFP4 experts fit the model on a single workstation-class GPU.
For prefill, which is host-bound for typical image prompts, we process an image prompt in one engine step and capture CUDA graphs for prefill-sized batches.

\section{Experiments}%
\label{sec:experiments}
\vspace{-2mm}

In our experiments, we sought to answer the following questions:
\begin{enumerate}
\item Is FAR-1 a strong base model for robotics and physical intelligence?
How does it perform on relevant perception and understanding benchmarks?
\item How does FAR-1 compare to task-specific specialist models?
Can a single generalist model achieve state-of-the-art performance across many capabilities?
\item How does FAR-1 trade off intelligence and effort?
Does it perform well in both low-compute edge settings and high-effort, thinking settings?
\end{enumerate}

\subsection{Segmentation}%
\label{sec:segmentation_results}

In this section, we evaluate FAR-1's capabilities across a range of segmentation tasks.
First, we study text-based promptable segmentation, which requires a precise alignment between spatial and language understanding.
FAR-1 achieves state-of-the-art or competitive performance across several challenging benchmarks, including SA-Co/Gold~\citep{carion2026sam3}, ReasonSeg~\citep{lai2024lisa}, and RefCOCOg~\citep{mao2016generation,nagaraja2016modeling}.

\subsubsection{Open-Vocabulary Segmentation}%
\label{sec:open_vocabulary_segmentation}

We begin by studying the SA-Co/Gold instance segmentation benchmark.
This benchmark considers noun phrases of varying complexity, ranging from common nouns like ``boat'' to very specific or esoteric subcategories like ``balangay'' or ``coxless four'' (types of boat), and contains images ranging from a single product photo to crowded scenes containing hundreds of instances.
SAM 3 established a strong initial baseline on this challenging benchmark, though this result overestimates SAM 3's zero-shot capability; SAM 3 was trained on the full SA-Co training set and already saw 93\% of the benchmark prompts.
The results are summarized in \cref{table:segmentation}.

\begin{table}[p!]
\centering
\caption{
Open-vocabulary segmentation results on SA-Co/Gold and reasoning segmentation results on ReasonSeg and RefCOCOg.
Results are zero-shot unless marked in \notzeroshottext{gray}.
\emph{no tools}: No external tools/harness, VLMs may think but must output their predictions as polygons.
\emph{with tools}: VLMs output boxes, which are converted to masks using a SAM-based box2mask tool, and then review/modify their prediction.
FAR-1 (harness) is a similar multi-stage pipeline, see \cref{apx:vlm_seg_harness}.
$\dagger$: Results taken from the original work. $\ddagger$: Results taken from~\citet{carion2026sam3}.
}
\label{table:segmentation}
\small
\begin{tabular}{@{}lccccc@{}}
\toprule
& \multicolumn{3}{c}{SA-Co/Gold} & ReasonSeg (val) & RefCOCOg (val) \\
\cmidrule(lr){2-4} \cmidrule(lr){5-5} \cmidrule(l){6-6}
Method & cgF1 & IL\_MCC & pmF1 & gIoU & cIoU \\
\midrule
X-SAM + Phi3-3.8B~\citep{wang2026xsam} & -- & -- & -- & \notzeroshot{56.6$^\dagger$} & \notzeroshot{83.8$^\dagger$} \\
OWLv2~\citep{minderer2023scaling} & 24.6$^\ddagger$ & 0.57$^\ddagger$ & 42.0$^\ddagger$ & -- & -- \\
DINO-X~\citep{ren2025dinoxunifiedvisionmodel} & 21.3$^\ddagger$ &   0.38$^\ddagger$ & 55.2$^\ddagger$ & -- & -- \\
Falcon-Perception-HD~\citep{chaybouti2026falconperceptionhdhighdensity} & 37.7 & 0.58 & 65.1 & -- & -- \\
Vision Banana + Gemini 2.5 Pro / 3.1 Flash-Lite~\citep{gabeur26image} & 47.5$^\dagger$ & 0.84$^\dagger$ & 56.0$^\dagger$ & 79.3$^\dagger$ & 73.8$^\dagger$ \\
SAM 3 & \notzeroshot{54.1$^\dagger$} & \notzeroshot{0.82$^\dagger$} & \notzeroshot{66.1$^\dagger$} & 13.2 & 41.2 \\
SAM 3 + Gemini 2.5 Pro & -- & -- & -- & 77.0$^\dagger$ & 73.4$^\dagger$ \\
SAM 3 + GPT-6-Astra-reviewer (\cref{fig:segm_eval_reviewer}) & \notzeroshot{63.9} & \notzeroshot{0.89} & \notzeroshot{71.6} & -- & -- \\
SAM 3 + Opus-5.5-reviewer$^{\S}$ (\cref{fig:segm_eval_reviewer}) & \notzeroshot{65.6} & \notzeroshot{0.90} & \notzeroshot{72.9} & -- & -- \\
SAM 3 + Fable-5.2-reviewer$^{\S}$ (\cref{fig:segm_eval_reviewer}) & \notzeroshot{65.8} & \notzeroshot{0.90} & \notzeroshot{72.8} & -- & -- \\
\midrule
\textit{VLMs, no tools} (\cref{fig:segm_eval_vlm}) \\
PaliGemma-2-3B & 1.2 & 0.07 & 22.7 & 22.7 & 70.4 \\
Gemma-4-26B-A4B-it & 13.0 & 0.84 & 15.4 & 45.9 & 26.2 \\
Gemma-4-31B-it & 12.4 & 0.80 & 15.4 & 51.5 & 34.8 \\
Gemini 4 Carbon & 44.0 & 0.88 & 50.4 & 76.3 & 76.7 \\
Qwen3.5-35B-A3B & 6.7 & 0.50 & 12.6 & 27.3 & 27.4 \\
Qwen3.8-27B & 18.4 & 0.75 & 24.3 & 26.2 & 32.4 \\
Qwen3.5-397B-A17B & 9.2 & 0.52 & 17.5 & 30.6 & 26.5 \\
GPT-6 Luna & 21.6 & 0.78 & 27.4 & 61.0 & 58.2 \\
GPT-6 Sol & 28.6 & 0.76 & 37.2 & 70.8 & 68.7 \\
GPT-6 Astra & 35.4 & 0.68 & 51.6 & 76.0 & 75.4 \\
Claude Haiku 5.5 & 27.0 & 0.85 & 31.8 & 64.7 & 54.6 \\
Claude Sonnet 5.5 & 38.0 & 0.83 & 45.4 & 67.9 & 69.0 \\
Claude Opus 5.5 & 44.4 & 0.84 & 52.4 & 76.9 & 76.0 \\
Claude Fable 5.2 & 46.4 & 0.84 & 55.0 & 78.8 & 79.0 \\
\midrule
\textit{VLMs, with tools} (\cref{fig:segm_eval_vlm}) \\
PaliGemma-2-3B & 5.0 & 0.13 & 38.3 & 27.9 & 62.4 \\
Gemma-4-26B-A4B-it & 24.6 & 0.78 & 30.8 & 39.2 & 68.2 \\
Gemma-4-31B-it & 15.6 & 0.80 & 19.6 & 53.1 & 71.4 \\
Gemini 4 Carbon & 47.9 & 0.88 & 54.6 & 74.0 & 66.9 \\
Qwen3.5-35B-A3B & 47.3 & 0.78 & 60.2 & 77.4 & 73.9 \\
Qwen3.8-27B & 38.2 & 0.75 & 50.2 & 61.4 & 62.7 \\
Qwen3.5-397B-A17B & 49.5 & 0.79 & 62.4 & 70.5 & 72.6 \\
GPT-6 Luna & 42.6 & 0.80 & 53.2 & 76.8 & 69.8 \\
GPT-6 Sol & 47.5 & 0.77 & 60.9 & 79.6 & 73.8 \\
GPT-6 Astra & 48.3 & 0.73 & 65.4 & 80.3 & 76.1 \\
Claude Haiku 5.5 & 47.0 & 0.85 & 55.1 & 73.7 & 69.6 \\
Claude Sonnet 5.5 & 56.3 & 0.84 & 66.4 & 80.3 & 75.3 \\
Claude Opus 5.5 & 58.8 & 0.84 & 69.5 & 80.9 & 77.2 \\
Claude Fable 5.2 & 59.0 & 0.84 & 69.8 & 81.3 & 77.6 \\
\midrule
FAR-1 (fast) & 49.4 & 0.73 & 67.7 & 14.2 & 41.9 \\
FAR-1 (thinking) & 58.1 & 0.88 & 66.4 & 78.6 & 74.9 \\
FAR-1 (harness; \cref{fig:segm_eval_harness}) & 62.5 & 0.90 & 69.6 & -- & -- \\
\bottomrule
\multicolumn{6}{@{}p{0.85\linewidth}@{}}{\footnotesize\raggedright $^{\S}$Values are rounded following \citet{carion2026sam3}. The unrounded values (cgF1 / IL\_MCC / pmF1) are: Fable-5.2-reviewer 65.84 / 0.904 / 72.84; Opus-5.5-reviewer 65.62 / 0.899 / 72.93.} \\
\end{tabular}
\end{table}

First, we evaluate each model’s raw predictions, without access to external tools or a harness. 
This lets us measure what these models can do in a compute-limited setting, which is reflective of robotics applications and we believe more indicative of downstream performance as a base model for VLA. 
Frontier VLMs output polygons in text (using whichever coordinate scheme each model prefers), and we compare them (\Cref{table:segmentation}, \emph{VLMs, no tools}) to FAR-1's \texttt{thinking} generation.
In this setting, FAR-1 (\texttt{thinking}) outperforms not only the non-zero-shot specialist SAM 3, but also the perception generalist Vision Banana and frontier VLMs like GPT-6 Astra, Claude Fable 5.2, and Gemini 4 Carbon. 
FAR-1 (\texttt{fast}) alone demonstrates strong performance, trailing only SAM 3.

Next, we allow VLMs to use SAM 3 as a tool through a simple harness: VLMs first predict bounding boxes, which are passed to SAM 3's \texttt{box2mask}; they are shown back to the VLMs as overlays, and the VLMs review and potentially modify the output (see \cref{fig:segm_eval_pipelines}).
In this setting (\Cref{table:segmentation}, \emph{VLMs, with tools}), frontier VLMs perform significantly better, with several Claude family models (Sonnet 5.5, Opus 5.5, Fable 5.2) surpassing SAM 3. 
However, FAR-1 (\texttt{thinking}) still performs similarly to the best of these frontier models.

Finally, inspired by the \textit{mask exhaustivity and verification (MV+EV)} methods in SAM 3 (see \citet{carion2026sam3}, Table 9), we explore a more complex harness (\cref{fig:segm_eval_reviewer}).
Starting from SAM 3's prediction, the VLMs can review and refine the set of instances, adding or removing masks and potentially calling SAM 3 multiple times.
Using this strategy, denoted \textit{SAM 3 + <reviewer>} in \cref{table:segmentation}, they achieve excellent performance. 
However, two caveats apply. 
First, we emphasize these results are not zero-shot and may be less generalizable in the wild, as they rely on SAM 3's knowledge of the benchmark prompts. 
Second, as we show in Section \ref{sec:performance_vs_effort}, they are much costlier. 
Using a similar pipeline, FAR-1 (\texttt{harness}), FAR-1 can achieve similar performance but is an order of magnitude cheaper.

\begin{figure}
\caption{
Segmentation results on COCO\@.
Left: FAR-1 is competitive with zero-shot segmentation specialists on COCO, although there is still a gap between zero-shot and non-zero-shot methods. Baseline results taken from~\cite{li2023maskdino}\cite{carion2026sam3}.
Right: This gap can likely be explained by labeling bias.
Many images in COCO are non-exhaustively or ambiguously labeled.
SAM 3 and FAR-1 (without thinking) both segment the physical pizza and the logo when prompted with ``pizza''.
Unlike SAM 3, FAR-1 (with thinking) has a precise understanding of natural language, so that a prompt can specify either meaning.
\endnote{Image (unmodified) from MS-COCO~\citep{lin14microsoft} (\href{https://creativecommons.org/licenses/by/4.0/}{CC BY 4.0})}
}%
\label{table:coco}
\begin{minipage}[c]{.39\linewidth}
\centering
\small
\begin{tabular}{@{}lcc@{}}
\toprule
Method & Zero-Shot? & Box AP \\
\midrule
\textit{MaskDINO} & \textit{N} & \textit{59.0} \\
\textit{APE-D} & \textit{N} & \textit{58.3} \\
\textit{LLMDet-L} & \textit{N} & \textit{55.6} \\
\midrule
OWLv2 & Y & 38.2 \\
gDino-T & Y & 45.7 \\
DINO-X & Y & 56.0 \\
SAM 3 & Y & 56.4 \\
\midrule
FAR-1 (fast) & Y & 52.6 \\
\bottomrule
\end{tabular}
\end{minipage}
\begin{minipage}[c]{.59\linewidth}
\includegraphics[width=0.85\linewidth]{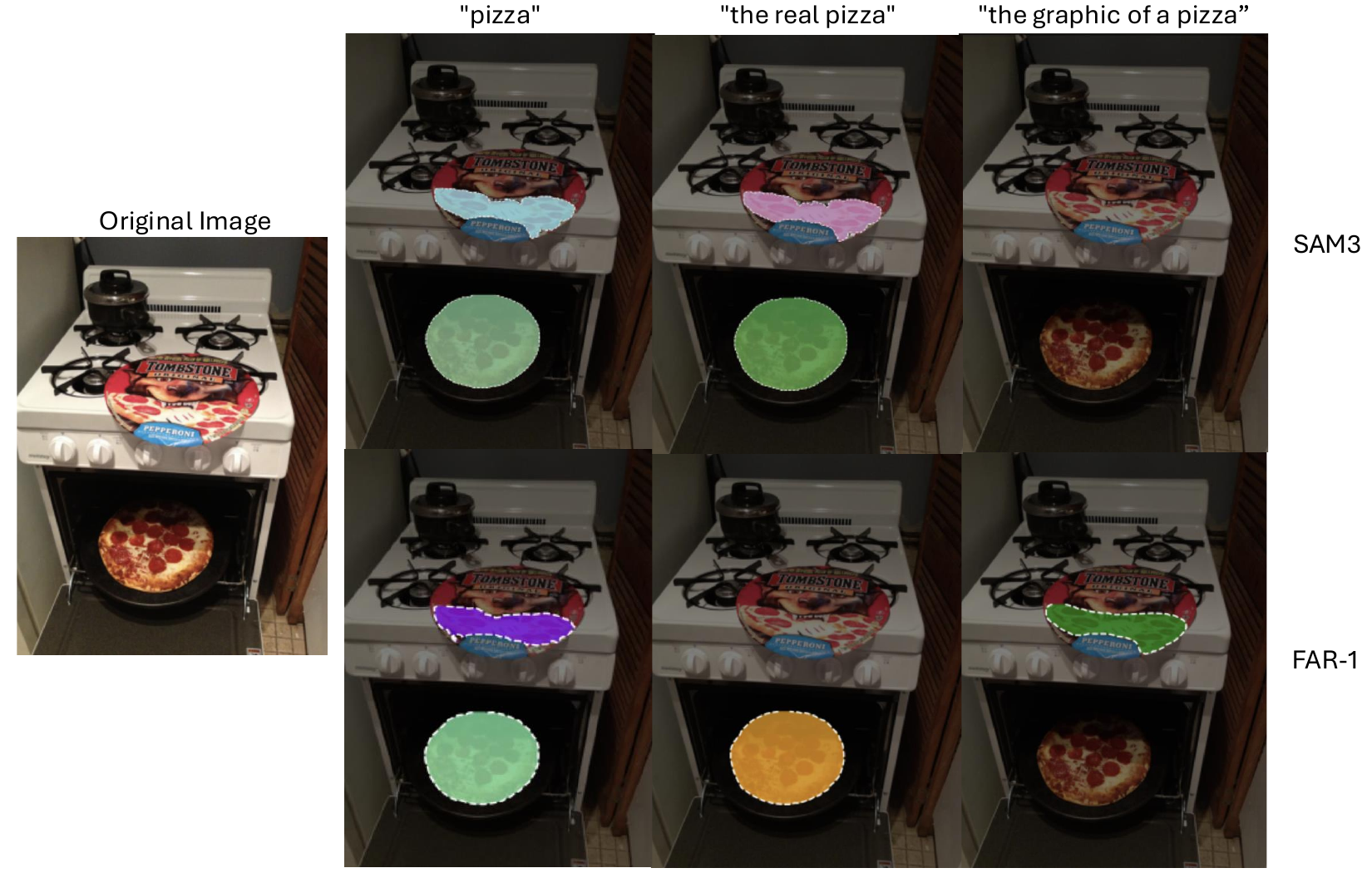}
\end{minipage}
\end{figure}

For completeness, we also evaluated FAR-1 on COCO~\citep{lin14microsoft}, as this benchmark has been a mainstay of the segmentation community for a long time.
We followed the SAM 3 evaluation protocol, which uses the single-word category names from COCO as text prompts and evaluates box AP (since the ground-truth masks in COCO are coarse).
The results are summarized in \cref{table:coco}.

Overall, FAR-1 is competitive with zero-shot methods, although there is still a gap between zero-shot methods and ones that train on COCO directly, illustrating the underlying ambiguity of open-vocabulary segmentation.
Consider the example shown in \cref{table:coco}.
Given just the prompt ``pizza'', it may not be obvious whether the graphic on the packaging should be segmented in addition to the physical pizza in the oven.
In \texttt{fast} mode, FAR-1 detects both.
In \texttt{thinking} mode, it can be instructed to detect one or the other.
SAM 3 also detects both, regardless of how it is prompted.
Clarifying the desired semantics through natural language is an obvious way to address the underlying ambiguity, which motivates our study of referring expression segmentation in the next section.

\subsubsection{Referring Expression Segmentation}%
\label{sec:referring_segmentation}

We also evaluated FAR-1 on referring expression segmentation using benchmarks like ReasonSeg~\citep{lai2024lisa} and RefCOCOg~\citep{mao2016generation,nagaraja2016modeling}.
Compared to SA-Co/Gold, these tend to have less crowded scenes but more complex prompts that require more substantial reasoning.
This poses a significant challenge for SAM 3 alone and necessitates the use of a separate VLM\@.
As summarized in \cref{table:segmentation}, FAR-1 is competitive with the best frontier models (Gemini 4 Carbon, GPT-6 Astra, and Claude Fable 5.2) and perception generalist Vision Banana.
See \Cref{sec:segmentation_trajectory_apx} for a qualitative example of FAR-1's reasoning traces.

\subsubsection{Video Segmentation}%
\label{sec:video_segmentation}

We explore FAR-1's ability to tackle video segmentation tasks.
These tasks test capabilities orthogonal to those of the previously discussed image segmentation tasks, as they emphasize spatial and temporal understanding over natural language.
We look at video object segmentation (VOS), where an object must be tracked across a video given a mask or bounding box in the initial frame, and video instance segmentation (VIS), which is the video analogue of open-vocabulary instance segmentation.
To evaluate the frontier VLMs on VOS  benchmarks, we follow the protocol from \citet{rasheed2026frontiervision} but ask the model to predict only bounding boxes, which are then converted to masks using SAM 3.
For VIS, we allow new tracks to be created at every frame by prompting the model to predict object detections belonging to any of the target categories.

The VOS results are summarized in \cref{tab:vos}, and the VIS results in \cref{tab:vis}.
FAR-1 is competitive with specialist models and frontier VLMs on both tasks.
Although it slightly underperforms SAM 3, we note that FAR-1 is a generalist model that does not have any tracking-specific components (as discussed in \cref{sec:decoder_segmentation}), and that its inference runtime scales better with the number of prompts/objects (see \cref{fig:segm_tracking_runtime_comparison}).
For example, the LV-VIS~\cite{wang2023LVVIS} benchmark has 1,196 object categories.
SAM 3.1 takes an average of 240s/frame, but FAR-1 only requires 0.8s/frame.

\begin{table}[t]
\centering
\begin{minipage}[b]{.49\linewidth}
\centering
\small
\renewcommand{\arraystretch}{1.1875}
\caption{
Video object segmentation results (\JFmetric{} score) on SA-V~\citep{ravi2025sam2}, LVOS (v1, v2)~\citep{hong2023lvosV1,hong2025lvosV2}, and MOSE (v1, v2)~\citep{ding2023mose,ding2025mosev2} benchmarks.
Specialist results taken from~\citep{carion2026sam3,ding2025mosev2}.
}%
\label{tab:vos}
\resizebox{\linewidth}{!}{%
\begin{tabular}{lccccc}
\toprule
Method                                  & SA-V val              & LVOS v1       & LVOS v2       & MOSE          & MOSE v2 \\
\midrule
\textit{Specialists} \\
JointFormer~\cite{zhang2025jointformer} & --       & --      & --      & 70.2 & 37.7 \\
XMem++~\cite{bekuzarov2023xmem++}       & --       & --      & --      & 56.0 & 34.2 \\
Cutie-B~\cite{cheng2023cutie}           & 60.7     & 66.0    & --      & 69.9 & 42.8 \\
SAM2-L~\cite{ravi2025sam2}              & 77.9     & 78.0    & 79.6    & 76.4 & 49.7 \\
SeC~\cite{zhang2026SeC}                 & 82.7     & --      & 86.5    & 75.3 & 53.8 \\
SAM 3~\cite{carion2026sam3}              & 83.5     & --      & 88.5    & 78.4 & 60.3 \\
\midrule
\textit{Popular VLMs + SAM box2mask} \\
GPT-6-Astra                             & 75.7     & 85.0    & 83.8    & 63.1 & 53.8 \\
Gemini 4 Carbon                         & 76.7     & 82.9    & 82.5    & 63.9 & 52.7 \\
Claude Haiku 5.5                        & 40.9     & 63.7    & 60.3    & 36.7 & 25.2 \\
Claude Sonnet 5.5                       & 54.3     & 70.7    & 75.3    & 47.3 & 38.9 \\
Claude Opus 5.5                         & 63.7     & 81.9    & 78.7    & 56.9 & 46.3 \\
Claude Fable 5.2                        & 72.1     & 84.7    & 83.0    & 62.1 & 53.6 \\
Qwen3.5-397B-A17B                       & 38.5     & 60.8    & 59.7    & 38.8 & 27.6 \\
\midrule
FAR-1                                  & 80.5     & 83.2    & 86.4    & 73.4 & 51.3 \\
\bottomrule
\end{tabular}%
}
\end{minipage}
\hfill
\begin{minipage}[b]{.49\linewidth}
\centering
\small
\setlength{\tabcolsep}{25.97pt}
\caption{Video instance segmentation results on LV-VIS ~\citep{wang2023LVVIS} and OVIS~\citep{qi2022occluded}.
Specialist results: zero-shot taken from~\citet{carion2026sam3}; non-zero-shot taken from their respective works.
}%
\label{tab:vis}
\resizebox{\linewidth}{!}{%
\begin{tabular}{lcc}
\toprule
Method                                    & LV-VIS test & OVIS val \\
                                          & (mAP)       & (mAP) \\
\midrule
\multicolumn{3}{l}{\textit{Non-Zero-Shot Specialists}} \\ %
CAVIS~\cite{lee2025cavis}                 & --          & 53.2 \\
DVIS++~\cite{zhang2025dvispp}             & --          & 49.6 \\
\midrule
\textit{Zero-Shot Specialists} \\
GLEE~\cite{wu2024glee}                    & 20.8        & 38.7 \\
LLMDet~\cite{fu2025llmdet} + SAM 3 Tracker & 15.2        & 20.4 \\
SAM 3~\cite{carion2026sam3}                & 36.3        & 60.5 \\
\midrule
\textit{Popular VLMs + SAM box2mask} \\
GPT-6-Astra                               & 42.8        & 33.6 \\
Gemini 4 Carbon                           & 42.0        & 28.8 \\
Claude Haiku 5.5                          & 14.6        &  3.7 \\
Claude Sonnet 5.5                         & 15.5        &  9.9 \\
Claude Opus 5.5                           & 36.6        & 25.9 \\
Claude Fable 5.2                          & 44.6        & 29.0 \\
Qwen3.5-397B-A17B        & 20.4        & 11.2 \\
\midrule
FAR-1                                    & 36.8        & 48.5 \\
\bottomrule
\end{tabular}%
}
\end{minipage}
\end{table}

\subsection{Geometry}%
\label{sec:experiments_geometry}

We evaluate FAR-1 on a range of geometric perception tasks common in robotics, including metric depth estimation across different input configurations (monocular depth, rectified stereo, multi-view stereo, dynamic depth, and 3D reconstruction), camera pose estimation, and surface normal estimation.
Our evaluation focuses on metric-scale predictions for both depth and camera poses, as required for robots to act reliably in the physical world.
For depth, we focus on the camera-conditioned setting, as camera parameters are often available in robotic applications and can otherwise be predicted by FAR-1 itself.
All evaluations are zero-shot unless otherwise noted.

Overall, FAR-1 sets a new state of the art in multi-view depth estimation, from as few as two views to as many as 100.
It outperforms all specialist and geometric foundation models by a clear margin in multi-view stereo and dynamic depth, and sets a new state of the art in 3D reconstruction.
On rectified stereo, FAR-1 is competitive with specialist models despite having no configuration-specific inductive biases, whereas geometric foundation models fall far behind.
FAR-1 also achieves competitive results in monocular depth, camera pose and surface normal estimation.

We also compare FAR-1 against frontier VLMs.
Since they typically do not natively output dense depth maps, we provide them with a sandboxed Python tool (without internet access or pretrained models), with which they can call functions from standard libraries such as OpenCV (\eg, semi-global block matching, feature matching and triangulation) and write code to construct their depth predictions.
For camera pose estimation, we give the VLMs the images alone, without camera parameters, and ask for the pose of every camera relative to the first one, as yaw, pitch and roll in degrees and a position in meters, so that their answers are metric and can be scored like those of the other methods.
Since they can express camera poses as text, we evaluate them with and without the Python tool.

In general, the frontier VLMs still trail FAR-1 in geometric perception, while incurring significantly higher compute cost and latency (see the right panel of \cref{fig:cost_vs_performance}).
With the Python tool, they tend to implement classical computer vision pipelines customized to each scene.
As we will see in \Cref{sec:performance_vs_effort}, this strategy can be effective on some tasks (\eg, camera poses of rendered and simulated scenes, but not depth) but is orders of magnitude more expensive than FAR-1's feedforward inference.

\begin{table}[t]
\centering
\setlength{\tabcolsep}{4pt}
\caption{\textbf{Metric depth estimation.}
FAR-1 achieves state-of-the-art or competitive metric-scale depth estimation performance with a single model across input configurations, from \hyperref[table:mono_depth]{monocular depth} (1 view) and \hyperref[table:stereo]{rectified stereo} (2 views) to \hyperref[table:mvs]{multi-view stereo} (2--8 views), \hyperref[table:dynamic_depth_per_dataset]{dynamic depth} (3--100 views), and \hyperref[table:recon3d]{3D reconstruction} (10--100 views).
$^{\noPose}$: image-input only, neither camera-conditioned nor configuration-specific.
$^{\dataSubset}$: frontier VLM evaluated on a subset due to the high cost of a full run.
}%
\label{table:depth_across_setups}
\resizebox{0.95\linewidth}{!}{%
\begin{tabular}{@{}lccccc@{}}
\toprule
& Mono depth & Rectified stereo & Multi-view stereo & Dynamic depth & 3D recon. \\
& 1 view & 2 views & 2--8 views & 3--100 views & 10--100 views \\
\cmidrule(lr){2-2} \cmidrule(lr){3-3} \cmidrule(lr){4-4} \cmidrule(lr){5-5} \cmidrule(l){6-6}
Method & AbsRel$\downarrow$ & EPE$\downarrow$ & AbsRel$\downarrow$ & AbsRel$\downarrow$ & F-score$\uparrow$ \\
\midrule
\multicolumn{6}{@{}l}{\textit{Specialist Models}} \\
MoGe-3 & 0.104 & \na & \na & \na & \na \\
UniK3D & \textbf{0.087} & \na & \na & \na & \na \\
FoundationStereo & \na & \underline{0.63} & \na & \na & \na \\
Fast-FoundationStereo & \na & 0.83 & \na & \na & \na \\
WAFT-Stereo & \na & \textbf{0.61} & \na & \na & \na \\
MVSAnywhere & \na & 1.79 & 0.034 & \na & \na \\
\midrule
\multicolumn{6}{@{}l}{\textit{Geometric Foundation Models}} \\
VGGT$^{\noPose}$ & \na & 7.77 & 0.060 & \na & 66.3 \\
VGGT-$\Omega^{\noPose}$ & \na & 6.94 & 0.041 & \na & 75.9 \\
MapAnything & 0.221 & 6.44 & 0.100 & 0.694 & 73.1 \\
$\pi^3$-X & 0.180 & 5.21 & 0.041 & 2.320 & 79.5 \\
DepthAnything3 & 0.101 & 3.14 & 0.040 & 0.165 & \underline{81.2} \\
Kosmo-GFM & \na & 3.05 & 0.042 & 0.157 & 76.5 \\
\midrule
\multicolumn{6}{@{}l}{\textit{Frontier VLMs}} \\
GPT-6 Astra & 0.135 & 1.25$^{\dataSubset}$ & 0.040$^{\dataSubset}$ & 0.694 & 70.3 \\
Claude Fable 5.2 & 0.105 & 1.00$^{\dataSubset}$ & \underline{0.030}$^{\dataSubset}$ & \underline{0.135} & 71.4 \\
Gemini 4 Carbon & 0.138 & 1.36$^{\dataSubset}$ & 0.044$^{\dataSubset}$ & 0.248 & 71.7 \\
\midrule
FAR-1 & \underline{0.099} & 0.77 & \textbf{0.020} & \textbf{0.105} & \textbf{81.5} \\
\bottomrule
\end{tabular}}
\end{table}

\subsubsection{Metric depth estimation}%
\label{sec:experiments_reconstruction}

As summarized in \cref{table:depth_across_setups}, FAR-1 achieves state-of-the-art or competitive metric depth estimation performance across all five input configurations.
A detailed breakdown and experimental details can be found in \cref{sec:experiments_geometry_apx,table:mono_depth,table:stereo,table:mvs,table:dynamic_depth_per_dataset,table:recon3d}.
The procedure we used to evaluate frontier VLMs on these tasks can be found in \Cref{sec:vlm_depth_eval_apx}.

\paragraph{Monocular depth.}

Given a single calibrated image, we evaluate the metric depth maps predicted by FAR-1 and the baselines.
Without parallax, this task is inherently ambiguous, and models must rely heavily on learned priors to recover metric scale from image cues.
On this task, FAR-1 is on par with the strongest specialist and geometric foundation models.
In absolute relative error (AbsRel; $\downarrow$), it ranks second only to UniK3D~\citep{piccinelli25unik3d:}, slightly outperforms MoGe-3~\citep{kong26moge-3:} and DepthAnything3~\citep{lin25depth}, and is well ahead of other geometric foundation models such as $\pi^3$-X~\citep{wang26pi3:} and MapAnything~\citep{keetha26mapanything:}.
Claude Fable 5.2 is competitive, but the other frontier VLMs still underperform FAR-1, the best geometric foundation models, and monocular specialists.
See \Cref{table:mono_depth} for details.

\paragraph{Rectified stereo.}
Given a rectified stereo pair, we evaluate the metric depth predicted for the left image, measured in disparity space.
Despite having no stereo-specific inductive biases (such as cost volumes or iterative refinement), FAR-1 is on par with the strongest specialist models, outperforming Fast-FoundationStereo~\citep{wen2026fast} and coming close to FoundationStereo~\citep{wen25foundationstereo:} and WAFT-Stereo~\citep{wang2026waft}.
Geometric foundation models fall far behind, with the best of them, Kosmo-GFM~\citep{tang26kosmo-gfm:}, having a mean disparity error (EPE; $\downarrow$) nearly four times that of FAR-1.
The frontier VLMs perform better than the geometric foundation models, likely because the Python tool gives them access to stereo-specific inductive biases, but they still trail FAR-1 and stereo specialists.
See \Cref{table:stereo} for details.

\paragraph{Multi-view stereo.}
Given a sparse set of posed and calibrated images, in which one is the reference image and up to seven are source images, we evaluate the metric depth map predicted for the reference image.
The variable number and arbitrary configuration of the input views make this task more unstructured than rectified stereo.
Without any inductive biases specific to multi-view stereo (\eg, cost volumes), FAR-1 sets a new state of the art by a significant margin, outperforming the best specialist (MVSAnywhere~\citep{izquierdo25mvsanywhere:}), the best geometric foundation models ($\pi^3$-X~\citep{wang26pi3:}, DepthAnything3~\citep{lin25depth} and Kosmo-GFM~\citep{tang26kosmo-gfm:}), and the frontier VLMs.
See \Cref{table:mvs} for details.

\paragraph{Dynamic depth.}

Given posed and calibrated video frames of dynamic scenes, we evaluate the metric depth predicted for each frame.
On this task, FAR-1 also sets a new state of the art, significantly outperforming the next-best geometric foundation models (Kosmo-GFM~\citep{tang26kosmo-gfm:} and DepthAnything3~\citep{lin25depth}) and frontier VLMs.
Beyond metric depth, we also evaluate relative geometric accuracy by rescaling each prediction to the ground-truth scale, where FAR-1 again achieves the best overall performance (\cref{table:dynamic_depth_per_dataset}).

\paragraph{3D reconstruction.}

Given posed and calibrated images (up to 100) of a static scene, we fuse the predicted depth maps into a point cloud and evaluate it against the ground-truth geometry, following DepthAnything3~\citep{lin25depth}.
On this task, FAR-1 also achieves a new state of the art, with the highest mean F-score and the lowest mean Chamfer distance.
The next-best model, DepthAnything3, is slightly behind, while other geometric foundation models and the frontier VLMs are significantly worse.
More details can be found in \Cref{table:recon3d}.

\subsubsection{Camera pose estimation}%
\label{sec:pose_prediction}
\begin{table}[t!]
\centering
\setlength{\tabcolsep}{3pt}
\caption{\textbf{Camera pose estimation.}
Camera poses estimated from images only.
We evaluate the absolute trajectory error, both scale-invariant (ATE) and metric-scale (ATE-m), as well as the pairwise pose AUC (\%).
Results are averaged over the datasets of each group (geometric mean for ATE-m and ATE, arithmetic mean for AUC); per-dataset results in \cref{table:pose_full}.
With tools: VLMs can use a sandboxed Python environment (no learned models, no network).
See \cref{sec:vlm_pose_eval_apx} for more details.
}%
\label{table:pose}
\resizebox{\linewidth}{!}{%
\begin{tabular}{@{}lcccccccccccccccc@{}}
\toprule
& \multicolumn{4}{c}{DA3-static} & \multicolumn{4}{c}{VGGT-$\Omega$ protocol} & \multicolumn{4}{c}{SpatialBench-dynamic, sparse} & \multicolumn{4}{c}{SpatialBench-dynamic, medium} \\
& \multicolumn{4}{c}{\footnotesize(3 datasets, $\leq$100 views)} & \multicolumn{4}{c}{\footnotesize(3 datasets, 10 views)} & \multicolumn{4}{c}{\footnotesize(4 datasets, 3--25 views)} & \multicolumn{4}{c}{\footnotesize(4 datasets, 24--100 views)} \\
\cmidrule(lr){2-5} \cmidrule(lr){6-9} \cmidrule(lr){10-13} \cmidrule(l){14-17}
Method & ATE-m $\downarrow$ & ATE $\downarrow$ & AUC@3 $\uparrow$ & AUC@30 $\uparrow$ & ATE-m $\downarrow$ & ATE $\downarrow$ & AUC@3 $\uparrow$ & AUC@30 $\uparrow$ & ATE-m $\downarrow$ & ATE $\downarrow$ & AUC@3 $\uparrow$ & AUC@30 $\uparrow$ & ATE-m $\downarrow$ & ATE $\downarrow$ & AUC@3 $\uparrow$ & AUC@30 $\uparrow$ \\
\midrule
\multicolumn{17}{@{}l}{\textit{Frontier VLMs, no tools}} \\
Qwen3.8-27B & 1.145 & 0.891 & 0.0 & 3.1 & 2.055 & 0.666 & 0.4 & 6.6 & 1.504 & 0.480 & 0.0 & 3.1 & 1.070 & 0.721 & 0.0 & 4.4 \\
Claude Opus 5.5 & 0.902 & 0.650 & 0.3 & 11.6 & 1.103 & 0.569 & 0.2 & 13.1 & 1.148 & 0.371 & 0.0 & 5.4 & 0.787 & 0.503 & 0.0 & 8.6 \\
Claude Fable 5.2 & 0.561 & 0.473 & 0.8 & 29.8 & 1.604 & 0.490 & 1.0 & 15.2 & 0.845 & 0.420 & 0.0 & 6.3 & 0.495 & 0.372 & 0.3 & 22.6 \\
GPT-6 Astra & 0.445 & 0.380 & 1.5 & 38.8 & 0.577 & 0.360 & 0.8 & 31.0 & 0.711 & 0.314 & 0.0 & 25.7 & 0.529 & 0.352 & 1.6 & 27.6 \\
Gemini 4 Carbon & 0.738 & 0.620 & 0.4 & 13.3 & 0.672 & 0.334 & 1.0 & 26.8 & 0.555 & 0.316 & 0.0 & 16.3 & 0.572 & 0.425 & 0.3 & 16.3 \\
\midrule
\multicolumn{17}{@{}l}{\textit{Frontier VLMs, with tools}} \\
Qwen3.8-27B & 1.316 & 0.869 & 0.1 & 2.2 & 1.577 & 0.670 & 0.1 & 8.3 & 1.049 & 0.468 & 0.8 & 4.5 & 2.295 & 0.727 & 0.0 & 3.5 \\
Claude Opus 5.5 & 0.414 & 0.307 & 14.7 & 58.0 & 0.457 & 0.235 & 12.0 & 54.9 & 0.658 & 0.262 & 5.0 & 24.9 & 0.431 & 0.276 & 8.6 & 45.6 \\
Claude Fable 5.2 & 0.095 & 0.046 & 52.3 & 90.6 & 0.284 & 0.090 & 29.9 & 74.1 & \textbf{0.198} & \textbf{0.046} & 39.2 & \underline{75.1} & \textbf{0.203} & 0.132 & \underline{42.5} & \underline{74.9} \\
GPT-6 Astra & 0.107 & 0.056 & 49.5 & 87.9 & \underline{0.236} & 0.060 & \textbf{46.5} & 80.6 & 0.363 & \underline{0.052} & \textbf{53.9} & \textbf{77.1} & \underline{0.269} & \underline{0.105} & \textbf{45.8} & \textbf{76.1} \\
Gemini 4 Carbon & 0.097 & 0.057 & 61.1 & 88.7 & \textbf{0.224} & 0.064 & 39.9 & 78.9 & \underline{0.305} & 0.073 & \underline{42.8} & 68.9 & 0.272 & 0.182 & 34.5 & 63.9 \\
\midrule
\multicolumn{17}{@{}l}{\textit{Geometric Foundation Models}} \\
CUT3R & 0.271 & 0.220 & 9.9 & 66.6 & 0.730 & 0.237 & 6.1 & 54.5 & 0.712 & 0.344 & 4.3 & 29.1 & 1.093 & 0.435 & 1.4 & 23.3 \\
MapAnything & 0.281 & 0.084 & 26.1 & 84.2 & 0.716 & 0.264 & 6.3 & 51.3 & 1.174 & 0.261 & 3.2 & 29.7 & 1.654 & 0.431 & 5.0 & 28.4 \\
OmniVGGT & \na & 0.078 & 33.5 & 84.6 & \na & 0.129 & 15.0 & 67.8 & \na & 0.164 & 6.1 & 48.5 & \na & 0.285 & 8.4 & 43.6 \\
VGGT & \na & 0.068 & 45.9 & 88.1 & \na & 0.132 & 23.0 & 68.9 & \na & 0.190 & 9.4 & 46.2 & \na & 0.287 & 11.7 & 40.5 \\
$\pi^3$-X & 0.130 & 0.041 & 46.5 & 91.2 & 0.636 & 0.087 & 24.6 & 73.6 & 1.013 & 0.154 & 9.1 & 53.8 & 1.260 & 0.209 & 11.7 & 49.8 \\
DA3-Nested & \underline{0.072} & 0.027 & \textbf{69.3} & \underline{95.6} & 0.286 & 0.086 & 30.5 & 75.0 & 0.434 & 0.117 & 19.5 & 60.5 & 0.452 & 0.167 & 18.6 & 58.9 \\
DA3-Giant & \na & 0.032 & \underline{68.9} & 95.2 & \na & 0.078 & 32.8 & 76.8 & \na & 0.113 & 17.6 & 61.7 & \na & 0.194 & 18.9 & 56.5 \\
VGGT-$\Omega$ & \na & 0.028 & 63.2 & 94.3 & \na & \underline{0.056} & 41.2 & \underline{82.3} & \na & 0.108 & 15.0 & 64.5 & \na & 0.130 & 22.6 & 67.5 \\
Kosmo-GFM & \na & \underline{0.026} & 64.9 & 95.1 & \na & \textbf{0.046} & \underline{42.5} & \textbf{82.6} & \na & 0.079 & 17.5 & 71.2 & \na & \textbf{0.099} & 28.5 & 72.5 \\
$\pi^4$ & 0.152 & \textbf{0.025} & 68.2 & \textbf{95.7} & 0.428 & 0.072 & 29.3 & 74.9 & 1.286 & 0.083 & 14.8 & 68.3 & 1.445 & 0.108 & 26.7 & 71.8 \\
\midrule
FAR-1 & \textbf{0.062} & 0.029 & 52.5 & 93.5 & 0.258 & 0.075 & 29.4 & 75.1 & 0.495 & 0.094 & 10.5 & 67.0 & 0.536 & 0.138 & 17.8 & 67.7 \\
\bottomrule
\end{tabular}%
}
\end{table}

We evaluate FAR-1 on camera pose estimation from uncalibrated images of a static or dynamic scene.
We report the absolute trajectory error after $\operatorname{SE}(3)$ alignment (ATE-m; metric-scale; $\downarrow$) and after $\operatorname{Sim}(3)$ alignment (ATE; scale-invariant;  $\downarrow$), and the pairwise relative-pose AUC at 3$^\circ$ and 30$^\circ$ (AUC@3; $\uparrow$ and AUC@30; $\uparrow$).

Among the geometric foundation models, FAR-1 achieves the lowest metric-scale trajectory error (ATE-m) in two of the four groups, and is competitive with the strongest of them (Kosmo-GFM~\citep{tang26kosmo-gfm:} and $\pi^4$~\citep{wang26pi4:}) in ATE and AUC@30, although it lags in AUC@3 (\cref{table:pose}).
Without tools, the frontier VLMs are far less accurate than FAR-1 and most geometric foundation models.
When they can use tools, they implement structure-from-motion pipelines.
This strategy is considerably expensive, but it does make them the most precise methods on rendered and simulated scenes (Sintel and the robot datasets of SpatialBench-dynamic).
However, it generally does not work as well on real scenes (DA3-static and VGGT-$\Omega$ subsets), where they remain behind the geometric foundation models and FAR-1.
The open-weight Qwen3.8-27B stays close to chance even with tool use.
See \cref{sec:pose_prediction_apx} for details.

\subsubsection{Surface normal estimation}%
\label{sec:experiments_normals_prediction}

We evaluate FAR-1 on surface normal estimation from calibrated monocular images, measured by the mean and median angular error (\cref{table:normals}).
Our model is competitive with the strongest specialist and generalist models, MoGe-3~\citep{kong26moge-3:} and WorldMirror 2.0~\citep{hy-world26hy-world}, and outperforms most others, such as Lotus-2~\citep{he25lotus-2:} and Vision Banana~\citep{gabeur26image}, on average.
Among all non-VLM methods, it has the lowest median angular error on ScanNet and the second-lowest on Sintel after MoGe-3.
The frontier VLMs typically construct the normal maps as piecewise-planar layouts from detected line segments and vanishing directions.
This leads to competitive median errors, with Claude Fable 5.2 even achieving the lowest on iBims-1 and ScanNet, but much higher mean errors, mainly due to especially large errors in non-planar regions.
See \cref{sec:experiments_normals_prediction_apx} for details.

\begin{table}[t!]
\centering
\setlength{\tabcolsep}{3pt}
\caption{
\textbf{Surface normal estimation.}
Mean and median angular error (degrees) of monocular surface normal estimation.
$^{\noPose}$: not conditioned on GT intrinsics (image only).
}%
\label{table:normals}
\resizebox{\linewidth}{!}{%
\begin{tabular}{@{}lcccccccccc@{}}
\toprule
& \multicolumn{2}{c}{DIODE-indoor} & \multicolumn{2}{c}{iBims-1} & \multicolumn{2}{c}{NYUv2} & \multicolumn{2}{c}{ScanNet} & \multicolumn{2}{c}{Sintel} \\
\cmidrule(lr){2-3} \cmidrule(lr){4-5} \cmidrule(lr){6-7} \cmidrule(lr){8-9} \cmidrule(l){10-11}
Method & mean $\downarrow$ & median $\downarrow$ & mean $\downarrow$ & median $\downarrow$ & mean $\downarrow$ & median $\downarrow$ & mean $\downarrow$ & median $\downarrow$ & mean $\downarrow$ & median $\downarrow$ \\
\midrule
\multicolumn{11}{@{}l}{\textit{Specialist Models}} \\
DSINE & 18.1 & 12.8 & 17.1 & 6.1 & 16.4 & 8.4 & 16.2 & 8.3 & 34.9 & 28.1 \\
StableNormal$^{\noPose}$ & \textbf{12.6} & \textbf{7.1} & 17.0 & 7.0 & 17.8 & 10.6 & 16.7 & 10.6 & 38.8 & 32.7 \\
MoGe-2$^{\noPose}$ & 14.5 & 11.5 & 14.7 & 6.0 & 14.7 & \underline{7.5} & \underline{12.8} & 6.5 & 27.8 & 21.5 \\
Lotus-2$^{\noPose}$ & 17.8 & 14.9 & 15.4 & \underline{5.4} & 16.9 & 8.5 & 14.2 & 6.7 & 30.1 & 21.7 \\
MoGe-3$^{\noPose}$ & 14.1 & 11.5 & \underline{14.4} & 6.0 & \underline{14.4} & \textbf{7.4} & 13.0 & 6.8 & \textbf{25.4} & \textbf{18.8} \\
\midrule
\multicolumn{11}{@{}l}{\textit{Generalist Models}} \\
Vision Banana$^{\noPose}$ & \underline{13.8} & 11.6 & -- & -- & 17.8 & 8.9 & 15.1 & 7.5 & -- & -- \\
WorldMirror 2.0$^{\noPose}$ & -- & -- & \textbf{14.2} & 5.6 & \textbf{13.9} & 7.6 & \textbf{12.3} & 6.5 & -- & -- \\
GenCeption$^{\noPose}$ & 14.6 & \underline{10.7} & 15.6 & 6.5 & 16.0 & 8.5 & 15.0 & 8.3 & 30.1 & 23.1 \\
\midrule
\multicolumn{11}{@{}l}{\textit{Frontier VLMs}} \\
GPT-6 Astra & 19.5 & 12.8 & 20.4 & 5.8 & 22.1 & 9.6 & 18.4 & 7.4 & 39.2 & 31.9 \\
Claude Fable 5.2 & 17.2 & 11.6 & 19.4 & \textbf{5.1} & 18.9 & 8.0 & 16.4 & \textbf{6.3} & 37.2 & 30.9 \\
Gemini 4 Carbon & 19.3 & 12.1 & 19.4 & \underline{5.4} & 19.2 & 8.5 & 16.5 & 6.5 & 38.3 & 31.7 \\
\midrule
FAR-1 & 15.9 & 12.5 & 15.3 & 5.8 & 15.3 & 8.6 & \underline{12.8} & \underline{6.4} & \underline{27.6} & \underline{20.6} \\
\bottomrule
\end{tabular}%
}
\end{table}

\subsection{General-Purpose Visual Understanding}%
\label{sec:visual_understanding}

A base model for robotic applications like navigation and manipulation needs to do more than segment objects and estimate 3D geometry.
It also needs to understand the visual world across domains and draw on multimodal context to reason about open-ended questions.
Therefore, we evaluate FAR-1 on six public benchmarks spanning general visual question answering, embodied reasoning, and visual grounding.
We compare with VLM backbones of popular robot navigation and manipulation policies (\cref{sec:vu_vla_backbones}), and with recent open-weight VLMs with comparable or higher per-token compute (\cref{sec:vu_peers}).

For general visual question answering, we use MMBench~1.1~\citep{liu2023mmbench} and MMT-Bench~\citep{ying2024mmtbench}, two multiple-choice benchmarks that together cover a wide range of perception and reasoning skills. These range from fine-grained recognition, OCR, and localization to relational and logical reasoning over one or more images.
For embodied reasoning, ERQA~\citep{team25gemini} asks multiple-choice questions covering spatial, trajectory, action, task, and multi-view reasoning, as well as state estimation and pointing.
EgoPlan2~\citep{qiu2024egoplan2} shows eight frames of an egocentric video of a task in progress and asks the model to choose the next action toward the goal from four possible options.
For visual grounding, RefSpatial~\citep{zhou2025roborefer} and Where2Place~\citep{yuan2024robopoint} ask the model to point to the object or the free space that a spatial instruction describes.
Each model is prompted for points in its family's preferred coordinate format (\cref{apx:vlm_vu_protocol}).

While exploring these benchmarks, we found errors such as wrong answer keys, ambiguous questions, and inaccurate target regions for pointing, which make the scores of all models noisy and sometimes hard to interpret.
We therefore reviewed the six benchmarks and plan to release the reviewed versions where possible.\footnote{\url{https://github.com/amazon-far/far-1-cleaned-benchmarks}}
On ERQA, for example, the review corrected 28 of the 400 answer keys, rewrote 18 questions and dropped 8.
For EgoPlan2, we reviewed a random sample of 150 of its 1,321 questions and kept 119.
For details on how we reviewed the benchmarks, see \cref{apx:vlm_reviewed}.
We report results on the reviewed versions in this section, and on the original versions in \cref{apx:vu_original}, together with two further benchmarks that we did not review, CV-Bench~\citep{tong24cambrian-1:} and EmbSpatial-Bench~\citep{du2024embspatial}.

We evaluate FAR-1 in two inference modes: non-thinking (\texttt{nothink}), where it answers directly, and thinking (\texttt{thinking}), where it reasons before it answers.
We disable tool calls.
Please see \cref{apx:vlm_vu_protocol} for the evaluation settings for this section.

\subsubsection{Comparison with Robot Policy Backbones}%
\label{sec:vu_vla_backbones}

\Cref{table:vu_vla_backbones} compares FAR-1 with VLM backbones that have been incorporated into widely used navigation and manipulation models: PaliGemma-3B~\citep{beyer24paligemma} in $\pi_{0.5}$~\citep{black25pi05}, Gemma-3-4B~\citep{gemmateam25gemma3} in $\pi_{0.7}$~\citep{pi26pi07}, Cosmos-Reason2-2B~\citep{nvidia25cosmosreason2} in GR00T N1.7~\citep{nvidia25gr00tn1}, Qwen3-VL-4B~\citep{bai2025qwen3} in LingBot-VLA 2.0~\citep{wu26lingbotvla2} and LightNav-0~\citep{wang26lightnav0}, Qwen3-VL-8B~\citep{bai2025qwen3} in Qwen-RobotNav-8B~\citep{zhang26qwenrobotnav}, and Molmo2-ER~\citep{clark26molmo2} in MolmoAct2~\citep{fang26molmoact2}.
For each policy, we evaluate its starting VLM checkpoint or the closest available public version.

\begin{table}[t!]
\centering
\setlength{\tabcolsep}{4pt}
\caption{\textbf{FAR-1 vs.\ the VLM backbones of robot policies}, on our reviewed benchmark versions.
Bold and underline: best and second best, excluding FAR-1 (thinking).
Dash: not reported due to model limitations (\cref{apx:vlm_vu_protocol}).}%
\label{table:vu_vla_backbones}
\resizebox{\ifdim\width>\linewidth\linewidth\else\width\fi}{!}{%
\begin{tabular}{@{}llcccccc@{}}
\toprule
 &  & \multicolumn{2}{c}{General VQA} & \multicolumn{2}{c}{Embodied reasoning} & \multicolumn{2}{c}{Visual grounding} \\
\cmidrule(lr){3-4} \cmidrule(lr){5-6} \cmidrule(l){7-8}
Method & Example Policies & MMBench 1.1 & MMT-Bench & ERQA & EgoPlan2 & RefSpatial & Where2Place \\
\multicolumn{2}{@{}l}{\footnotesize Questions} & \footnotesize 1,391 & \footnotesize 739 & \footnotesize 392 & \footnotesize 119 & \footnotesize 200 & \footnotesize 100 \\
\midrule
\multicolumn{8}{@{}l}{\textit{VLM Backbones of Robot Policies}} \\
PaliGemma-3B-mix-448~\citep{beyer24paligemma} & $\pi_{0.5}$~\citep{black25pi05} & 67.2 & 58.7 & 30.6 & \na & 21.9 & 17.0 \\
Gemma-3-4B-it~\citep{gemmateam25gemma3} & $\pi_{0.7}$~\citep{pi26pi07} & 64.8 & 72.7 & 33.2 & 31.9 & 3.0 & 12.5 \\
Cosmos-Reason2-2B~\citep{nvidia25cosmosreason2} & GR00T N1.7~\citep{nvidia25gr00tn1} & 73.2 & 73.6 & 39.3 & 35.3 & 24.5 & 45.9 \\
Qwen3-VL-4B~\citep{bai2025qwen3} & \begin{tabular}[t]{@{}l@{}}LingBot-VLA 2.0~\citep{wu26lingbotvla2},\\LightNav-0~\citep{wang26lightnav0}\end{tabular} & 86.1 & 84.8 & 44.6 & 37.0 & 47.8 & \underline{69.0} \\
Qwen3-VL-8B~\citep{bai2025qwen3} & Qwen-RobotNav-8B~\citep{zhang26qwenrobotnav} & \underline{86.8} & \underline{85.5} & 44.9 & 42.9 & 50.5 & 68.9 \\
Molmo2-ER~\citep{clark26molmo2} & MolmoAct2~\citep{fang26molmoact2} & 84.3 & 80.2 & \underline{48.0} & \underline{47.1} & \underline{61.0} & 62.2 \\
\midrule
FAR-1 (nothink) & (forthcoming) & \textbf{92.0} & \textbf{92.8} & \textbf{55.1} & \textbf{56.3} & \textbf{69.5} & \textbf{78.2} \\
\midrule
FAR-1 (thinking) & (forthcoming) & 94.5 & 95.1 & 69.9 & 65.5 & 83.5 & 84.0 \\
\bottomrule
\end{tabular}}
\end{table}

We compare non-thinking and thinking modes separately against the other backbones.
Answering directly like the other backbones, FAR-1 (\texttt{nothink}) scores highest by a clear margin on all six benchmarks.
FAR-1 (\texttt{thinking}) scores even higher, suggesting untapped headroom for policies that can afford a reasoning step.

\subsubsection{Comparison with Open-Weight VLMs by Per-Token Compute}%
\label{sec:vu_peers}

\begin{figure}[t!]
\centering
\includegraphics[width=\linewidth]{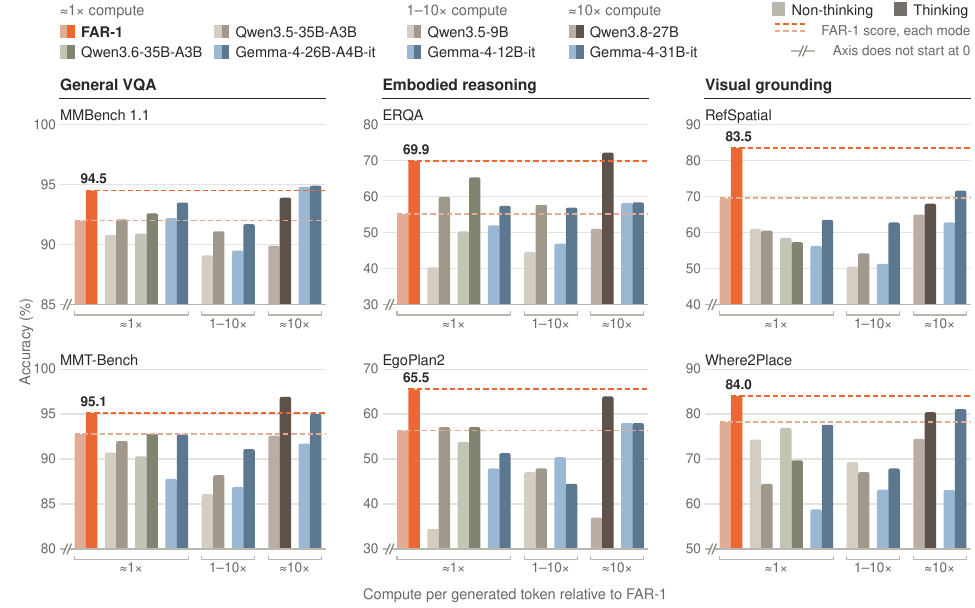}
\caption{\textbf{FAR-1 and open-weight VLMs by per-token compute}, on the reviewed benchmarks of \cref{table:vu_peers}.
Light bars are non-thinking and dark bars thinking; the open-weight models are ordered by compute per generated token relative to FAR-1, in three levels.
Dashed lines mark FAR-1's accuracy in each mode.}%
\label{fig:vu_compute_bars}
\end{figure}

\Cref{table:vu_peers} compares FAR-1 with recent open-weight VLMs in non-thinking and thinking modes.
We group these models by their estimated compute per generated token relative to FAR-1 (\cref{fig:vu_compute_bars}).
For reference, the table also lists four frontier models in thinking mode.
They lead on most benchmarks, but FAR-1 (\texttt{thinking}) remains competitive on visual grounding benchmarks with lower inference cost.

\providecommand{\refapi}[1]{\textcolor{gray}{#1}}
\begin{table}[t!]
\centering
\setlength{\tabcolsep}{4pt}
\caption{\textbf{FAR-1 and open-weight VLMs by per-token compute on reviewed benchmarks.}
Within each mode, the open-weight models are grouped by compute per generated token relative to FAR-1: about $1\times$ (first group), between $1\times$ and $10\times$ (second), and about $10\times$ (third); FAR-1 follows them.
Bold and underlined scores mark the highest and second-highest accuracies in each mode, excluding the gray rows.
Gray text marks frontier API models, listed for reference only.}%
\label{table:vu_peers}
\resizebox{\ifdim\width>0.85\linewidth0.85\linewidth\else\width\fi}{!}{%
\begin{tabular}{@{}lcccccc@{}}
\toprule
& \multicolumn{2}{c}{General VQA} & \multicolumn{2}{c}{Embodied reasoning} & \multicolumn{2}{c}{Visual grounding} \\
\cmidrule(lr){2-3} \cmidrule(lr){4-5} \cmidrule(l){6-7}
Model & MMBench 1.1 & MMT-Bench & ERQA & EgoPlan2 & RefSpatial & Where2Place \\
{\footnotesize Questions} & \footnotesize 1,391 & \footnotesize 739 & \footnotesize 392 & \footnotesize 119 & \footnotesize 200 & \footnotesize 100 \\
\midrule
\multicolumn{7}{@{}l}{\textit{Non-thinking}} \\
Qwen3.5-35B-A3B & 90.8 & 90.7 & 40.3 & 34.5 & 61.0 & 74.3 \\
Qwen3.6-35B-A3B & 90.9 & 90.3 & 50.3 & 53.8 & 58.5 & \underline{76.9} \\
Gemma-4-26B-A4B-it & \underline{92.2} & 87.8 & 52.0 & 47.9 & 56.3 & 58.8 \\
\cmidrule(l){1-7}
Qwen3.5-9B & 89.1 & 86.1 & 44.6 & 47.1 & 50.5 & 69.3 \\
Gemma-4-12B-it & 89.5 & 86.9 & 46.9 & 50.4 & 51.3 & 63.2 \\
\cmidrule(l){1-7}
Qwen3.8-27B & 89.9 & \underline{92.6} & 51.0 & 37.0 & \underline{65.0} & 74.5 \\
Gemma-4-31B-it & \textbf{94.8} & 91.7 & \textbf{58.2} & \textbf{58.0} & 62.8 & 63.1 \\

\midrule
\textbf{FAR-1} & 92.0 & \textbf{92.8} & \underline{55.1} & \underline{56.3} & \textbf{69.5} & \textbf{78.2} \\

\midrule
\midrule

\multicolumn{7}{@{}l}{\textit{Thinking}} \\
Qwen3.5-35B-A3B & 92.1 & 92.0 & 59.9 & 57.1 & 60.5 & 64.5 \\
Qwen3.6-35B-A3B & 92.6 & 92.8 & 65.3 & 57.1 & 57.3 & 69.7 \\
Gemma-4-26B-A4B-it & 93.5 & 92.7 & 57.4 & 51.3 & 63.5 & 77.6 \\
\cmidrule(l){1-7}
Qwen3.5-9B & 91.1 & 88.2 & 57.7 & 47.9 & 54.2 & 67.1 \\
Gemma-4-12B-it & 91.7 & 91.1 & 56.9 & 44.5 & 62.8 & 67.9 \\
\cmidrule(l){1-7}
Qwen3.8-27B & 93.9 & \textbf{96.9} & \textbf{72.2} & \underline{63.9} & 68.0 & 80.4 \\
Gemma-4-31B-it & \textbf{94.9} & 95.0 & 58.4 & 58.0 & \underline{71.6} & \underline{81.1} \\
\midrule
\textbf{FAR-1} & \underline{94.5} & \underline{95.1} & \underline{69.9} & \textbf{65.5} & \textbf{83.5} & \textbf{84.0} \\
\midrule
\multicolumn{7}{@{}l}{\textit{Frontier API models, thinking at reasoning effort xhigh}} \\
\refapi{Claude Fable 5.2} & \refapi{99.3} & \refapi{99.6} & \refapi{86.7} & \refapi{74.8} & \refapi{88.7} & \refapi{94.3} \\
\refapi{Claude Opus 5.5} & \refapi{98.9} & \refapi{99.1} & \refapi{83.2} & \refapi{72.3} & \refapi{78.9} & \refapi{87.8} \\
\refapi{Gemini 4 Carbon} & \refapi{98.7} & \refapi{98.5} & \refapi{90.6} & \refapi{83.2} & \refapi{93.5} & \refapi{96.9} \\
\refapi{GPT-6 Astra} & \refapi{98.3} & \refapi{99.2} & \refapi{87.2} & \refapi{81.5} & \refapi{83.5} & \refapi{89.0} \\
\bottomrule
\end{tabular}}%
\end{table}

Among the models with comparable per-token compute, FAR-1 leads on all six benchmarks in thinking mode.
In non-thinking mode, it leads on all but MMBench~1.1, where it is on par with Gemma-4-26B-A4B-it.
Qwen3.5-9B and Gemma-4-12B-it use $1$--$10\times$ as much compute per token, yet FAR-1 scores higher on every benchmark in both modes.

Against Qwen3.8-27B and Gemma-4-31B-it, which use about 10$\times$ as much compute per token, FAR-1 remains competitive, with its clearest leads over both models on visual grounding.
In non-thinking mode, FAR-1 achieves comparable results on MMBench~1.1 and MMT-Bench, leads Qwen3.8-27B on ERQA, trails Gemma-4-31B-it on EgoPlan2, and scores the highest on RefSpatial and Where2Place.
In thinking mode, it is 0.4 points below Gemma-4-31B-it on MMBench~1.1, outperforms it on the other five benchmarks, and outperforms Qwen3.8-27B on all benchmarks except for MMT-Bench and ERQA\@.

\subsection{Visual Generation}%
\label{sec:visual_generation}

\begin{figure}[t]
\centering
\begin{subfigure}[t]{0.49\linewidth}
\centering
\includegraphics[width=\linewidth]{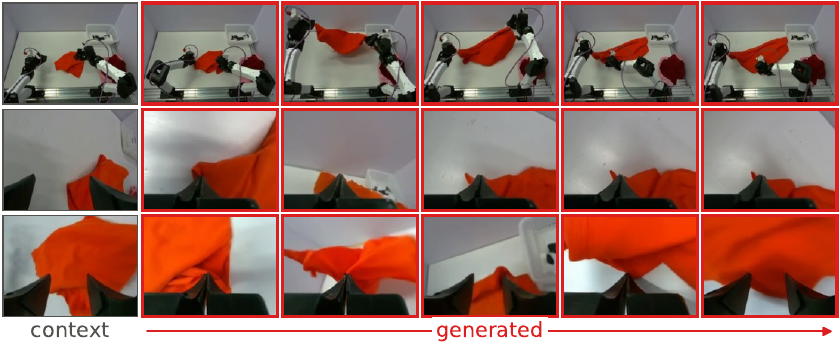}
\caption{``Flatten the tshirt''}%
\label{fig:world_model_samples_rolltshirts}
\end{subfigure}\hfill
\begin{subfigure}[t]{0.49\linewidth}
\centering
\includegraphics[width=\linewidth]{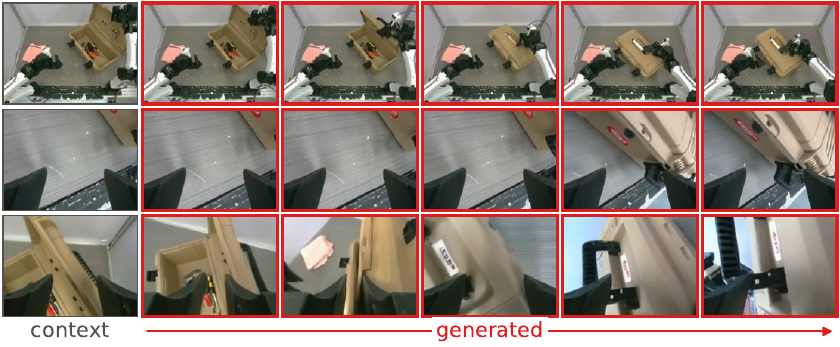}
\caption{``Close the toolbox at the center of the board.''}%
\label{fig:world_model_samples_toolkit}
\end{subfigure}

\medskip
\begin{subfigure}[t]{0.49\linewidth}
\centering
\includegraphics[width=\linewidth]{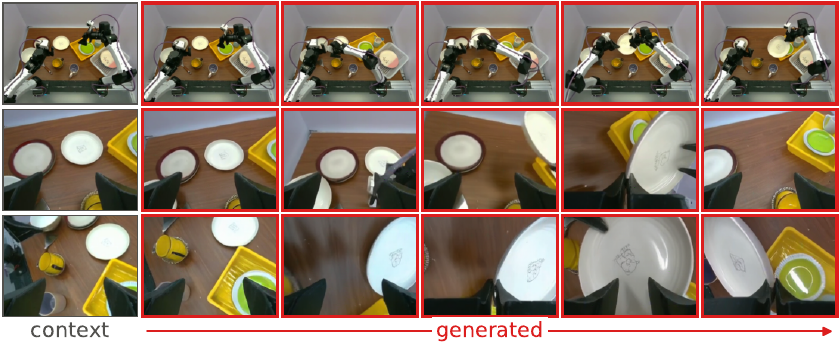}
\caption{``Pick up the plate at the center of the board.''}%
\label{fig:world_model_samples_dishes}
\end{subfigure}\hfill
\begin{subfigure}[t]{0.49\linewidth}
\centering
\includegraphics[width=\linewidth]{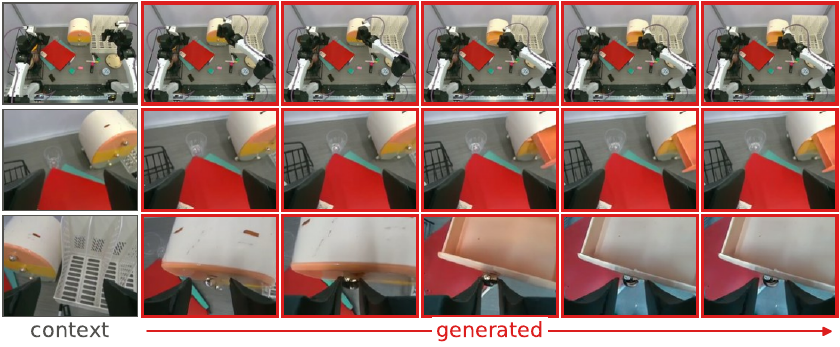}
\caption{``Open the drawer in the storage box.''}%
\label{fig:world_model_samples_desk}
\end{subfigure}

\medskip
\begin{subfigure}[t]{0.49\linewidth}
\centering
\includegraphics[width=\linewidth]{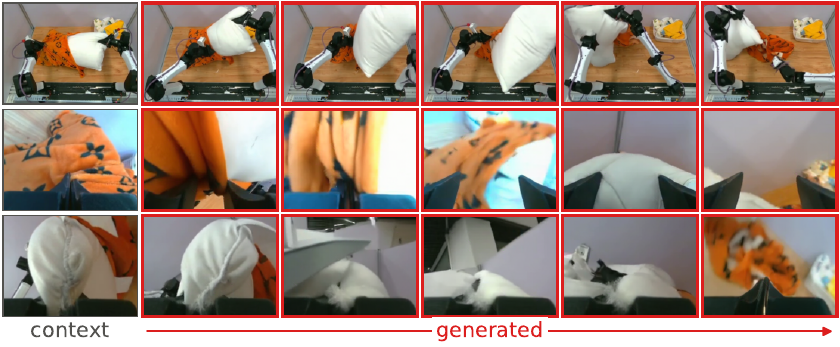}
\caption{``Remove the pillow from the pillowcase.''}%
\label{fig:world_model_samples_pillowcase}
\end{subfigure}\hfill
\begin{subfigure}[t]{0.49\linewidth}
\centering
\includegraphics[width=\linewidth]{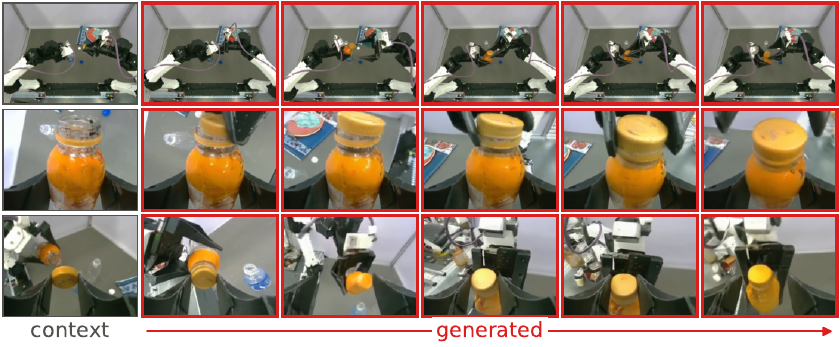}
\caption{``Screw the bottle cap onto the plastic bottle.''}%
\label{fig:world_model_samples_bottlecaps}
\end{subfigure}
\caption{
World-model rollouts generated by FAR-1.
Each panel corresponds to one episode from ABC-130k~\citep{abc2026}; each column is a timestep and each row is a camera (top to bottom: overhead, left wrist, right wrist).
Conditioned on an action (the caption in each panel) and the first frame from each camera, the model autoregressively generates the future frames (red border) for each camera.
}%
\label{fig:world_model_samples}
\vspace{-2mm}
\end{figure}

Since images are represented as discrete tokens, the same transformer that answers questions about a scene can also predict what it will look like.
We use this for world modeling in robotics applications; this ability will be further explored in a future release.
FAR-1 can perform conditional generation of images or videos of possible futures.
Our any-to-any formulation seamlessly supports multi-view video as well.

\Cref{fig:world_model_samples} shows generated rollouts in a tabletop manipulation setting with bimanual arms.
The scenes are from ABC-130k~\citep{abc2026}; this setup has one overhead camera and two wrist cameras.
Conditioned on a text instruction and an initial frame, FAR-1 generates frames autoregressively for each camera at every timestamp.

\subsection{Intelligence vs Effort}%
\label{sec:performance_vs_effort}

We investigate how different methods perform at different compute budgets during inference.
As a case study, we look at segmentation performance on SA-Co/Gold (\cref{table:segmentation}) and 3D reconstruction (\cref{table:depth_across_setups}), both with and without tools/harness.
For segmentation, we use the settings from \cref{sec:open_vocabulary_segmentation}.
For 3D reconstruction, the frontier VLMs output their answer as code in both cases; in the no-tool setting, they are only allowed a single turn to think and generate an answer, and in the with-tools setting they are allowed multiple turns to execute code and see the results before producing their answer.

To directly compare open-weight VLMs, closed-weight VLMs, and non-VLM specialists, we measure inference compute in terms of cost.
We also considered using latency or FLOPs, but we cannot measure these for closed-source models, and token usage, which does not account for differences in model size or architecture.
For FAR-1 and open-weight models (both VLMs like Qwen/Gemma and specialists like SAM 3), we measure the compute used to run the benchmark in GPU-hours (L4 for SAM 3 and FAR-1 (fast), H200 for all others) and convert to cost in USD using on-demand AWS EC2 rates.
For closed-weight models like GPT-6, Claude, and Gemini, we measure the input and output tokens and convert to cost using their respective API prices.

\begin{figure}[t!]
\centering
\includegraphics[width=\linewidth]{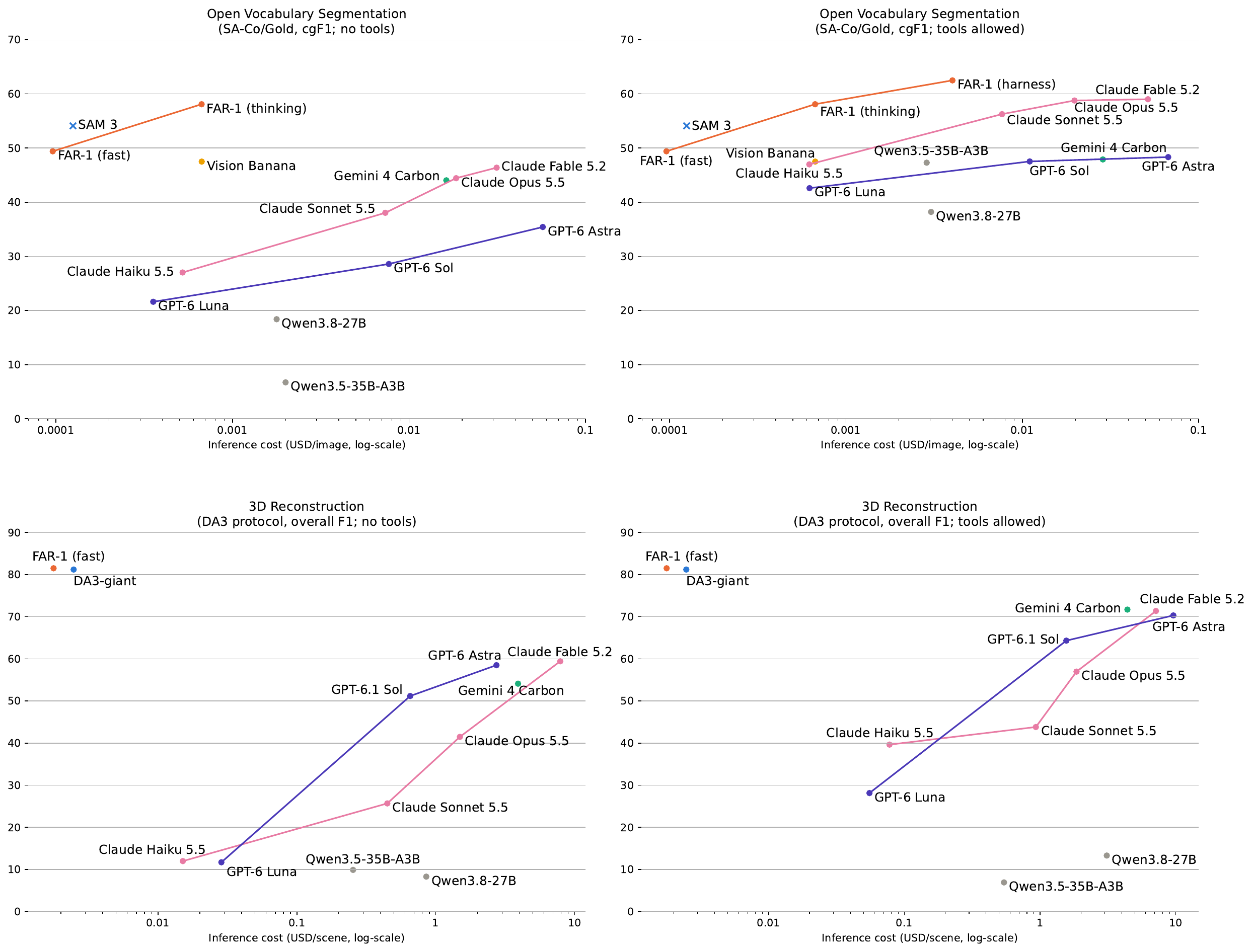}
\caption{
Performance at different inference compute budgets.
Top: open-vocabulary segmentation on SA-Co/Gold, with just the model (left: \emph{no-tools} setting from \Cref{sec:segmentation_results}, no external tools/harness) and with tools/harness allowed (\emph{with-tools} setting from \Cref{sec:segmentation_results}).
Bottom: 3D reconstruction on the DepthAnything3 protocol (\Cref{sec:experiments_reconstruction}), without (left) and with (right) tools.
See \cref{sec:performance_vs_effort} for details about how costs are computed.
FAR-1 is on par with or better than specialists and generalist models at a similar budget, and is much cheaper than frontier VLMs that achieve similar performance.
}%
\label{fig:cost_vs_performance}
\end{figure}

In \cref{fig:cost_vs_performance}, we plot cost per example (in USD) on the horizontal axis and benchmark performance on the vertical axis, grouping different models from the same family (e.g., all the Claude models) to understand the scaling behavior.
On segmentation without tools, FAR-1  outperforms all of the VLMs we evaluated, despite being similar in cost to the cheapest ones (Claude Haiku 5.5 and GPT-6 Luna).
With tools and harness, the VLMs perform significantly better but still fall short. 
FAR-1 (thinking) is within a point of the best VLM (Claude Fable 5.2) at $\sim77\times$ lower cost, and FAR-1 (harness) is about 3.5 points better at $\sim13\times$ lower cost.
On 3D reconstruction, the VLMs improve with tool use, but in both settings they are substantially more expensive than FAR-1 and do not achieve competitive performance.

\subsection{Pre-Training Scaling}%
\label{sec:pt_scaling}

We study how FAR-1 improves as we scale it along two axes: the number of pre-training tokens and the size of the model in terms of total parameters.
For the token axis, we fine-tune each model from a checkpoint of the same pre-training run with the same short supervised fine-tuning (SFT) stage.
With more pre-training tokens, MMBench~1.1 accuracy improves in both non-thinking and thinking modes from 200B to 10T tokens (\cref{table:vu_scaling_pt}).

For the size axis, we compare models from 2B to 60B parameters in non-thinking mode and see that the score improves consistently with more parameters (\cref{table:vu_scaling_pt}).
Together, these results suggest that further increasing pre-training data and model size should yield stronger base models.

\begin{table}[t!]
\centering
\setlength{\tabcolsep}{5pt}
\caption{\textbf{MMBench~1.1 accuracy (\%) as we scale pre-training tokens and model size}, on the reviewed test split.
(a) Checkpoints of one pre-training run, each with the same short SFT (less training than the FAR-1 results in \cref{table:vu_peers}).
(b) Non-thinking accuracy of models of increasing size; the 60B MoE is the 10T model in (a).}%
\label{table:vu_scaling_pt}
\begin{minipage}[t]{0.50\linewidth}
\centering
\textbf{(a)} Pre-training tokens\\[3pt]
\begin{tabular}{@{}lcc@{}}
\toprule
Tokens & Non-thinking & Thinking \\
\midrule
0.2T & 83.0 & 87.3 \\
0.5T & 83.8 & 88.1 \\
1T   & 84.9 & 89.1 \\
2T   & 86.5 & 89.0 \\
5T   & 86.0 & 89.4 \\
10T  & 86.8 & 90.3 \\
\bottomrule
\end{tabular}
\end{minipage}\hfill
\begin{minipage}[t]{0.46\linewidth}
\centering
\textbf{(b)} Model size\\[3pt]
\begin{tabular}{@{}lc@{}}
\toprule
Total parameters & Non-thinking \\
\midrule
2B        & 65.3 \\
7B        & 79.1 \\
14B       & 82.0 \\
60B       & 86.8 \\
\bottomrule
\end{tabular}
\end{minipage}
\end{table}

\subsection{Discrete Tokens for Understanding and Generation}%
\label{sec:discrete_tokens}

FAR-1's MoE Transformer is fully discrete: it reads and predicts tokens of every modality in one sequence, instead of reading continuous visual features and generating images by continuous diffusion.
This keeps training close to that of a large language model and lets us add a modality without changing the architecture or the training infrastructure.
It also raises two problems.
The first is the information bottleneck: a discrete image token carries far fewer bits than a continuous feature, so quantization can discard details that would benefit understanding.
The second is the interference between generation and understanding: training one model to also generate images often hurts its visual understanding~\citep{wu25janus:}.
In this section, we study three design choices that address these issues: which features the tokens encode (\cref{sec:tokenizer_codesign}), how many bits each token carries (\cref{sec:high_bit_rate}), and how the generation loss is added to training (\cref{sec:joint_gen_und}).

\clearpage
\subsubsection{Semantic \vs Visual Features}%
\label{sec:tokenizer_codesign}

\begin{figure}[t]
\centering
\includegraphics[width=0.95\linewidth]{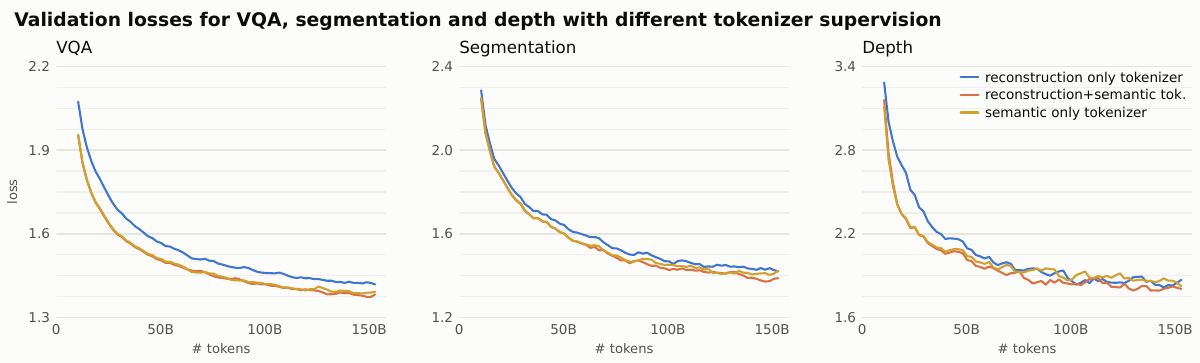}
\caption{
Comparison of validation losses on non-image tokens, as a function of training tokens, on datasets spanning the image understanding (VQA), grounding and localization (Segmentation), and geometry and pose prediction (Depth) domains.
We train a small-scale version of FAR-1 using three versions of down-scaled image tokenizers: a visual tokenizer trained only with a reconstruction decoder, a semantic tokenizer trained only with semantic decoders, and the FAR-1 recipe with both reconstruction and semantic objectives.
All three use 64-bit codebooks.
The FAR-1 image codebook benefits from the rich semantic supervision that the task-specific decoders provide, improving understanding across various domains.
Our mixed tokenizer closely matches the gains of the semantic-only tokenizer while also enabling image and video generation.
}%
\label{fig:abl_recon_vs_sematic_tok}
\end{figure}

We explore how training the codebook with semantic decoders affects the FAR-1 MoE model.
We train three small-scale versions of the vision encoder and codebook without continuous pre-training: one supervised only by visual reconstruction, one with only semantic supervision, and one with both, following our Stage 1/2 recipe (\cref{sec:training_recipe}).
Since the versions without the semantic or the reconstruction decoder have fewer parameters, we match the overall number of bits, the number of steps, and the total compute used.
We then pre-train a downscaled version of the FAR-1 MoE for each of the three configurations.
As seen in \cref{fig:abl_recon_vs_sematic_tok}, training with semantic supervision generally leads to improvements in general-purpose understanding, segmentation, and geometry prediction.
However, with a purely semantic codebook, one cannot decode generated images.
Our mixed visual+semantic regime retains the improvements in understanding but also enables visual generation (\cref{sec:visual_generation}).

\subsubsection{High Bit-Rate Tokens}%
\label{sec:high_bit_rate}

\begin{figure}[t]
\centering
\includegraphics[width=0.5\linewidth]{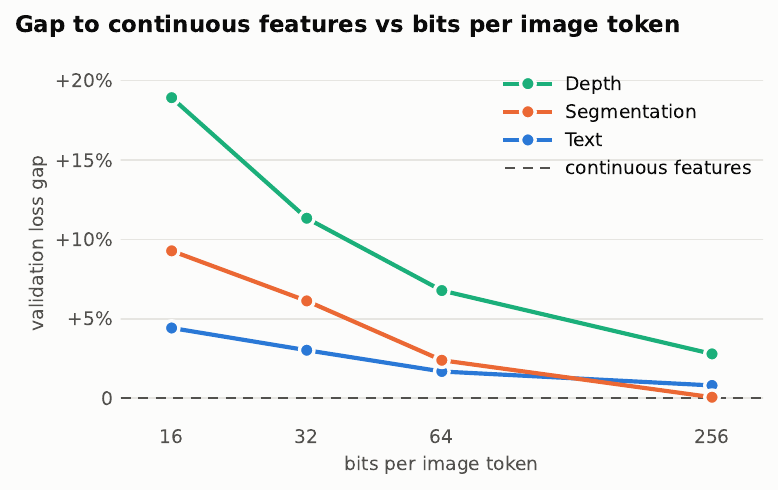}
\caption{
Validation loss on text, segmentation, and depth tokens as a function of the number of bits per image token, relative to the same model reading continuous image features (dashed line).
For all three, the gap closes gradually as the bit rate grows.
All runs use the same small-scale model, only the representation of the input images changes between runs.
}%
\label{fig:bits_vs_continuous}
\end{figure}

A vocabulary that fits in a standard LM head limits a discrete image token to fewer than 18 bits.
Understanding-only models avoid this bottleneck by feeding continuous image features to the language model, but cannot generate images with the same representation.
We study how much of the gap between the two can be closed by raising the bit rate of the tokens instead.

We train the same small-scale model with image tokens of 16, 32, 64 and 256 bits, and compare it to a variant that reads the continuous features before quantization.
Only the representation of the input images changes between these runs.
\Cref{fig:bits_vs_continuous} shows that the validation loss on text, segmentation and depth tokens decreases steadily with the number of bits and gradually approaches that of continuous features.
The gap is largest for depth, which depends most on fine spatial detail.

\subsubsection{Joint Training of Generation and Understanding}%
\label{sec:joint_gen_und}

\begin{figure}[t]
\centering
\includegraphics[width=0.55\linewidth]{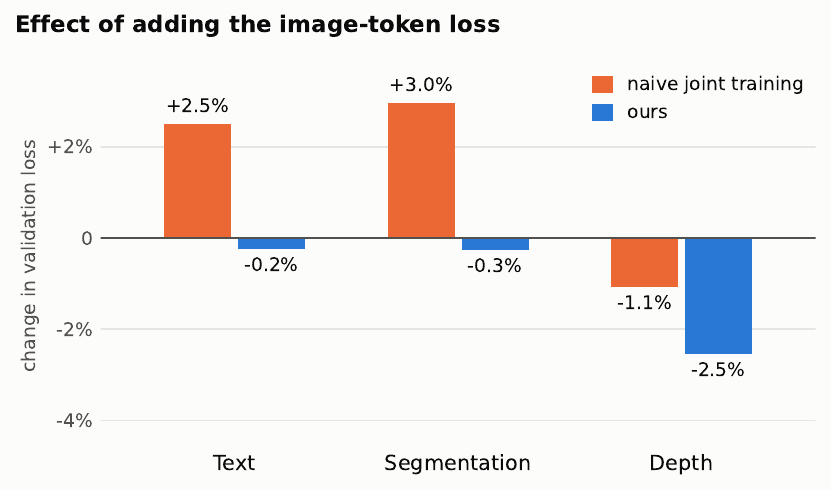}
\caption{
Change in validation loss on text, segmentation, and depth tokens when the loss on image tokens is added, relative to the same model trained without it (lower is better).
Naive joint training raises the text and segmentation losses; our setting leaves both unchanged and lowers the depth loss.
}%
\label{fig:gen_vs_und}
\end{figure}

A fully discrete model is trained to predict image tokens as well as text, which raises the question of whether the generation objective competes with understanding.
We study this with small-scale models trained on the pre-training mixture, comparing two ways of adding the loss on image tokens. The naive joint training setting and ours setting (as used by FAR-1) are compared to the same model trained without the image-token loss.

\Cref{fig:gen_vs_und} shows the resulting change in validation loss.
Naive joint training hurts understanding: the loss on text tokens rises by 2.5\% and the loss on segmentation tokens by 3.0\%.
In our setting, neither loss rises (both change by less than 0.3\%, within the variation between validation draws), and the loss on depth tokens falls by 2.5\%: generation no longer competes with understanding, and it helps dense prediction.

\section{Conclusion}
\label{sec:conclusion}
We introduce FAR-1, a fully-discrete, any-to-any foundation model for robotics and physical intelligence.
We showcase FAR-1's strong performance across a comprehensive range of perception and understanding tasks.
It achieves competitive or state-of-the-art performance across several perception benchmarks, evaluated against both task-specific specialist models and frontier VLMs.
It substantially outperforms the VLM backbones of popular robot policies on visual understanding, embodied reasoning and visual grounding, and also outperforms open-weight VLMs with similar per-token compute.
In future work, we will demonstrate FAR-1's effectiveness in robotic applications, such as locomotion, navigation, and manipulation.

\clearpage
\printendnotes

\bibliographystyle{plainnat-etal}
\bibliography{bib/references}

\appendix
\counterwithin{figure}{section}\renewcommand{\thefigure}{\thesection\arabic{figure}}
\counterwithin{table}{section}\renewcommand{\thetable}{\thesection\arabic{table}}
\clearpage\newpage
\section{Authors}

Listed alphabetically by last name within each section.

\paragraph{Core Contributors by Area:}\mbox{}

Semantic Perception: Ali Athar, Georgia Gkioxari, Vitor Hadad, Eric Jiang, Yang Liu, Nikhil Mishra, Venkat Santhanam, Yaotian Wang, Mark Weber

Geometric Perception: Samuel Gundry, Eldar Insafutdinov, Nikita Karaev, Ziqi Lu, Nikhil Mishra, Zachary Teed, Andrea Vedaldi, Zhuang Xiu, Jenny Zhang

Visual Understanding and Reasoning: Adam Allevato, Cheng Bai, Vitor Hadad, Laurynas Karazija, Jayson King'ori, Qihao Liu, Yang Liu, David Noursi, Jay Thomason, Rangeesh Venkatesan, Zhengyang Wang, Mark Weber, Jeremy Welborn, Yijia Weng, Qihang Yu, Xinyang Zhang

World Modeling: Laurynas Karazija, Qihao Liu, Nikhil Mishra, Zachary Teed, Qihang Yu

Scaling and Architecture: Yang Liu, Zhengyang Wang, Qihang Yu

Infrastructure: Adam Allevato, Xi Chen, Jie Liu, Yang Liu, Nikhil Mishra, David Noursi, Jay Thomason, Rangeesh Venkatesan, Xinyue Wang

\paragraph{FAR-1 technical leadership:} Yang Liu, Nikhil Mishra

\paragraph{FAR leadership:} Pieter Abbeel, Xi Chen, Rocky Duan
\clearpage\newpage
\section{Technical Details}%
\label{sec:technical_details}

\subsection{Segmentation Decoder - runtime scaling}%
\label{sec:segmentation_apx}

\begin{figure}[t]
\centering
\includegraphics[width=0.9\linewidth]{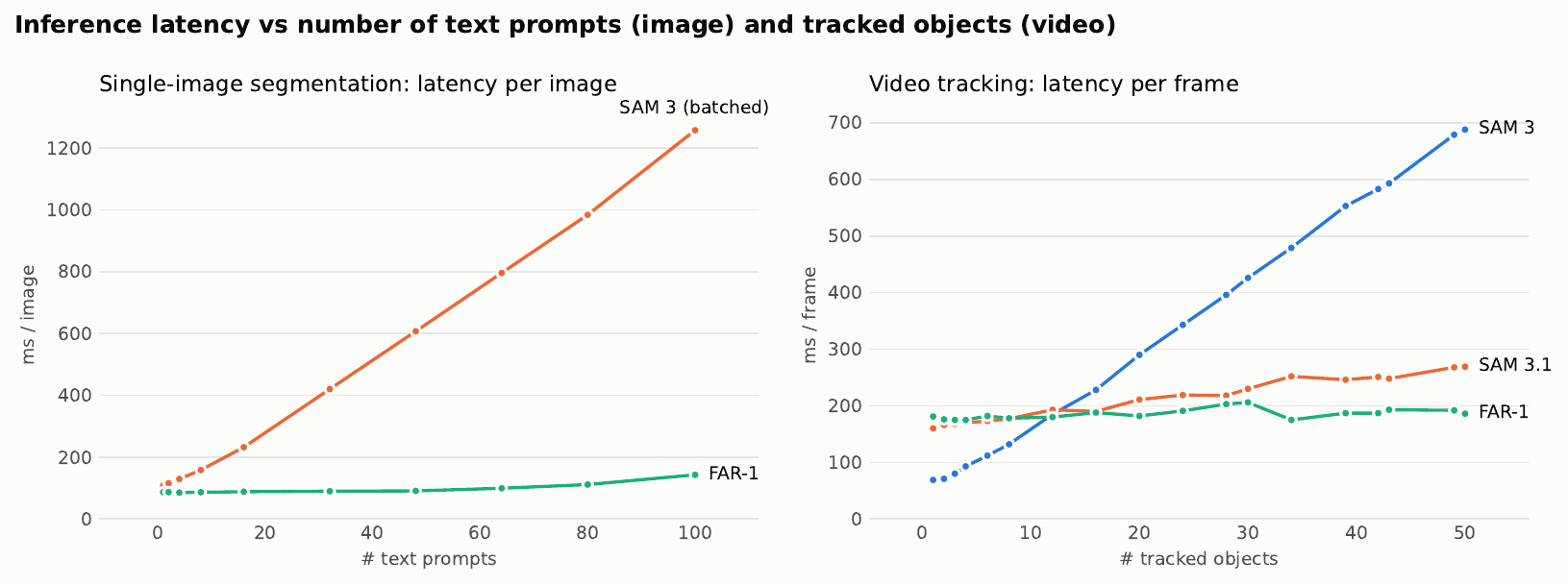}
\caption{
Inference runtime as a function of the number of prompts.
Left: single-image segmentation runtime per image against the number of text prompts.
Right: video segmentation runtime per frame against the number of tracked objects.
FAR-1 processes all prompts jointly in a single forward pass, so its latency stays nearly constant, whereas that of SAM 3 grows with the number of prompts or tracked objects.
All measurements are taken with bf16 on an L40S GPU\@.
}%
\label{fig:segm_tracking_runtime_comparison}
\end{figure}

In this section, we analyze the design of FAR-1's segmentation decoder, exploring how its latency scales with the number of prompts.
When segmentation is done in \texttt{fast} mode, FAR-1 and SAM 3 follow a similar encoder-decoder structure with a comparable number of active parameters.
With one text prompt, their inference latencies are similar.
However, SAM 3 scales linearly with the number of prompts, even when the image features are reused and the detector is run in a batched/vectorized fashion for each prompt.
In contrast, FAR-1's segmentation decoder jointly predicts instances for multiple prompts, so its latency is essentially constant.
See \cref{fig:segm_tracking_runtime_comparison} for a visualization.

The same behavior applies to object tracking.
SAM 3 scales linearly with the number of tracked objects; SAM 3.1's multiplexer improves the slope, but the scaling is still linear.
FAR-1's scaling is near-constant.

\subsection{Geometry Decoder - camera conditioning}%
\label{sec:geometry_camera_conditioning_apx}

As noted in \cref{sec:decoder_geometry}, the geometry decoder can optionally take as input ground-truth camera parameters.
This is done using a 3D extension of RoPE~\citep{su24roformer:} applied to the global self-attention layers of the decoder.
When camera poses or intrinsics are not provided as input, the query and key vectors are unmodified.

Rotary Position Embedding (RoPE)~\citep{su24roformer:} applies positional embeddings multiplicatively to the query and key vectors so that the dot product between a query and a key depends only on their relative positions.
For $d$-dimensional query and key vectors $\boldsymbol{q}, \boldsymbol{k} \in \mathbb{R}^d$ with position $p$, we represent $\boldsymbol{q}$ and $\boldsymbol{k}$ as complex vectors in $\mathbb{C}^{d/2}$ by pairing adjacent dimensions into the complex elements $q_i = \boldsymbol{q}_{2i-1} + j\boldsymbol{q}_{2i}$ (and likewise $k_i$) for $i = 1, \dots, d/2$.
Each complex element of the query and key vectors is then rotated by the angle $\theta_i = \omega_i p$ for predetermined (or learned) frequencies $\omega_1, \dots, \omega_{d/2}$
\begin{equation}
        q_i' = \exp(j\theta_i)\cdot q_i, \qquad \qquad \\
        k_i' = \exp(j\theta_i)\cdot k_i
    \label{eqn:rope}
\end{equation}
where $\exp(\cdot)$ is the complex exponential and $j$ is the imaginary unit.

\begin{figure*}[t]
\centering
\includegraphics[width=0.85\textwidth]{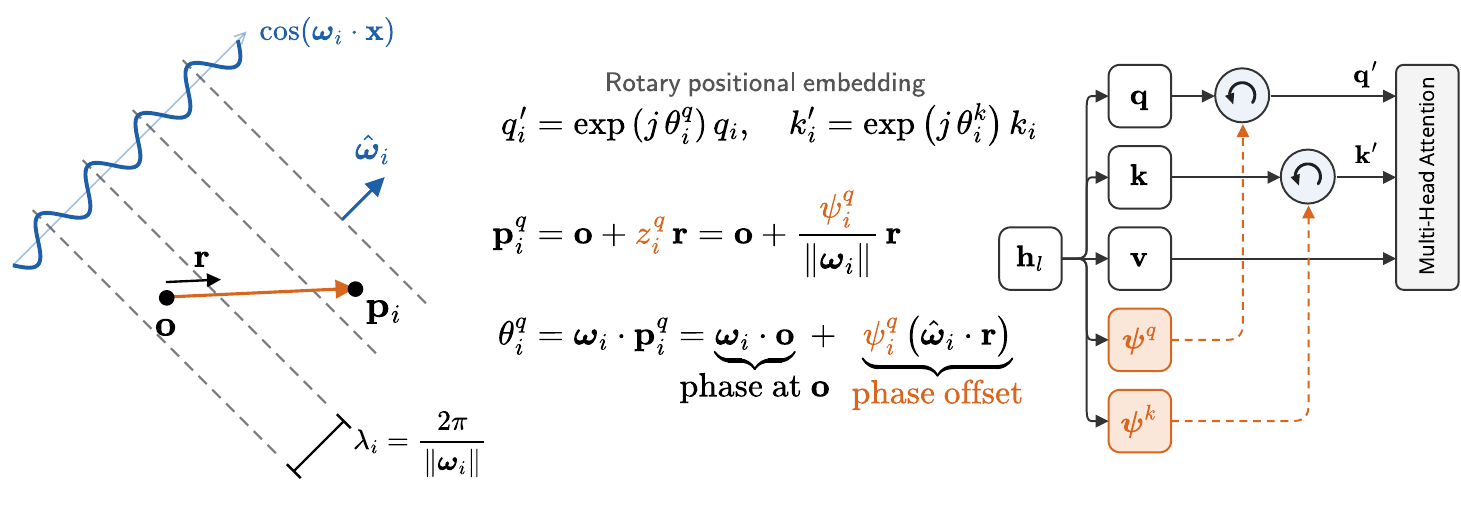}
\caption{Rotary embeddings of camera rays.
When camera intrinsics and poses are known at inference time, we can associate each patch with its viewing ray, specified by the ray origin $\boldsymbol{o}$ (the camera center) and the ray direction $\boldsymbol{r}$.
Each global self-attention layer has a bank of $d / 2$ randomly initialized plane waves.
Each wave $\boldsymbol{\omega}_i$ is parameterized by frequency $\|\boldsymbol{\omega}_i\|$ and direction $\hat{\boldsymbol{\omega}}_i$.
The waves modulate the query and key vectors through a phase shift with angle $\theta_i = \boldsymbol{\omega}_i \cdot (\boldsymbol{o} + z_i \boldsymbol{r})$.
Depth $z_i$ is parameterized in terms of the phase $\psi_i = z_i\|\boldsymbol{\omega}_i\|$ and predicted per element alongside the query, key, and value vectors (right).
The total phase shift $\theta_i$ is the phase at $\boldsymbol{o}$ composed with the predicted phase offset scaled by the dot product between the wave and ray directions (center).}%
\label{fig:3drope}
\end{figure*}

RoPE can be extended to higher dimensions using plane waves~\citep{heo24rotary}.
In the 3D case, each query vector and each key vector has an associated position $\boldsymbol{p} \in \mathbb{R}^3$.
Each plane wave can be represented as a vector $\boldsymbol{\omega}_i \in \mathbb{R}^3$ with frequency $\|\boldsymbol{\omega}_i\|$ and unit direction $\hat{\boldsymbol{\omega}}_i = \boldsymbol{\omega}_i / \|\boldsymbol{\omega}_i\|$.
The phase shift is then computed as the dot product $\theta_i = \boldsymbol{\omega}_i \cdot \boldsymbol{p}$, and the query and key vectors are rotated according to \cref{eqn:rope} and depends only on relative 3D positions.

We extend 3D RoPE to condition the decoder on camera rays, as shown in \cref{fig:3drope}.
When the camera pose and intrinsics are known, we can compute the viewing ray $(\boldsymbol{o}, \boldsymbol{r})$ of each patch, where $\boldsymbol{o}$ is the ray origin (\ie, the center of the camera from which the ray originates) and $\boldsymbol{r}$ is the ray direction, both defined in a world reference frame
($\boldsymbol{r}$ is normalized such that $r_z = 1$ in camera coordinates and then rotated into world coordinates).
A point $\boldsymbol{p}$ on the ray at depth $z$ is then obtained by moving from the origin along the ray scaled by the depth, $\boldsymbol{p} = \boldsymbol{o} + z\boldsymbol{r}$.
Applying RoPE to $\boldsymbol{p}$, we can compute the phase shift
\begin{equation}
    \theta_i = \boldsymbol{\omega}_i \cdot \boldsymbol{p} =
    \boldsymbol{\omega}_i \cdot (\boldsymbol{o} + z\boldsymbol{r})
    = \boldsymbol{\omega}_i \cdot \boldsymbol{o} + z(\boldsymbol{\omega}_i \cdot \boldsymbol{r})
    \label{eqn:ray_rope}
\end{equation}
which consists of two components: the phase at $\boldsymbol{o}$ and the phase offset induced by traveling to depth $z$ along the ray.
Since the registers have no viewing rays, the queries and keys of the registers are not rotated.

There are two issues with this formulation: (1) it requires a single depth estimate per token, and (2) during the backward pass, the gradients of the depth are scaled by $\|\boldsymbol{\omega}_i\|$, leading to unstable training.
We address these issues by predicting $d/2$ depth values $z_i$ per token---one per plane wave---and parameterizing each depth by its phase $\psi_i = z_i\|\boldsymbol{\omega}_i\|$ (in radians), \ie, $z_i = \psi_i / \|\boldsymbol{\omega}_i\| = \lambda_i \psi_i / 2\pi$, where $\lambda_i = 2\pi / \|\boldsymbol{\omega}_i\|$ is the wavelength of the $i$-th plane wave.
We predict separate phase offsets for the query and key vectors, denoted $\psi_i^q$ and $\psi_i^k$.
Plugging this reparameterization into \cref{eqn:ray_rope}, we can express $\theta_i^q$ as the composition of rotations
\begin{equation}
    \theta_i^q
    = \boldsymbol{\omega}_i \cdot \boldsymbol{o} + \frac{\psi_i^q}{\|\boldsymbol{\omega}_i\|}(\boldsymbol{\omega}_i \cdot \boldsymbol{r})
    = \boldsymbol{\omega}_i \cdot \boldsymbol{o} + \psi_i^q(\hat{\boldsymbol{\omega}}_i \cdot \boldsymbol{r})
\end{equation}
with a similar expression for $\theta_i^k$.
The total phase shift $\theta_i^q$ composes the phase at $\boldsymbol{o}$ with the predicted phase offset scaled by the dot product between the wave and ray directions.
The second term no longer depends on the frequency $\|\boldsymbol{\omega}_i\|$, and, since $\psi_i^q$ and $\psi_i^k$ are predicted element-wise, the network does not need to commit to a single depth value.
The phase offset vectors are predicted alongside the query, key, and value vectors, with no intermediate supervision.

\paragraph{Relation to other camera-conditioning methods.}

Several other variants of RoPE~\citep{su24roformer:} have been proposed for camera conditioning.
Most approaches have pursued $\mathrm{SE}(3)$ invariance -- our strategy is invariant to 3D translations but not to rotations.

RayRoPE~\citep{wu26rayrope:} uses camera rays and estimates a per-token depth map and confidence.
The depth is used to compute the per-token 3D point, which is projected into a query camera.
Similarly, URoPE~\citep{xie26urope:} uses a fixed per-head depth anchor to reproject points along the ray into a query frame.
Since both RayRoPE and URoPE reproject points into a query camera, they depend only on the relative transformation between cameras and are invariant to global $\mathrm{SE}(3)$ transformations.
However, these methods either require choosing a query frame or compute RoPE embeddings for all choices of query frame, which incurs a memory overhead.
Our strategy does not require a choice of query frame and uses a set of $d/2$ depth phases per token. Another strategy, P-RoPE~\citep{li2026cameras:}, transforms the key and query vectors using the camera projection matrices and is invariant to the global frame.
While our strategy is not invariant to the global orientation, it can be more expressive.
For example, in P-RoPE, the key and query positional encoding is affine with respect to camera centers, whereas in our strategy the transformation is non-linear.

\clearpage\newpage\section{Additional Benchmark Results}%
\label{sec:benchmark_apx}

\subsection{Segmentation}
\label{sec:segmentation_trajectory_apx}

\begin{figure}[htb!]
  \centering
  \includegraphics[width=\textwidth]{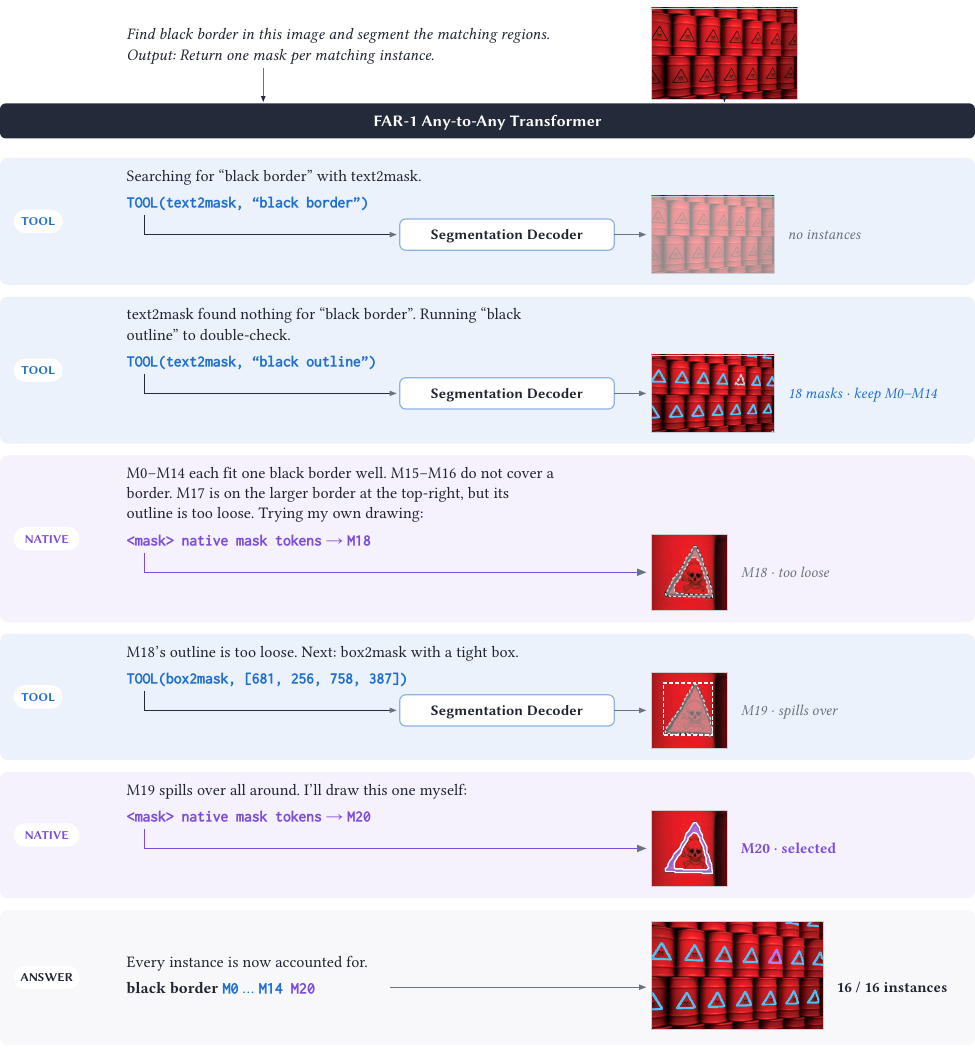}
  \caption{FAR-1 interleaving tool calls with native mask generation (SA-Co/Gold,
  query ``black border'', 16 instances). Tool calls (\textcolor[HTML]{1F6FD1}{\textbf{blue}}) are executed by FAR-1's
  segmentation decoder, and the resulting masks are returned to the model; native masks
  (\textcolor[HTML]{7C4DDB}{\textbf{violet}}) are generated directly as tokens by
  the model. After \texttt{text2mask} finds no instances for the original phrase,
  the model rephrases it, keeps 15 of the returned masks, and rejects a loose one
  (M17); it then rejects its own first draft (M18) and a \texttt{box2mask}
  refinement (M19) before drawing the final mask (M20) itself. Reasoning is quoted
  from the rollout.}
  \label{fig:black_border_trajectory}
\end{figure}

FAR-1 can call its own vision decoders as tools while thinking, and it can also emit masks natively as tokens. 
Fig.~\ref{fig:black_border_trajectory} shows both in a single rollout on an example from SA-CO/Gold.

\subsection{Geometry}%
\label{sec:experiments_geometry_apx}

This section provides a detailed breakdown of the metric depth, camera pose and surface normal estimation results given in \cref{sec:experiments_geometry}.
It also provides additional details on the experimental protocols, assumptions and benchmark metrics.

\subsubsection{Metric depth estimation}%
\label{sec:experiments_reconstruction_apx}

\paragraph{Monocular depth.}
\begin{table}[htb!]
\centering
\setlength{\tabcolsep}{3pt}
\caption{\textbf{Monocular depth.}
$\delta_1$ accuracy (\%) and absolute relative error (AbsRel) of the metric-scale prediction.
Vision Banana: numbers reported by \citet{gabeur26image}; --: not reported or not applicable.
$^{\noPose}$: not conditioned on GT intrinsics (image only).
}%
\label{table:mono_depth}
\resizebox{\linewidth}{!}{%
\begin{tabular}{@{}lcccccccccccccccccc@{}}
\toprule
& \multicolumn{2}{c}{NYUv2}
& \multicolumn{2}{c}{ScanNet++}
& \multicolumn{2}{c}{7-Scenes}
& \multicolumn{2}{c}{iBims-1}
& \multicolumn{2}{c}{DIODE-indoor}
& \multicolumn{2}{c}{ETH3D}
& \multicolumn{2}{c}{KITTI}
& \multicolumn{2}{c}{nuScenes}
& \multicolumn{2}{c}{Mean} \\
\cmidrule(lr){2-3} \cmidrule(lr){4-5} \cmidrule(lr){6-7} \cmidrule(lr){8-9} \cmidrule(lr){10-11} \cmidrule(lr){12-13} \cmidrule(lr){14-15} \cmidrule(lr){16-17} \cmidrule(l){18-19}
Method
& $\delta_1$ \ensuremath{\uparrow} & AbsRel \ensuremath{\downarrow}
& $\delta_1$ \ensuremath{\uparrow} & AbsRel \ensuremath{\downarrow}
& $\delta_1$ \ensuremath{\uparrow} & AbsRel \ensuremath{\downarrow}
& $\delta_1$ \ensuremath{\uparrow} & AbsRel \ensuremath{\downarrow}
& $\delta_1$ \ensuremath{\uparrow} & AbsRel \ensuremath{\downarrow}
& $\delta_1$ \ensuremath{\uparrow} & AbsRel \ensuremath{\downarrow}
& $\delta_1$ \ensuremath{\uparrow} & AbsRel \ensuremath{\downarrow}
& $\delta_1$ \ensuremath{\uparrow} & AbsRel \ensuremath{\downarrow}
& $\delta_1$ \ensuremath{\uparrow} & AbsRel \ensuremath{\downarrow} \\
\midrule
\multicolumn{19}{@{}l}{\textit{Specialist Models}} \\
Metric3Dv2 & 97.2 & 0.066 & 94.9 & 0.083 & 93.1 & 0.084 & 76.9 & 0.181 & 4.0 & 0.477 & 88.0 & 0.123 & \textbf{98.3} & \textbf{0.048} & 86.4 & 0.123 & 79.9 & 0.148 \\
MoGe-2 & \textbf{97.4} & 0.061 & \textbf{97.2} & \textbf{0.055} & 92.8 & 0.086 & 89.2 & 0.105 & 80.4 & 0.148 & \textbf{94.0} & \textbf{0.093} & 89.1 & 0.125 & 83.7 & 0.151 & 90.5 & 0.103 \\
MoGe-3 & 97.2 & 0.066 & 96.7 & 0.058 & \textbf{97.2} & \textbf{0.068} & 92.0 & 0.096 & 74.8 & 0.179 & 91.0 & 0.112 & 92.5 & 0.105 & 83.1 & 0.149 & 90.6 & 0.104 \\
UniK3D & 97.2 & \textbf{0.060} & 96.5 & 0.064 & 93.5 & 0.090 & 95.3 & 0.080 & 87.6 & 0.117 & 92.1 & 0.109 & 98.1 & 0.055 & \textbf{90.6} & \textbf{0.119} & \textbf{93.9} & \textbf{0.087} \\
DepthAnything3 & 96.3 & 0.073 & 96.0 & 0.067 & 94.5 & 0.081 & 95.6 & \textbf{0.076} & 81.4 & 0.133 & 78.7 & 0.140 & 93.5 & 0.082 & 82.4 & 0.157 & 89.8 & 0.101 \\
\midrule
\multicolumn{19}{@{}l}{\textit{Geometric Foundation Models}} \\
MapAnything & 39.4 & 0.313 & 69.4 & 0.208 & 28.1 & 0.401 & 84.1 & 0.134 & 61.4 & 0.212 & 71.3 & 0.175 & 91.5 & 0.104 & 61.5 & 0.216 & 63.3 & 0.221 \\
$\pi^3$-X & 97.0 & 0.071 & 90.7 & 0.101 & 93.7 & 0.089 & 92.0 & 0.098 & 74.5 & 0.174 & 47.4 & 0.291 & 16.8 & 0.282 & 16.0 & 0.338 & 66.0 & 0.180 \\
$\pi^4{}^{\noPose}$ & 84.5 & 0.117 & 82.4 & 0.133 & 87.1 & 0.118 & 78.8 & 0.156 & 58.5 & 0.216 & 60.8 & 0.264 & 73.6 & 0.183 & 70.6 & 0.198 & 74.5 & 0.173 \\
\midrule
\multicolumn{19}{@{}l}{\textit{Generalist Models}} \\
Vision Banana$^{\noPose}$ & 94.8 & 0.081 & \na & \na & \na & \na & 93.4 & 0.078 & \textbf{91.7} & 0.108 & 93.5 & 0.103 & 91.5 & 0.107 & 64.3 & 0.219 & \na & \na \\
\midrule
\multicolumn{19}{@{}l}{\textit{Frontier VLMs}} \\
GPT-6 Astra & 88.9 & 0.114 & 88.2 & 0.123 & 88.3 & 0.118 & 86.4 & 0.116 & 79.5 & 0.155 & 85.6 & 0.129 & 88.9 & 0.101 & 73.3 & 0.225 & 84.9 & 0.135 \\
Claude Opus 5.5 & 78.2 & 0.160 & 82.7 & 0.147 & 72.7 & 0.194 & 79.0 & 0.151 & 77.9 & 0.154 & 78.8 & 0.161 & 83.4 & 0.130 & 69.1 & 0.242 & 77.7 & 0.167 \\
Claude Fable 5.2 & 93.5 & 0.086 & 92.8 & 0.087 & 93.3 & 0.089 & 92.6 & 0.087 & 88.6 & \textbf{0.103} & 93.5 & 0.095 & 90.2 & 0.094 & 75.1 & 0.201 & 89.9 & 0.105 \\
Gemini 4 Carbon & 90.8 & 0.107 & 86.4 & 0.129 & 91.6 & 0.122 & 89.4 & 0.117 & 80.7 & 0.140 & 87.6 & 0.148 & 88.4 & 0.107 & 75.4 & 0.232 & 86.3 & 0.138 \\
Qwen3.8-27B & 51.7 & 0.410 & 44.7 & 0.627 & 43.5 & 0.585 & 49.9 & 0.725 & 42.9 & 0.482 & 43.9 & 0.427 & 67.4 & 0.257 & 53.2 & 0.416 & 49.7 & 0.491 \\
\midrule
FAR-1 & 95.5 & 0.074 & 94.6 & 0.068 & 96.2 & \textbf{0.068} & \textbf{96.4} & \textbf{0.076} & 77.2 & 0.136 & 80.1 & 0.150 & 95.3 & 0.073 & 82.1 & 0.143 & 89.7 & 0.099 \\
\bottomrule
\end{tabular}}%
\end{table}

Given a single calibrated image, we evaluate the metric depth maps predicted by FAR-1 and the baselines.
In \cref{table:mono_depth}, we report the \emph{$\delta_1$ accuracy}~\citep{ladicky14pulling}, \ie, the percentage of pixels for which $\max(\hat d/d, d/\hat d) < 1.25$, and the \emph{absolute relative error} (AbsRel)~\citep{saxena09make3d:}, \ie, the mean of $|\hat d - d|/d$, where $\hat d$ and $d$ are the predicted and ground-truth depths of a pixel.
Both metrics are computed over the pixels with valid ground truth~\citep{eigen14depth}.

We benchmark on eight datasets with a total of $19764$ images.
NYUv2~\citep{silberman12indoor}, iBims-1~\citep{koch18evaluation}, the indoor split of DIODE~\citep{vasiljevic19diode:}, KITTI~\citep{geiger12are-we-ready} and nuScenes~\citep{caesar20nuscenes:} follow the split used by \citet{piccinelli25unik3d:}, while ETH3D~\citep{schops17a-multi-view}, ScanNet++~\citep{yeshwanth23scannet:} and 7-Scenes~\citep{shotton13scene} use the split of \citet{lin25depth}.
Ground truth depth and intrinsics for 7-Scenes were re-estimated following \citet{brachmann21limits}.

We compare FAR-1 to specialist models (Metric3Dv2~\citep{hu24metric3d}, MoGe-2~\citep{wang25moge-2:}, MoGe-3~\citep{kong26moge-3:}, UniK3D~\citep{piccinelli25unik3d:} and DepthAnything3~\citep{lin25depth}), geometric foundation models (MapAnything~\citep{keetha26mapanything:}, $\pi^3$-X~\citep{wang26pi3:} and $\pi^4$~\citep{wang26pi4:}), the generalist model Vision Banana~\citep{gabeur26image} and frontier VLMs (GPT-6 Astra, Claude Fable 5.2, Gemini 4 Carbon and Qwen3.8-27B)\@.
For DepthAnything3, we evaluate its monocular metric model, DA3Metric-Large.
For closed-weight Vision Banana, we use the numbers reported by~\citet{gabeur26image}, which cover six of the eight datasets.
The ground-truth intrinsics are given to all models that can accept them; only Vision Banana and $\pi^4$ cannot.
\citet{piccinelli25unik3d:} originally evaluated UniK3D without intrinsics, so our UniK3D scores are higher than theirs.
A dense depth map cannot practically be returned as text, so each VLM is given a sandboxed Python environment and writes code to construct its depth map.

FAR-1 is on par with the strongest specialist models and the generalist Vision Banana, and outperforms the geometric foundation models.
Averaged over the eight datasets, its AbsRel is second only to that of UniK3D, and its $\delta_1$ is within one point of those of MoGe-2, MoGe-3 and DepthAnything3.
Over the six datasets on which Vision Banana is reported, FAR-1 is slightly better in AbsRel (0.109 \vs 0.116) and close in $\delta_1$ (87.8 \vs 88.2).

The frontier VLMs are less accurate than FAR-1 on average, except for Claude Fable 5.2, which matches FAR-1 in $\delta_1$ (89.9 \vs 89.7) and comes close in AbsRel (0.105 \vs 0.099).
This is mostly due to ETH3D and DIODE, where Claude Fable 5.2 and GPT-6 Astra outperform FAR-1 in $\delta_1$; on the other six datasets, FAR-1 remains more accurate.

The VLMs obtain these results in a very different way from the other models.
Inspecting their tool calls, we find that, rather than predicting depth pixel by pixel, they write a program that models the scene: they typically fit planes to the ground, walls and ceiling using the intrinsics and an estimated horizon or vanishing directions, outline objects by pixel coordinates, and assign each object a depth, often derived from where it touches the ground.
The metric scale comes from prior knowledge, either an assumed camera height (e.g., 1.65\,m on KITTI) or the size of a familiar object such as a door or a table.
The resulting depth maps are plausible in layout and scale, but coarse: surfaces are piecewise planar, and small objects are merged or missing.
More details about the VLM harness and an analysis of how GPT-6 Astra estimates depth can be found in \cref{sec:vlm_depth_eval_apx}.

\paragraph{Rectified stereo.}
\begin{table}[htb!]
\providecommand{\pmbelow}[2]{\begin{tabular}[t]{@{}c@{}}#1\\[-3pt]{\footnotesize$\pm$#2}\end{tabular}}
\centering
\setlength{\tabcolsep}{3pt}
\caption{\textbf{Rectified stereo.}
Bad-2 (\%) and EPE (px) over all valid GT pixels, occluded pixels included.
Avg.\ EPE\@: mean EPE over the five datasets, excluding Booster-Q (ToM), whose pixels are a subset of Booster-Q (all).
Avg.\ rank: mean over the six datasets of each method's EPE rank.
Latency: mean forward-pass time per ETH3D image pair on one NVIDIA L40S (batch size 1, 16-bit precision, fp16 or bf16; each method at its own input resolution).
All methods are given GT intrinsics and stereo poses, except those marked $^{\noPose}$, which are not camera-conditioned (images only).
$^{\dataSubset}$: evaluated on a subset due to the high cost of a full run (all of ETH3D and Middlebury-Q and a random 25\% subset of KITTI-2012, KITTI-2015 and Booster-Q); below a sampled result, $\pm$: half-width of its 95\% confidence interval (bootstrap over the subset).
}%
\label{table:stereo}
\resizebox{\linewidth}{!}{%
\begin{tabular}{@{}llccccccccccccccc@{}}
\toprule
& & \multicolumn{2}{c}{ETH3D}
& \multicolumn{2}{c}{Middlebury-Q}
& \multicolumn{2}{c}{KITTI-2012}
& \multicolumn{2}{c}{KITTI-2015}
& \multicolumn{2}{c}{Booster-Q (all)}
& \multicolumn{2}{c}{Booster-Q (ToM)} & & & \\
\cmidrule(lr){3-4} \cmidrule(lr){5-6} \cmidrule(lr){7-8} \cmidrule(lr){9-10} \cmidrule(lr){11-12} \cmidrule(lr){13-14}
& Method
& bad-2 \ensuremath{\downarrow} & EPE \ensuremath{\downarrow}
& bad-2 \ensuremath{\downarrow} & EPE \ensuremath{\downarrow}
& bad-2 \ensuremath{\downarrow} & EPE \ensuremath{\downarrow}
& bad-2 \ensuremath{\downarrow} & EPE \ensuremath{\downarrow}
& bad-2 \ensuremath{\downarrow} & EPE \ensuremath{\downarrow}
& bad-2 \ensuremath{\downarrow} & EPE \ensuremath{\downarrow}
& \raisebox{0pt}[0pt]{\begin{tabular}[b]{@{}c@{}}Avg.\\EPE \ensuremath{\downarrow}\end{tabular}}
& \raisebox{0pt}[0pt]{\begin{tabular}[b]{@{}c@{}}Avg.\\rank \ensuremath{\downarrow}\end{tabular}}
& \raisebox{0pt}[0pt]{\begin{tabular}[b]{@{}c@{}}Time\\(ms) \ensuremath{\downarrow}\end{tabular}} \\
\midrule
\multicolumn{17}{@{}l}{\textit{Specialist Models}} \\
(a) & FoundationStereo$^{\noPose}$ & \underline{0.43} & \underline{0.17} & \underline{2.61} & \underline{0.49} & \textbf{4.28} & \textbf{0.67} & \underline{5.37} & \textbf{0.86} & \textbf{4.27} & 0.96 & 28.35 & 4.40 & \underline{0.63} & \underline{2.17} & 366 \\
(b) & Fast-FoundationStereo$^{\noPose}$ & 0.98 & 0.25 & 4.42 & 0.75 & 4.54 & 0.70 & 5.92 & 0.92 & 6.61 & 1.54 & 36.82 & 6.84 & 0.83 & 5.33 & \underline{88} \\
(c) & WAFT-Stereo$^{\noPose}$ & \textbf{0.31} & \textbf{0.15} & \textbf{2.19} & \textbf{0.43} & \underline{4.50} & \underline{0.69} & \textbf{5.33} & \underline{0.88} & 6.27 & \underline{0.92} & 22.80 & 3.27 & \textbf{0.61} & \textbf{1.83} & 118 \\
(d) & Stereo Anywhere$^{\noPose}$ & 0.66 & 0.24 & 4.84 & 0.67 & 6.02 & 0.83 & 7.10 & 0.97 & 9.01 & 1.21 & 45.10 & 4.55 & 0.78 & 4.50 & 412 \\
(e) & MVSAnywhere & 1.79 & 0.58 & 10.53 & 1.16 & 51.95 & 2.51 & 58.17 & 2.84 & 17.49 & 1.83 & 59.16 & 5.63 & 1.79 & 9.17 & 275 \\
\midrule
\multicolumn{17}{@{}l}{\textit{Geometric Foundation Models}} \\
(f) & VGGT$^{\noPose}$ & 42.96 & 4.95 & 73.74 & 13.10 & 67.65 & 4.82 & 81.36 & 6.96 & 82.53 & 9.00 & 85.26 & 11.90 & 7.77 & 15.83 & 109 \\
(g) & VGGT-$\Omega^{\noPose}$ & 31.19 & 2.23 & 77.88 & 15.23 & 73.47 & 5.52 & 67.39 & 4.42 & 80.37 & 7.29 & 83.06 & 10.18 & 6.94 & 14.83 & \textbf{72} \\
(h) & MapAnything & 48.73 & 2.27 & 92.35 & 14.52 & 40.50 & 2.40 & 29.54 & 1.90 & 90.20 & 11.13 & 96.24 & 17.91 & 6.44 & 14.00 & 94 \\
(i) & $\pi^3$-X & 80.16 & 4.11 & 53.63 & 4.85 & 88.02 & 5.36 & 92.33 & 7.43 & 70.48 & 4.28 & 74.45 & 6.82 & 5.21 & 14.17 & 164 \\
(j) & $\pi^4{}^{\noPose}$ & 35.36 & 2.56 & 74.73 & 11.23 & 60.77 & 3.95 & 53.51 & 3.32 & 80.58 & 8.87 & 84.94 & 11.35 & 5.98 & 14.17 & 188 \\
(k) & DepthAnything3 & 14.99 & 1.16 & 32.14 & 2.28 & 69.88 & 4.33 & 77.87 & 5.01 & 55.33 & 2.95 & 60.90 & 4.49 & 3.14 & 11.50 & 144 \\
(l) & Kosmo-GFM & 14.18 & 1.12 & 52.86 & 4.49 & 55.57 & 3.06 & 46.44 & 2.56 & 55.58 & 4.01 & 76.77 & 7.51 & 3.05 & 11.83 & 128 \\
\midrule
\multicolumn{17}{@{}l}{\textit{Frontier VLMs}} \\
(m) & Qwen3.8-27B$^{\dataSubset}$ & 37.90 & 21.56 & 57.09 & 17.56 & \pmbelow{36.62}{6.81} & \pmbelow{24.98}{19.70} & \pmbelow{42.16}{7.37} & \pmbelow{23.38}{17.97} & \pmbelow{71.83}{5.46} & \pmbelow{43.96}{8.73} & \pmbelow{81.65}{4.77} & \pmbelow{45.16}{11.25} & \pmbelow{26.29}{5.99} & 18.00 & -- \\
(n) & Claude Opus 5.5$^{\dataSubset}$ & 2.18 & 0.39 & 18.45 & 2.10 & \pmbelow{10.76}{1.39} & \pmbelow{1.20}{0.13} & \pmbelow{11.99}{1.20} & \pmbelow{1.32}{0.10} & \pmbelow{21.92}{3.52} & \pmbelow{2.76}{0.50} & \pmbelow{53.10}{7.58} & \pmbelow{5.43}{1.60} & \pmbelow{1.55}{0.11} & 9.17 & -- \\
(o) & Claude Fable 5.2$^{\dataSubset}$ & 0.94 & 0.27 & 12.34 & 1.54 & \pmbelow{7.56}{0.84} & \pmbelow{0.93}{0.08} & \pmbelow{9.79}{1.00} & \pmbelow{1.16}{0.09} & \pmbelow{8.50}{1.81} & \pmbelow{1.12}{0.24} & \pmbelow{\textbf{20.67}}{6.35} & \pmbelow{\underline{2.19}}{1.04} & \pmbelow{1.00}{0.05} & 5.33 & -- \\
(p) & GPT-6 Astra$^{\dataSubset}$ & 1.53 & 0.29 & 12.27 & 1.57 & \pmbelow{6.85}{0.77} & \pmbelow{0.93}{0.09} & \pmbelow{8.91}{0.99} & \pmbelow{1.12}{0.09} & \pmbelow{12.84}{2.67} & \pmbelow{2.33}{0.92} & \pmbelow{45.63}{7.90} & \pmbelow{7.41}{2.75} & \pmbelow{1.25}{0.19} & 7.75 & -- \\
(q) & Gemini 4 Carbon$^{\dataSubset}$ & 2.15 & 0.34 & 14.42 & 1.72 & \pmbelow{8.33}{0.80} & \pmbelow{0.99}{0.08} & \pmbelow{9.95}{1.08} & \pmbelow{1.16}{0.09} & \pmbelow{11.73}{3.11} & \pmbelow{2.60}{1.59} & \pmbelow{27.52}{7.21} & \pmbelow{4.48}{2.21} & \pmbelow{1.36}{0.32} & 7.58 & -- \\
\midrule
(r) & FAR-1 & 0.61 & 0.20 & 5.87 & 0.77 & 7.90 & 1.02 & 9.31 & 1.05 & \underline{5.46} & \textbf{0.80} & \underline{20.71} & \textbf{2.10} & 0.77 & 3.83 & 126 \\
\bottomrule
\end{tabular}}%
\end{table}

Given a rectified stereo pair, we evaluate the metric depth predicted for the left image, measured in disparity space.

In \cref{table:stereo}, we report the \emph{end-point error} (EPE)~\citep{otte94optical,baker11a-database}, \ie, the mean absolute difference in pixels between the predicted and ground-truth disparities, and the \emph{bad-2 error}~\citep{boykov98markov,scharstein02a-taxonomy}, \ie, the percentage of pixels where this difference exceeds 2 pixels, both computed over all the pixels with valid ground truth, including occluded ones.

We benchmark on the training splits of five datasets, ETH3D~\citep{schops17a-multi-view}, Middlebury~\citep{scharstein2014high}, KITTI 2012 and 2015~\citep{geiger12are-we-ready,menze15object} and Booster~\citep{zamaramirez2024booster} (664 image pairs in total), following the zero-shot protocol of Fast-FoundationStereo~\citep{wen2026fast} and WAFT-Stereo~\citep{wang2026waft}.
To our knowledge, all compared models are zero-shot on these datasets.
For Middlebury and Booster, we use the quarter-resolution images and ground truth, following Fast-FoundationStereo.
All disparities are evaluated at the resolution of the ground truth, and the metrics are computed per image and averaged over the images of each dataset.

We compare FAR-1 to specialist models (FoundationStereo~\citep{wen25foundationstereo:}, Fast-FoundationStereo~\citep{wen2026fast}, WAFT-Stereo~\citep{wang2026waft}, Stereo Anywhere~\citep{bartolomei2025stereo} and the multi-view stereo model MVSAnywhere~\citep{izquierdo25mvsanywhere:}), which build inductive biases such as cost volumes and iterative refinement into their architecture, geometric foundation models (VGGT~\citep{wang25vggt}, VGGT-$\Omega$~\citep{wang26vggt-omega}, MapAnything~\citep{keetha26mapanything:}, $\pi^3$-X~\citep{wang26pi3:}, $\pi^4$~\citep{wang26pi4:}, DepthAnything3~\citep{lin25depth} and Kosmo-GFM~\citep{tang26kosmo-gfm:}) and frontier VLMs (GPT-6 Astra, Claude Fable 5.2, Gemini 4 Carbon, Claude Opus 5.5 and Qwen3.8-27B)\@.
For DepthAnything3 and Kosmo-GFM, we evaluate DA3-Nested and the camera-conditioned Kosmo-GFM model.

The stereo specialists directly predict disparity from the rectified image pair.
All other models predict depth and are also conditioned on the ground-truth camera parameters, except VGGT, VGGT-$\Omega$ and $\pi^4$, which take only the image pair as input.
For evaluation, we use the ground-truth focal length $f$ in pixels and baseline $b$ to convert their predicted depth $z$ into the disparity $fb/z$.
On Middlebury, where the two cameras have different principal points, we add $c_x^\mathrm{L} - c_x^\mathrm{R}$ to the disparity, where $c_x^\mathrm{L}$ and $c_x^\mathrm{R}$ are the $x$-coordinates of the principal points of the left and right cameras.
Since geometric foundation models typically do not work well when the two principal points differ, we pad their images so that the principal points are centered.
Most geometric foundation models either predict depth only up to scale or predict metric depth that is generally inaccurate in scale without alignment.
We therefore rescale their depth by the ratio of the ground-truth to the predicted baseline, except for Kosmo-GFM, which already predicts depth in the scale of the input poses.
FAR-1 requires neither of these adjustments, as it accommodates off-center principal points and natively and accurately predicts depth in metric scale.

Averaged over the five datasets, FAR-1 is on par with the strongest specialist models, outperforming Fast-FoundationStereo and coming close to WAFT-Stereo and FoundationStereo in EPE\@.
It also has the lowest EPE on both Booster-Q splits, with about half the EPE of FoundationStereo and a third lower than that of WAFT-Stereo on the transparent and mirror (ToM) regions, indicating its robustness to transparent and reflective surfaces.
FAR-1 is also about three times faster than FoundationStereo and Stereo Anywhere, about twice as fast as MVSAnywhere, and slightly slower than WAFT-Stereo and Fast-FoundationStereo.
Geometric foundation models generally fall far behind on this task, with the best of them, Kosmo-GFM, having an average EPE nearly four times that of FAR-1.

The frontier VLMs trail FAR-1 and the stereo specialists, but, except for Qwen3.8-27B, are more accurate than the geometric foundation models.
Inspecting their tool calls, we find that they typically call the semi-global block matching function of OpenCV (\texttt{cv2.StereoSGBM}), followed by filtering and refinement steps, including plane fitting, which gives them the stereo-specific inductive biases that the geometric foundation models lack.

\paragraph{Multi-view stereo.}
\begin{table}[htb!]
\providecommand{\pmbelow}[2]{\begin{tabular}[t]{@{}c@{}}#1\\[-3pt]{\footnotesize$\pm$#2}\end{tabular}}
\centering
\setlength{\tabcolsep}{6pt}
\caption{\textbf{Multi-view stereo.}
Depth estimation on the RMVD benchmark (MVSAnywhere protocol: GT intrinsics and poses, no depth range, no alignment to the GT depth) with two source-view selections.
(A) Quasi-optimal source views (the RMVD protocol, as reported by RMVD and MVSAnywhere).
(B) All views: each method is given the reference view and its 7 most covisible source views in one call (no oracle).
AbsRel (\%) and inlier ratio \ensuremath{\tau} (\%, $\delta$ accuracy with threshold 1.03).
$^{\noPose}$: not camera-conditioned (images only).
$^{\depthRange}$: given the GT depth range of each sample (oracle).
$^{\dataSubset}$: frontier VLM, one agent session per sample (the images, GT intrinsics and poses in the prompt, up to 4 sandboxed Python calls, no learned models), evaluated on a random 25\% subset of each dataset (146 samples) over the samples with a valid prediction; below each result, $\pm$: 95\% confidence interval.
}%
\label{table:mvs}
\resizebox{.92\linewidth}{!}{%
\begin{tabular}{@{}llcccccccccccc@{}}
\toprule
& & \multicolumn{2}{c}{ETH3D}
& \multicolumn{2}{c}{DTU}
& \multicolumn{2}{c}{T\&T}
& \multicolumn{2}{c}{KITTI}
& \multicolumn{2}{c}{ScanNet}
& \multicolumn{2}{c}{Mean} \\
\cmidrule(lr){3-4} \cmidrule(lr){5-6} \cmidrule(lr){7-8} \cmidrule(lr){9-10} \cmidrule(lr){11-12} \cmidrule(l){13-14}
& Method
& AbsRel \ensuremath{\downarrow} & \ensuremath{\tau} \ensuremath{\uparrow}
& AbsRel \ensuremath{\downarrow} & \ensuremath{\tau} \ensuremath{\uparrow}
& AbsRel \ensuremath{\downarrow} & \ensuremath{\tau} \ensuremath{\uparrow}
& AbsRel \ensuremath{\downarrow} & \ensuremath{\tau} \ensuremath{\uparrow}
& AbsRel \ensuremath{\downarrow} & \ensuremath{\tau} \ensuremath{\uparrow}
& AbsRel \ensuremath{\downarrow} & \ensuremath{\tau} \ensuremath{\uparrow} \\
\midrule
\multicolumn{14}{@{}l}{\textbf{(A) Quasi-optimal source views}} \\
\midrule
\multicolumn{14}{@{}l}{\textit{Specialist Models}} \\
(a) & MVSFormer$^{\depthRange}$ & 3.31 & 90.29 & 1.22 & 92.66 & 3.54 & 87.60 & 5.92 & 58.61 & 9.20 & 36.40 & 4.64 & 73.11 \\
(b) & MVSFormer++$^{\depthRange}$ & 3.69 & 88.86 & 1.38 & 91.82 & 3.17 & 88.03 & 5.16 & 60.17 & 7.99 & 37.82 & 4.28 & 73.34 \\
(c) & MVSAnywhere & 1.27 & 93.18 & 1.27 & 94.98 & 2.12 & 90.45 & 3.24 & \underline{68.81} & 3.79 & 61.93 & 2.34 & 81.87 \\
\midrule
\multicolumn{14}{@{}l}{\textit{Geometric Foundation Models}} \\
(d) & VGGT$^{\noPose}$ & 1.91 & 84.49 & \underline{0.97} & \textbf{96.64} & 2.05 & 85.53 & 4.94 & 53.08 & 3.61 & 63.89 & 2.70 & 76.73 \\
(e) & VGGT-$\Omega^{\noPose}$ & 1.29 & 92.43 & 1.43 & 92.73 & 1.81 & 90.34 & 3.66 & 61.67 & 3.61 & 62.75 & 2.36 & 79.98 \\
(f) & MapAnything & 2.61 & 73.24 & 24.28 & 37.13 & 2.82 & 80.06 & 4.56 & 52.09 & 3.98 & 59.03 & 7.65 & 60.31 \\
(g) & OmniVGGT & 1.71 & 87.29 & 1.63 & 88.17 & 1.77 & 89.24 & 6.56 & 48.05 & 3.53 & \underline{71.38} & 3.04 & 76.83 \\
(h) & $\pi^3$-X & \underline{1.14} & 93.17 & 1.11 & 96.21 & \underline{1.53} & \underline{91.92} & \underline{3.03} & 67.94 & 3.43 & 63.73 & \underline{2.05} & \underline{82.59} \\
(i) & $\pi^4{}^{\noPose}$ & 1.54 & 88.17 & 1.83 & 86.85 & 1.81 & 89.78 & 3.38 & 66.14 & \underline{3.38} & 62.72 & 2.39 & 78.74 \\
(j) & DepthAnything3 & 1.99 & \underline{94.49} & 1.25 & \underline{96.27} & 2.79 & 88.73 & 4.53 & 55.46 & 3.48 & 65.13 & 2.81 & 80.02 \\
(k) & Kosmo-GFM & 1.82 & 89.59 & 1.44 & 94.77 & 3.01 & 84.42 & 4.92 & 54.47 & 4.23 & 56.63 & 3.09 & 75.98 \\
\midrule
(q) & FAR-1 & \textbf{0.53} & \textbf{98.75} & \textbf{0.85} & 96.14 & \textbf{1.16} & \textbf{95.62} & \textbf{2.80} & \textbf{73.52} & \textbf{2.39} & \textbf{79.31} & \textbf{1.55} & \textbf{88.67} \\
\midrule[\heavyrulewidth]
\multicolumn{14}{@{}l}{\textbf{(B) All views}} \\
\midrule
\multicolumn{14}{@{}l}{\textit{Specialist Models}} \\
(a) & MVSFormer$^{\depthRange}$ & 5.97 & 88.87 & \underline{1.44} & 92.02 & 3.71 & 87.84 & 10.67 & 57.90 & 12.60 & 31.44 & 6.88 & 71.61 \\
(b) & MVSFormer++$^{\depthRange}$ & 5.43 & 88.20 & 1.67 & 90.58 & 4.24 & 87.95 & 7.61 & 58.27 & 10.02 & 34.50 & 5.80 & 71.90 \\
(c) & MVSAnywhere & 2.37 & 91.29 & 1.50 & 93.92 & 2.41 & 89.26 & 4.81 & 60.15 & \underline{5.66} & \underline{48.99} & 3.35 & 76.72 \\
\midrule
\multicolumn{14}{@{}l}{\textit{Geometric Foundation Models}} \\
(d) & VGGT$^{\noPose}$ & 6.02 & 55.94 & 1.73 & 87.54 & 2.86 & 75.01 & 10.26 & 39.17 & 9.24 & 31.38 & 6.02 & 57.81 \\
(e) & VGGT-$\Omega^{\noPose}$ & \underline{1.87} & 84.21 & 2.77 & 70.88 & 2.28 & 84.28 & 4.72 & 53.31 & 8.94 & 32.40 & 4.12 & 65.02 \\
(f) & MapAnything & 3.63 & 62.68 & 30.68 & 13.20 & 3.31 & 71.47 & 6.18 & 36.27 & 6.12 & 36.92 & 9.98 & 44.11 \\
(g) & OmniVGGT & 3.55 & 69.39 & 3.19 & 62.30 & 2.48 & 77.91 & 11.53 & 21.25 & 9.76 & 34.71 & 6.10 & 53.11 \\
(h) & $\pi^3$-X & 2.17 & 79.88 & 2.36 & 79.27 & 2.03 & 84.32 & 4.41 & 52.78 & 9.69 & 21.82 & 4.13 & 63.61 \\
(i) & $\pi^4{}^{\noPose}$ & 2.64 & 70.07 & 3.10 & 66.58 & 2.72 & 79.11 & 5.73 & 51.89 & 9.95 & 26.79 & 4.83 & 58.89 \\
(j) & DepthAnything3 & 2.76 & 84.88 & 1.84 & \underline{94.35} & 3.58 & 84.17 & 5.68 & 44.35 & 6.26 & 39.52 & 4.03 & 69.45 \\
(k) & Kosmo-GFM & 2.36 & 83.30 & 1.84 & 92.26 & 3.44 & 83.02 & 6.47 & 45.63 & 7.01 & 37.29 & 4.22 & 68.30 \\
\midrule
\multicolumn{14}{@{}l}{\textit{Frontier VLMs}} \\
(l) & Qwen3.8-27B$^{\dataSubset}$ & \pmbelow{86.74}{26.54} & \pmbelow{16.89}{4.69} & \pmbelow{48.05}{11.35} & \pmbelow{17.22}{6.30} & \pmbelow{85.10}{32.12} & \pmbelow{17.77}{10.63} & \pmbelow{138.26}{60.80} & \pmbelow{20.47}{5.29} & \pmbelow{40.63}{5.53} & \pmbelow{10.99}{2.75} & \pmbelow{79.75}{15.33} & \pmbelow{16.67}{2.91} \\
(m) & Claude Opus 5.5$^{\dataSubset}$ & \pmbelow{7.84}{2.40} & \pmbelow{67.54}{7.60} & \pmbelow{2.25}{0.87} & \pmbelow{88.83}{4.06} & \pmbelow{8.95}{6.17} & \pmbelow{80.18}{7.32} & \pmbelow{6.21}{1.11} & \pmbelow{57.19}{6.00} & \pmbelow{10.00}{1.35} & \pmbelow{33.45}{3.75} & \pmbelow{7.05}{1.43} & \pmbelow{65.44}{2.70} \\
(n) & Claude Fable 5.2$^{\dataSubset}$ & \pmbelow{1.93}{0.62} & \pmbelow{\underline{91.58}}{3.04} & \pmbelow{\textbf{1.00}}{0.45} & \pmbelow{94.19}{3.01} & \pmbelow{\underline{1.93}}{0.57} & \pmbelow{\underline{92.68}}{2.54} & \pmbelow{\underline{3.72}}{0.54} & \pmbelow{\textbf{65.24}}{6.19} & \pmbelow{6.54}{0.96} & \pmbelow{41.66}{4.53} & \pmbelow{\underline{3.02}}{0.30} & \pmbelow{\underline{77.07}}{1.83} \\
(o) & GPT-6 Astra$^{\dataSubset}$ & \pmbelow{2.59}{1.14} & \pmbelow{89.18}{3.40} & \pmbelow{1.89}{0.72} & \pmbelow{89.16}{3.96} & \pmbelow{2.40}{0.74} & \pmbelow{92.27}{2.43} & \pmbelow{5.73}{1.25} & \pmbelow{61.20}{6.46} & \pmbelow{7.35}{1.31} & \pmbelow{44.02}{4.62} & \pmbelow{3.99}{0.49} & \pmbelow{75.17}{1.98} \\
(p) & Gemini 4 Carbon$^{\dataSubset}$ & \pmbelow{2.71}{0.83} & \pmbelow{87.27}{4.17} & \pmbelow{2.10}{1.10} & \pmbelow{88.38}{4.86} & \pmbelow{2.75}{1.49} & \pmbelow{90.73}{3.60} & \pmbelow{5.67}{1.19} & \pmbelow{62.66}{6.56} & \pmbelow{8.93}{1.37} & \pmbelow{36.74}{3.86} & \pmbelow{4.43}{0.55} & \pmbelow{73.16}{2.12} \\
\midrule
(q) & FAR-1 & \textbf{0.60} & \textbf{98.54} & \textbf{1.00} & \textbf{95.89} & \textbf{1.30} & \textbf{95.13} & \textbf{3.52} & \underline{64.62} & \textbf{3.64} & \textbf{61.83} & \textbf{2.01} & \textbf{83.20} \\
\bottomrule
\end{tabular}}%
\end{table}

Given a sparse set of posed and calibrated images of a scene that remains mostly static across the images, of which one is the reference image and up to seven are source images, we evaluate the metric depth map predicted for the reference image.

In \cref{table:mvs}, following \citet{schroppel2022benchmark}, we report AbsRel, defined as for monocular depth but expressed as a percentage, and the \emph{inlier ratio} $\tau$~\citep{uhrig17sparsity}, \ie, the percentage of pixels for which $\max(\hat d/d, d/\hat d) < 1.03$, where $\hat d$ and $d$ are the predicted and ground-truth depths of a pixel.
This is equivalent to the $\delta_k$ accuracy with threshold $1.25^k$ for $k \approx 0.13$, whereas the $\delta_1$ accuracy used for monocular depth has $k = 1$.

We benchmark on the Robust Multi-View Depth Benchmark (RMVD)~\citep{schroppel2022benchmark}, which contains 576 samples from ETH3D~\citep{schops17a-multi-view}, DTU~\citep{jensen2014large}, Tanks and Temples (T\&T)~\citep{knapitsch17tanks}, KITTI~\citep{geiger12are-we-ready} and ScanNet~\citep{dai17scannet:}, following the evaluation protocol of MVSAnywhere~\citep{izquierdo25mvsanywhere:}.
We consider two source-view selections, quasi-optimal and all-views.
The quasi-optimal selection, used by RMVD and MVSAnywhere, is an oracle that, for each sample, ranks the source views by the AbsRel of each reference--source pair against the ground truth and keeps the best of the top one to seven.
In the all-views selection, each model is given the seven most covisible source views in a single call.
Due to the high cost of the multiple calls per sample in the quasi-optimal selection, we evaluate the frontier VLMs only with the all-views selection, on a random 25\% subset of the samples.

We compare FAR-1 to specialist models (MVSAnywhere~\citep{izquierdo25mvsanywhere:}, MVSFormer~\citep{cao2022mvsformer} and MVSFormer++~\citep{fu2024mvsformer++}), geometric foundation models (VGGT~\citep{wang25vggt}, VGGT-$\Omega$~\citep{wang26vggt-omega}, MapAnything~\citep{keetha26mapanything:}, OmniVGGT~\citep{peng25omnivggt:}, $\pi^3$-X~\citep{wang26pi3:}, $\pi^4$~\citep{wang26pi4:}, DepthAnything3~\citep{lin25depth} and Kosmo-GFM~\citep{tang26kosmo-gfm:}) and frontier VLMs (GPT-6 Astra, Claude Fable 5.2, Gemini 4 Carbon, Claude Opus 5.5 and Qwen3.8-27B)\@.
For DepthAnything3 and Kosmo-GFM, we evaluate DA3-Nested and the camera-conditioned Kosmo-GFM model.

All models are conditioned on the ground-truth camera poses and intrinsics, except, as in rectified stereo, VGGT, VGGT-$\Omega$ and $\pi^4$, which take only the images as input.
MVSFormer and MVSFormer++ are also given the ground-truth depth range of each sample, an oracle input that the other models do not receive.
As in rectified stereo, we rescale the depth of the geometric foundation models, here so that the average distance between the center of the reference camera and those of the source cameras matches that of the ground-truth cameras, except for Kosmo-GFM, which already predicts depth in the scale of the input poses.
FAR-1 again requires no such alignment.

FAR-1 sets a new state of the art with both view selections, with the lowest average AbsRel and the highest average $\tau$.
With quasi-optimal views, its average AbsRel is about a quarter lower than that of the best geometric foundation model, $\pi^3$-X, and a third lower than that of MVSAnywhere.
With all views, where the other models degrade more, its average AbsRel is half that of the best geometric foundation model, DA3-Nested, and 40\% lower than that of MVSAnywhere.
It has the lowest AbsRel on every dataset with both selections, and the highest $\tau$ on all datasets except DTU with quasi-optimal views and KITTI with all views.

The frontier VLMs trail FAR-1 at a much higher cost, but the strongest of them are competitive with the other models.
Claude Fable 5.2 has a lower average AbsRel than MVSAnywhere and all geometric foundation models, and GPT-6 Astra is on par with DA3-Nested.
Inspecting their tool calls, we find that they typically construct cost volumes followed by semi-global matching, and refine the result with segmentation and geometric priors.
Their median cost ranges from \$0.62 (Claude Opus 5.5) to \$6.57 (Claude Fable 5.2) per sample.

\paragraph{Dynamic depth.}
\begin{table*}[htb!]
\centering
\setlength{\tabcolsep}{2pt}
\caption{\textbf{Dynamic depth.}
Per-dataset $\delta_1$ accuracy and absolute relative error (AbsRel).
We evaluate both the raw metric predictions (\textit{Metric scale}) and the predictions after aligning each scene to the ground truth with a single median scale (\textit{After alignment}), following~\cite{peng26spatialbench:}.
Models that do not predict metric depth appear only in \textit{After alignment}.
For SpatialBench, we keep only the datasets on which, to our knowledge, all compared models are zero-shot.
The mean weights all datasets equally, counting each SpatialBench dataset once as the mean of its sparse and medium results.
$^{\noPose}$: not camera-conditioned (images only).}%
\label{table:dynamic_depth_per_dataset}
\resizebox{\linewidth}{!}{%
\begin{tabular}{@{}lcccccccccccccccccccccccc@{}}
\toprule
& \multicolumn{6}{c}{VGGT-$\Omega$ protocol  (10 views)} & \multicolumn{8}{c}{SpatialBench-dynamic, sparse (3--25 views)} & \multicolumn{8}{c}{SpatialBench-dynamic, medium (24--100 views)} & \multicolumn{2}{c}{Mean} \\
\cmidrule(lr){2-7} \cmidrule(lr){8-15} \cmidrule(lr){16-23} \cmidrule(l){24-25}
& \multicolumn{2}{c}{Sintel} & \multicolumn{2}{c}{TUM-Dyn.} & \multicolumn{2}{c}{DyCheck} & \multicolumn{2}{c}{RLBench} & \multicolumn{2}{c}{RoboLab} & \multicolumn{2}{c}{RoboTwin} & \multicolumn{2}{c}{TUM} & \multicolumn{2}{c}{RLBench} & \multicolumn{2}{c}{RoboLab} & \multicolumn{2}{c}{RoboTwin} & \multicolumn{2}{c}{TUM} & \multicolumn{2}{c}{(7 datasets)} \\
\cmidrule(lr){2-3} \cmidrule(lr){4-5} \cmidrule(lr){6-7} \cmidrule(lr){8-9} \cmidrule(lr){10-11} \cmidrule(lr){12-13} \cmidrule(lr){14-15} \cmidrule(lr){16-17} \cmidrule(lr){18-19} \cmidrule(lr){20-21} \cmidrule(lr){22-23}
Method & $\delta_1\!\uparrow$ & AbsRel$\downarrow$ & $\delta_1\!\uparrow$ & AbsRel$\downarrow$ & $\delta_1\!\uparrow$ & AbsRel$\downarrow$ & $\delta_1\!\uparrow$ & AbsRel$\downarrow$ & $\delta_1\!\uparrow$ & AbsRel$\downarrow$ & $\delta_1\!\uparrow$ & AbsRel$\downarrow$ & $\delta_1\!\uparrow$ & AbsRel$\downarrow$ & $\delta_1\!\uparrow$ & AbsRel$\downarrow$ & $\delta_1\!\uparrow$ & AbsRel$\downarrow$ & $\delta_1\!\uparrow$ & AbsRel$\downarrow$ & $\delta_1\!\uparrow$ & AbsRel$\downarrow$ & $\delta_1\!\uparrow$ & AbsRel$\downarrow$ \\
\midrule
\multicolumn{25}{@{}l}{\textit{Metric scale}} \\
DA3-Nested & 62.6 & 0.320 & 89.4 & 0.128 & 95.0 & 0.073 & 83.1 & 0.150 & 78.5 & 0.186 & 73.9 & 0.257 & 92.3 & 0.104 & 81.3 & 0.146 & 87.1 & 0.106 & 77.0 & 0.226 & 94.6 & 0.098 & 83.0 & 0.165 \\
$\pi^3$-X & 20.3 & 1.154 & 48.9 & 0.218 & 15.4 & 0.799 & 0.2 & 3.151 & 0.5 & 2.440 & 2.7 & 7.209 & 67.3 & 0.178 & 0.1 & 4.073 & 0.0 & 3.140 & 0.9 & 7.757 & 55.2 & 0.190 & 21.2 & 2.320 \\
MapAnything & 55.2 & 0.550 & 86.6 & 0.120 & 96.0 & 0.088 & 59.4 & 0.401 & 54.9 & 0.538 & 23.7 & 2.438 & \textbf{95.6} & 0.103 & 33.7 & 0.785 & 15.4 & 0.798 & 8.1 & 3.043 & \textbf{95.8} & 0.094 & 61.6 & 0.694 \\
Any4D & 32.9 & 0.666 & 40.6 & 0.331 & 3.6 & 0.630 & 2.0 & 2.618 & 0.2 & 2.688 & 0.5 & 4.359 & 52.1 & 0.327 & 0.3 & 3.677 & 0.0 & 3.597 & 0.5 & 6.009 & 63.5 & 0.272 & 19.5 & 1.914 \\
Kosmo-GFM & 61.5 & 0.330 & 91.6 & 0.116 & 94.9 & 0.069 & 85.6 & 0.164 & 85.2 & 0.126 & 77.1 & 0.217 & 93.9 & \textbf{0.094} & 84.5 & 0.183 & 89.9 & 0.091 & 81.5 & 0.206 & 93.6 & \textbf{0.092} & 84.8 & 0.157 \\
\arrayrulecolor{black!30}\midrule\arrayrulecolor{black}
AMB3R$^{\noPose}$ & 30.7 & 0.718 & 75.6 & 0.151 & 31.2 & 0.374 & 1.4 & 3.039 & 0.5 & 2.384 & 0.1 & 4.615 & 66.6 & 0.189 & 0.6 & 4.542 & 0.2 & 2.912 & 0.1 & 6.840 & 94.1 & 0.125 & 31.3 & 1.938 \\
CUT3R$^{\noPose}$ & 22.3 & 0.641 & 76.1 & 0.157 & 26.6 & 0.569 & 13.4 & 1.522 & 1.8 & 2.162 & 5.3 & 4.215 & 86.5 & 0.122 & 4.2 & 2.215 & 2.7 & 3.612 & 1.9 & 5.926 & 87.9 & 0.104 & 32.4 & 1.615 \\
$\pi^4${}$^{\noPose}$ & 15.3 & 1.100 & 52.3 & 0.168 & 61.2 & 0.244 & 1.5 & 2.300 & 0.2 & 2.521 & 0.3 & 4.061 & 64.8 & 0.182 & 0.1 & 3.041 & 0.1 & 3.299 & 0.3 & 5.531 & 68.1 & 0.152 & 28.1 & 1.722 \\
\arrayrulecolor{black!30}\midrule\arrayrulecolor{black}
GPT-6 Astra & 72.2 & 0.214 & 87.4 & 0.152 & 89.7 & 0.100 & 95.5 & 0.082 & 77.4 & 0.273 & 83.5 & 0.183 & 90.1 & 0.116 & 91.7 & 0.159 & 88.0 & 7.725 & 86.9 & 0.091 & 86.6 & 0.157 & 85.6 & 0.694 \\
Claude Fable 5.2 & \textbf{80.6} & 0.237 & 81.1 & 0.158 & 88.8 & 0.116 & \textbf{95.7} & \textbf{0.059} & 87.2 & 0.119 & \textbf{85.6} & \textbf{0.128} & 89.7 & 0.114 & \textbf{95.4} & \textbf{0.047} & 88.8 & 0.120 & \textbf{95.5} & \textbf{0.063} & 81.5 & 0.215 & 87.2 & 0.135 \\
Gemini 4 Carbon & 74.3 & 0.284 & 75.1 & 0.167 & 72.1 & 0.217 & 90.7 & 0.136 & 78.3 & 0.352 & 78.1 & 0.374 & 78.6 & 0.164 & 89.2 & 0.252 & 73.1 & 0.368 & 80.9 & 0.257 & 73.7 & 0.230 & 77.5 & 0.248 \\
\arrayrulecolor{black!30}\midrule\arrayrulecolor{black}
FAR-1 & 77.8 & \textbf{0.141} & \textbf{94.0} & \textbf{0.083} & \textbf{96.7} & \textbf{0.062} & 90.8 & 0.102 & \textbf{95.7} & \textbf{0.050} & 73.2 & 0.243 & 94.0 & 0.126 & 90.5 & 0.071 & \textbf{97.9} & \textbf{0.038} & 78.6 & 0.176 & 94.3 & 0.094 & \textbf{89.4} & \textbf{0.105} \\
\midrule
\multicolumn{25}{@{}l}{\textit{After alignment}} \\
DA3-Nested & 77.1 & 0.185 & 90.7 & 0.099 & 94.3 & 0.057 & 83.0 & 0.150 & 75.1 & 0.168 & 72.5 & 0.277 & 92.7 & 0.088 & 82.2 & 0.145 & 88.7 & 0.097 & 79.7 & 0.216 & 95.4 & 0.079 & 85.2 & 0.136 \\
$\pi^3$-X & 77.9 & 0.157 & 94.1 & 0.058 & 97.6 & \textbf{0.041} & 71.3 & 0.215 & 75.3 & 0.174 & 74.6 & 0.261 & 96.7 & \textbf{0.045} & 78.3 & 0.164 & 80.2 & 0.139 & 66.4 & 0.297 & \textbf{97.0} & 0.045 & 84.2 & 0.132 \\
MapAnything & 69.9 & 0.212 & 91.5 & 0.100 & 97.0 & 0.061 & 67.7 & 0.288 & 67.6 & 0.327 & 60.4 & 0.431 & 95.6 & 0.090 & 64.0 & 0.388 & 64.3 & 0.245 & 51.8 & 0.433 & 95.7 & 0.089 & 77.4 & 0.217 \\
OmniVGGT & 73.0 & 0.190 & 94.9 & 0.084 & 95.1 & 0.076 & 69.8 & 0.276 & 71.0 & 0.184 & 61.4 & 0.303 & 95.4 & 0.062 & 60.2 & 0.299 & 74.9 & 0.155 & 52.7 & 0.435 & 94.3 & 0.072 & 79.0 & 0.178 \\
Any4D & 67.3 & 0.232 & 91.5 & 0.105 & 94.3 & 0.089 & 57.9 & 0.337 & 64.9 & 0.264 & 63.3 & 0.289 & 94.8 & 0.098 & 43.9 & 0.398 & 52.7 & 0.277 & 51.7 & 0.295 & 95.7 & 0.096 & 73.6 & 0.208 \\
Kosmo-GFM & 76.1 & 0.178 & 92.8 & 0.106 & 97.1 & 0.048 & 85.5 & 0.166 & 83.8 & 0.142 & 73.7 & 0.218 & 94.3 & 0.085 & 84.4 & 0.183 & 91.5 & 0.087 & 83.3 & 0.197 & 94.0 & 0.092 & 87.3 & 0.131 \\
\arrayrulecolor{black!30}\midrule\arrayrulecolor{black}
VGGT$^{\noPose}$ & 71.7 & 0.227 & 94.0 & 0.090 & 89.1 & 0.092 & 57.8 & 0.296 & 68.7 & 0.201 & 66.6 & 0.369 & 94.9 & 0.070 & 46.5 & 0.605 & 75.4 & 0.177 & 60.4 & 0.323 & 94.5 & 0.075 & 76.7 & 0.210 \\
VGGT-$\Omega${}$^{\noPose}$ & 76.3 & 0.175 & 92.7 & 0.132 & 97.7 & 0.042 & 72.6 & 0.259 & 72.0 & 0.292 & 67.8 & 0.337 & 91.8 & 0.162 & 77.3 & 0.234 & 65.7 & 0.226 & 67.4 & 0.366 & 91.8 & 0.153 & 81.4 & 0.195 \\
AMB3R$^{\noPose}$ & 76.0 & 0.187 & 94.9 & 0.075 & 94.7 & 0.064 & 74.6 & 0.227 & 69.1 & 0.238 & 70.7 & 0.252 & 96.4 & 0.056 & 59.8 & 0.257 & 74.7 & 0.187 & 62.5 & 0.274 & 96.3 & 0.065 & 81.1 & 0.158 \\
CUT3R$^{\noPose}$ & 64.0 & 0.312 & 80.9 & 0.130 & 85.1 & 0.114 & 41.8 & 0.550 & 46.5 & 0.454 & 37.6 & 0.619 & 85.5 & 0.103 & 44.3 & 0.429 & 37.8 & 0.410 & 35.1 & 0.493 & 89.6 & 0.089 & 62.7 & 0.304 \\
Kosmo-GFM$^{\noPose}$ & \textbf{88.0} & \textbf{0.093} & 92.8 & 0.063 & 97.2 & 0.043 & 82.3 & 0.147 & 86.1 & 0.100 & 76.9 & 0.200 & \textbf{96.9} & 0.046 & 86.6 & 0.126 & 92.0 & 0.073 & 81.3 & 0.281 & 96.8 & 0.045 & 89.6 & 0.101 \\
$\pi^4${}$^{\noPose}$ & 80.8 & 0.154 & \textbf{95.1} & \textbf{0.052} & \textbf{98.0} & 0.043 & 79.9 & 0.176 & 82.5 & 0.103 & 70.1 & 0.283 & 96.7 & 0.046 & 83.8 & 0.131 & 85.4 & 0.094 & 68.0 & 0.226 & 96.9 & \textbf{0.043} & 86.5 & 0.114 \\
\arrayrulecolor{black!30}\midrule\arrayrulecolor{black}
GPT-6 Astra & 79.4 & 0.201 & 86.6 & 0.155 & 92.3 & 0.082 & 95.6 & 0.088 & 74.5 & 0.232 & 83.3 & 0.205 & 91.3 & 0.116 & 91.6 & 0.165 & 80.5 & 7.016 & 87.0 & 0.092 & 86.7 & 0.152 & 86.2 & 0.639 \\
Claude Fable 5.2 & 79.1 & 0.223 & 81.6 & 0.178 & 90.8 & 0.099 & \textbf{96.1} & \textbf{0.073} & 87.2 & 0.125 & \textbf{85.9} & \textbf{0.130} & 90.1 & 0.118 & \textbf{95.4} & \textbf{0.052} & 89.1 & 0.137 & \textbf{95.0} & \textbf{0.066} & 81.4 & 0.222 & 87.4 & 0.137 \\
Gemini 4 Carbon & 74.9 & 0.272 & 72.1 & 0.202 & 78.0 & 0.199 & 81.3 & 0.168 & 78.9 & 0.346 & 71.3 & 0.321 & 79.3 & 0.163 & 88.6 & 0.258 & 60.8 & 0.387 & 80.6 & 0.310 & 74.9 & 0.248 & 76.1 & 0.253 \\
\arrayrulecolor{black!30}\midrule\arrayrulecolor{black}
FAR-1 & 80.6 & 0.120 & 94.0 & 0.079 & 97.0 & 0.042 & 89.6 & 0.109 & \textbf{96.4} & \textbf{0.052} & 76.5 & 0.209 & 94.0 & 0.113 & 90.6 & 0.076 & \textbf{97.9} & \textbf{0.039} & 84.2 & 0.168 & 94.6 & 0.090 & \textbf{90.5} & \textbf{0.096} \\
\bottomrule
\end{tabular}%
}
\end{table*}

Given posed and calibrated video frames of dynamic scenes, we evaluate the metric depth predicted for each frame.
In \cref{table:dynamic_depth_per_dataset}, the upper \textit{Metric scale} section reports $\delta_1$ and AbsRel of the raw metric depth predictions over all frames.
In the lower \textit{After alignment} section, following SpatialBench~\citep{peng26spatialbench:}, we report the same metrics after scaling all predicted depth maps of a scene by a single factor, which is the ratio between the median ground-truth depth and the median predicted depth over the valid pixels of all frames.
This factors out the global scale and evaluates the relative geometric accuracy, including that of moving objects.
For the models that do not predict metric depth, we report only the results after alignment.

We benchmark on two groups of dynamic datasets.
The first group, ``VGGT-$\Omega$ protocol'', follows VGGT-$\Omega$~\citep{wang26vggt-omega} and uses 10 frames per sequence of Sintel~\citep{butler12a-naturalistic}, TUM-Dynamic~\citep{sturm12a-benchmark} and DyCheck~\citep{gao22monocular}.
For Sintel, we use the frame lists released by VGGT-$\Omega$; for TUM-Dynamic and DyCheck, for which no frame lists were released, we sample the frames uniformly at random with seed 0.
The second group, ``SpatialBench-dynamic'', consists of the dynamic SpatialBench datasets~\citep{peng26spatialbench:} on which, to our knowledge, all compared models are zero-shot (RLBench, RoboLab, RoboTwin and TUM), with sparse (3--25) and medium (24--100) numbers of views.

We compare FAR-1 to geometric foundation models, both camera-conditioned (DA3-Nested~\citep{lin25depth}, $\pi^3$-X~\citep{wang26pi3:}, MapAnything~\citep{keetha26mapanything:}, OmniVGGT~\citep{peng25omnivggt:}, Any4D~\citep{karhade25any4d:} and Kosmo-GFM~\citep{tang26kosmo-gfm:}) and image-only (VGGT~\citep{wang25vggt}, VGGT-$\Omega$~\citep{wang26vggt-omega}, AMB3R~\citep{wang25amb3r:}, CUT3R~\citep{wang25continuous}, $\pi^4$~\citep{wang26pi4:} and Kosmo-GFM), and to frontier VLMs (GPT-6 Astra, Claude Fable 5.2 and Gemini 4 Carbon), which are also given the ground-truth poses and intrinsics.
For DepthAnything3, we evaluate DA3-Nested, and for Kosmo-GFM, both its camera-conditioned and its image-only 3D models.
Averaged over the seven datasets, FAR-1 has the lowest AbsRel both in metric scale and after alignment.
Among the geometric foundation models, its metric error is the lowest on all evaluation sets except TUM and the sparse setting of RoboTwin, where Kosmo-GFM is more accurate.
Some models, such as $\pi^4$ and $\pi^3$-X, are competitive after alignment but do not recover an accurate metric scale.

The frontier VLMs are generally less accurate than FAR-1, both in metric scale and after alignment, except for Claude Fable 5.2 on RLBench and RoboTwin.
Inspecting their tool calls, we find that they typically separate the moving objects from the static scene and estimate depth for the two parts separately.
The moving objects are often identified by directly predicting polygons that outline them, color-based pixel selection, or differencing the frames against the static background warped with the given poses.
The static part is commonly reconstructed by reimplementing plane-sweep stereo or by triangulating matched features, often together with fitted planes such as the floor and tables.
For the moving objects, the depth is often interpolated from the surrounding static scene, and sometimes taken from a vertical plane standing on the fitted floor or table or from size priors such as a person's height.

\paragraph{3D reconstruction.}

Given posed and calibrated images (10--100) of a static scene, we fuse the predicted depth maps into a point cloud and evaluate it against the ground-truth geometry (a mesh or a point cloud), following DepthAnything3~\citep{lin25depth}.
In \cref{table:recon3d}, we report the \emph{Chamfer distance} (CD)~\citep{barrow77parametric}, \ie, the mean of the \emph{accuracy} and the \emph{completeness}~\citep{seitz06a-comparison,yao18mvsnet:}, where the accuracy is the average distance from each predicted point to the nearest ground-truth point, and the completeness is the average distance from each ground-truth point to the nearest predicted point.
We also report the \emph{F-score}~\citep{knapitsch17tanks,schops17a-multi-view}, \ie, the harmonic mean of the \emph{precision} and the \emph{recall}, where the precision is the percentage of predicted points within a distance threshold of the nearest ground-truth point, and the recall is the percentage of ground-truth points within the same threshold of the nearest predicted point.

\begin{table}[htb!]
\centering
\setlength{\tabcolsep}{5pt}
\caption{
\textbf{3D reconstruction.}
F-score (\%) and Chamfer distance (CD; cm, mm for DTU) with the protocol of DepthAnything3~\citep{lin25depth}.
For DTU, the protocol reports only the CD\@.
Mean: average over the four datasets other than DTU\@.
$^{\noPose}$: not camera-conditioned (images only).
$^{\camAligned}$: depth is rescaled by aligning the predicted camera centers to the GT ones with a similarity transformation; the depth of FAR-1, Kosmo-GFM and the VLMs is fused as predicted.
$\infty$: the reconstruction of one scene is empty.
VLMs with tools may call Python and Blender tools (up to 40 calls per scene, 60 for the Qwen models).
}%
\label{table:recon3d}
\resizebox{.92\linewidth}{!}{%
\begin{tabular}{@{}lccccccccccc@{}}
\toprule
& \multicolumn{2}{c}{HiRoom}
& \multicolumn{2}{c}{ETH3D}
& \multicolumn{2}{c}{7-Scenes}
& \multicolumn{2}{c}{ScanNet++}
& DTU
& \multicolumn{2}{c}{Mean} \\
\cmidrule(lr){2-3} \cmidrule(lr){4-5} \cmidrule(lr){6-7} \cmidrule(lr){8-9} \cmidrule(lr){10-10} \cmidrule(l){11-12}
Method
& F-score \ensuremath{\uparrow} & CD \ensuremath{\downarrow}
& F-score \ensuremath{\uparrow} & CD \ensuremath{\downarrow}
& F-score \ensuremath{\uparrow} & CD \ensuremath{\downarrow}
& F-score \ensuremath{\uparrow} & CD \ensuremath{\downarrow}
& CD (mm) \ensuremath{\downarrow}
& F-score \ensuremath{\uparrow} & CD \ensuremath{\downarrow} \\
\midrule
\multicolumn{12}{@{}l}{\textit{Geometric Foundation Models}} \\
VGGT$^{\camAligned\noPose}$ & 64.7 & 6.41 & 71.3 & 47.24 & 59.1 & 12.11 & 70.0 & 8.19 & 1.22 & 66.3 & 18.49 \\
VGGT-$\Omega^{\camAligned\noPose}$ & 87.2 & 5.64 & 82.0 & 42.47 & 58.2 & 14.61 & 76.1 & 7.65 & 1.77 & 75.9 & 17.59 \\
MapAnything$^{\camAligned}$ & 82.0 & 4.19 & 77.6 & 49.26 & 59.0 & 9.96 & 73.8 & 7.77 & 2.65 & 73.1 & 17.79 \\
$\pi^3$-X$^{\camAligned}$ & 91.2 & 2.99 & 83.8 & 38.81 & \textbf{64.1} & \textbf{7.57} & 79.0 & 7.11 & 1.65 & 79.5 & 14.12 \\
$\pi^4{}^{\camAligned\noPose}$ & 81.1 & 27.40 & 81.2 & 39.51 & 62.2 & 8.63 & 75.6 & 7.51 & 1.73 & 75.0 & 20.77 \\
DepthAnything3$^{\camAligned}$ & 95.4 & \textbf{2.16} & \textbf{86.8} & \textbf{36.82} & 63.7 & 9.18 & 78.7 & 7.24 & 1.83 & 81.2 & 13.85 \\
Kosmo-GFM & 88.7 & 16.63 & 81.5 & 52.19 & 60.4 & 9.36 & 75.3 & 7.61 & 1.49 & 76.5 & 21.44 \\
\midrule
\multicolumn{12}{@{}l}{\textit{Popular VLMs, no tools}} \\
GPT-6 Astra & 69.7 & 9.75 & 67.4 & 230.42 & 45.6 & 13.58 & 51.3 & 13.19 & 3.59 & 58.5 & 66.74 \\
GPT-6.1 Sol & 65.4 & 7.71 & 61.1 & 127.06 & 34.3 & 24.55 & 43.8 & 16.73 & 4.20 & 51.2 & 44.01 \\
GPT-6 Luna & 5.5 & 232.70 & 24.0 & 172.59 & 7.6 & 60.50 & 9.6 & 42.44 & 11.33 & 11.7 & 127.06 \\
Claude Fable 5.2 & 66.2 & 10.66 & 72.0 & 50.55 & 48.4 & 13.01 & 51.1 & 11.31 & 3.74 & 59.4 & 21.39 \\
Claude Opus 5.5 & 37.8 & 15.76 & 56.0 & 93.11 & 39.8 & 16.58 & 32.2 & 15.85 & 6.22 & 41.5 & 35.32 \\
Claude Sonnet 5.5 & 27.7 & 23.81 & 43.9 & 184.37 & 12.5 & 34.66 & 18.6 & 28.42 & 8.64 & 25.7 & 67.81 \\
Claude Haiku 5.5 & 11.1 & 43.59 & 23.6 & 403.15 & 5.1 & 94.07 & 8.1 & 57.44 & 9.64 & 12.0 & 149.57 \\
Gemini 4 Carbon & 76.3 & 7.57 & 59.8 & 297.38 & 30.0 & 27.66 & 50.2 & 12.19 & 3.60 & 54.1 & 86.20 \\
Qwen3.8-27B & 6.0 & $\infty$ & 14.2 & $4.7{\times}10^{4}$ & 4.8 & 81.40 & 8.1 & 52.68 & 13.30 & 8.3 & $\infty$ \\
Qwen3.5-35B-A3B & 8.5 & 645.51 & 14.4 & 571.65 & 9.9 & 46.21 & 6.8 & 62.96 & 18.60 & 9.9 & 331.58 \\
\midrule
\multicolumn{12}{@{}l}{\textit{Popular VLMs, with tools}} \\
GPT-6 Astra & 87.3 & 4.13 & 75.3 & 100.74 & 54.3 & 13.80 & 64.3 & 10.22 & 0.62 & 70.3 & 32.23 \\
GPT-6.1 Sol & 82.5 & 5.61 & 68.7 & 418.37 & 46.8 & 29.22 & 59.2 & 12.00 & 0.72 & 64.3 & 116.30 \\
GPT-6 Luna & 22.7 & 321.67 & 44.8 & 216.55 & 18.2 & 110.12 & 26.8 & 39.89 & 2.46 & 28.1 & 172.06 \\
Claude Fable 5.2 & 88.6 & 5.04 & 78.1 & 61.42 & 53.4 & 13.04 & 65.3 & 9.40 & \textbf{0.56} & 71.4 & 22.22 \\
Claude Opus 5.5 & 62.2 & 15.33 & 67.2 & 473.74 & 47.8 & 13.49 & 50.7 & 14.54 & 0.57 & 57.0 & 129.27 \\
Claude Sonnet 5.5 & 46.3 & 57.66 & 54.2 & 274.33 & 39.5 & 40.42 & 35.2 & 36.20 & 0.95 & 43.8 & 102.15 \\
Claude Haiku 5.5 & 38.8 & 48.62 & 45.4 & 262.19 & 35.7 & 68.83 & 38.6 & 26.33 & 1.04 & 39.6 & 101.49 \\
Gemini 4 Carbon & 87.3 & 6.43 & 75.7 & 89.49 & 59.3 & 10.77 & 64.6 & 9.98 & \textbf{0.56} & 71.7 & 29.17 \\
Qwen3.8-27B & 10.9 & $\infty$ & 23.1 & 705.18 & 9.5 & 101.74 & 9.7 & 56.20 & 9.89 & 13.3 & $\infty$ \\
Qwen3.5-35B-A3B & 5.4 & 434.97 & 8.9 & 372.73 & 7.0 & 132.36 & 6.3 & $\infty$ & 13.97 & 6.9 & $\infty$ \\
\midrule
FAR-1 & \textbf{95.9} & 2.21 & 85.2 & 37.81 & \textbf{64.1} & 8.24 & \textbf{80.8} & \textbf{6.88} & 0.66 & \textbf{81.5} & \textbf{13.79} \\
\bottomrule
\end{tabular}}%
\end{table}

We benchmark on five datasets with a total of 90 scenes: HiRoom~\citep{lin25depth}, ETH3D~\citep{schops17a-multi-view}, 7-Scenes~\citep{shotton13scene}, ScanNet++~\citep{yeshwanth23scannet:} and DTU~\citep{jensen2014large}.
For 7-Scenes, whose depth and RGB images come from different cameras, we reproject the depth into the RGB camera and use the COLMAP poses and intrinsics of \citet{brachmann21limits}.
The F-score threshold is 5\,cm, except for ETH3D, where it is 25\,cm.
For DTU, we follow its official evaluation, which reports only the Chamfer distance, in millimeters instead of centimeters.

We compare FAR-1 to geometric foundation models (DepthAnything3~\citep{lin25depth}, $\pi^3$-X~\citep{wang26pi3:}, MapAnything~\citep{keetha26mapanything:}, VGGT-$\Omega$~\citep{wang26vggt-omega}, VGGT~\citep{wang25vggt}, $\pi^4$~\citep{wang26pi4:} and Kosmo-GFM~\citep{tang26kosmo-gfm:}) and frontier VLMs (GPT-6 Astra, GPT-6.1 Sol, GPT-6 Luna, Claude Fable 5.2, Claude Opus 5.5, Claude Sonnet 5.5, Claude Haiku 5.5, Gemini 4 Carbon, Qwen3.8-27B and Qwen3.5-35B-A3B)\@.
For DepthAnything3, we evaluate DA3-Giant, following its evaluation protocol.
For Kosmo-GFM, we evaluate its camera-conditioned model.
As in the tasks above, all models are conditioned on the ground-truth poses and intrinsics, except VGGT, VGGT-$\Omega$ and $\pi^4$, which take only the images as input.
Most geometric foundation models either predict depth only up to scale or predict metric depth that is generally inaccurate in scale without alignment.
Following the protocol, we therefore rescale their depth by the scale factor of the similarity transformation~\citep{umeyama91least-squares} that aligns their predicted camera centers to the ground-truth ones.
FAR-1 requires no such alignment, as it natively and accurately predicts depth in metric scale.
Kosmo-GFM, which already predicts depth in the scale of the input poses, and the frontier VLMs are also evaluated without it.

FAR-1 sets a new state of the art on 3D reconstruction, with the highest mean F-score and the lowest mean Chamfer distance over the four datasets other than DTU\@.
It has the highest F-score on HiRoom and ScanNet++ and ties $\pi^3$-X on 7-Scenes, while DepthAnything3 remains more accurate on ETH3D\@.
On DTU, its Chamfer distance is about half that of the next-best non-VLM method, VGGT\@.

The frontier VLMs are generally less accurate than FAR-1, while incurring much higher compute cost and latency.
Even the best of them, Claude Fable 5.2 and Gemini 4 Carbon, have a much lower mean F-score than FAR-1, with the one exception of DTU, on which they achieve a lower Chamfer distance.
To see how the VLMs reconstruct a scene, we analyzed the code of all the tool calls made by GPT-6 Astra on the 90 scenes.
Although the prompt does not specify any 3D reconstruction approach, every session implements classical multi-view stereo itself: within its first few calls, it triangulates SIFT matches through the given cameras into sparse metric points and runs its own plane sweep, written in NumPy and Numba, over a few hundred inverse-depth hypotheses with a normalized cross-correlation cost.
The model then turns to the surfaces where matching fails, such as blank walls, floors, reflections and thin structures: it fits planes to the triangulated points, models objects as boxes, cylinders or cones bounded by their silhouettes, fuses the depth maps across views and keeps a change only if it improves the alignment of the frames left out of the fit.
This suggests why the VLMs are competitive on DTU\@: on its textured objects, seen by 49 cameras, the first plane-sweep estimate is already largely consistent across views, with only 7\% of its pixels disagreeing with neighboring views, compared with roughly half on the other datasets.
On those datasets, large parts of the result are instead hand-fitted planes and shapes, which are coarser than the depth maps of FAR-1.
A more detailed analysis of how GPT Astra and Claude Fable reconstruct a scene as well as the task prompt can be found in \cref{sec:vlm_recon3d_behavior,sec:vlm_recon3d_prompt}.

The bottom row of \cref{fig:cost_vs_performance} plots the mean F-score of the VLMs against their inference cost per scene, without and with tools.
Within the Claude and GPT-6 families, the F-score grows with the cost in both settings, and the three most accurate models, which cost between 4 and 10 USD per scene with tools, remain about ten points below FAR-1, which costs less than one cent per scene.
With tools, the VLMs read between 1.9 and 6.9 million input tokens per scene, because the context is reread at every tool call (86 to 96\% of these tokens are read from the cache for the API models).
They also write between 39k and 190k output tokens and take between 16 and 87 minutes.
Without tools, most models read only 28k to 107k input tokens (1.2M for Gemini 4 Carbon) and lose 5 to 28 points of F-score.
VLMs without tools are all cheaper, except for Claude Fable 5.2, whose longer reasoning makes it slightly more expensive.

\subsubsection{Camera pose estimation}%
\label{sec:pose_prediction_apx}

We evaluate FAR-1 on camera pose estimation from uncalibrated images of a static or dynamic scene.
In \cref{table:pose_full}, we report the \emph{absolute trajectory error}~\citep{sturm12a-benchmark} of the camera centers after $\operatorname{SE}(3)$ alignment (ATE-m) and after $\operatorname{Sim}(3)$ alignment (ATE), both divided by the extent of the ground-truth trajectory so that they are comparable across scenes of different scales.%
\footnote{
Writing $\boldsymbol{c}_i$ and $\hat{\boldsymbol{c}}_i$ for the ground-truth and predicted centers of the cameras $i = 1, \dots, N$, and $\bar{\boldsymbol{c}}$ for the mean of the $\boldsymbol{c}_i$,
\[
\operatorname{ATE}
=
\frac{1}{\ell}
\min_{s > 0,\, R \in \mathrm{SO}(3),\, \boldsymbol{t} \in \mathbb{R}^3}
\sqrt{\frac{1}{N} \sum_{i=1}^{N} \big\| s R \hat{\boldsymbol{c}}_i + \boldsymbol{t} - \boldsymbol{c}_i \big\|^2},
\qquad
\ell = \sqrt{\frac{1}{N} \sum_{i=1}^{N} \|\boldsymbol{c}_i - \bar{\boldsymbol{c}}\|^2},
\]
where $s$, $R$ and $\boldsymbol{t}$ are found in closed form~\citep{umeyama91least-squares}; ATE-m is the same with $s = 1$.
Both are computed per scene and averaged over the scenes of each dataset, excluding the scenes whose ground-truth camera is static.
}
ATE-m is reported only for the models that predict metric poses.
We also report the pairwise relative-pose \emph{AUC@3} and \emph{AUC@30}~\citep{yi18learning,sarlin20superglue:}, \ie, the area under the curve of the percentage of image pairs whose error (the larger of the angular errors of the relative rotation and of the translation direction) is below a threshold, up to 3$^\circ$ or 30$^\circ$.

We benchmark on four groups of datasets.
DA3-static follows DepthAnything3~\citep{lin25depth} and uses all views of a scene (at most 100) of 7-Scenes~\citep{shotton13scene}, ETH3D~\citep{schops17a-multi-view} and HiRoom~\citep{lin25depth}.
For 7-Scenes, as for 3D reconstruction, we use the COLMAP poses of \citet{brachmann21limits} as ground truth instead of the original KinectFusion poses, which differ from them by about 2$^\circ$ in rotation and would limit the AUC@3 of all methods to about 25.
The VGGT-$\Omega$ protocol and SpatialBench-dynamic with sparse and medium views are the same as for dynamic depth (\cref{sec:experiments_reconstruction_apx}).

\begin{table*}[htb!]
\centering
\setlength{\tabcolsep}{4pt}
\caption{\textbf{Camera pose estimation, per dataset.}
ATE-m, scale-invariant ATE, AUC@3 (\%) and AUC@30 (\%), as in \cref{table:pose}.
}%
\label{table:pose_full}
\resizebox{1.00\linewidth}{!}{%
\begin{tabular}{@{}lcccccccccccccccccccccccc@{}}
\toprule
& \multicolumn{12}{c}{DA3-static ($\leq$100 views)} & \multicolumn{12}{c}{VGGT-$\Omega$ protocol (10 views)} \\
\cmidrule(lr){2-13} \cmidrule(lr){14-25}
& \multicolumn{4}{c}{7-Scenes} & \multicolumn{4}{c}{ETH3D} & \multicolumn{4}{c}{HiRoom} & \multicolumn{4}{c}{Sintel} & \multicolumn{4}{c}{TUM-Dyn.} & \multicolumn{4}{c}{DyCheck} \\
\cmidrule(lr){2-5} \cmidrule(lr){6-9} \cmidrule(lr){10-13} \cmidrule(lr){14-17} \cmidrule(lr){18-21} \cmidrule(lr){22-25}
Method & ATE-m$\downarrow$ & ATE$\downarrow$ & AUC@3$\uparrow$ & AUC@30$\uparrow$ & ATE-m$\downarrow$ & ATE$\downarrow$ & AUC@3$\uparrow$ & AUC@30$\uparrow$ & ATE-m$\downarrow$ & ATE$\downarrow$ & AUC@3$\uparrow$ & AUC@30$\uparrow$ & ATE-m$\downarrow$ & ATE$\downarrow$ & AUC@3$\uparrow$ & AUC@30$\uparrow$ & ATE-m$\downarrow$ & ATE$\downarrow$ & AUC@3$\uparrow$ & AUC@30$\uparrow$ & ATE-m$\downarrow$ & ATE$\downarrow$ & AUC@3$\uparrow$ & AUC@30$\uparrow$ \\
\midrule
\multicolumn{25}{@{}l}{\textit{Frontier VLMs, no tools}} \\
Qwen3.8-27B & 1.032 & 0.865 & 0.0 & 2.3 & 1.536 & 0.952 & 0.1 & 3.7 & 0.946 & 0.858 & 0.0 & 3.3 & 2.044 & 0.525 & 1.2 & 9.6 & 3.508 & 0.777 & 0.0 & 4.8 & 1.211 & 0.723 & 0.0 & 5.2 \\
Claude Opus 5.5 & 0.817 & 0.553 & 0.0 & 12.6 & 1.138 & 0.678 & 1.0 & 16.3 & 0.789 & 0.733 & 0.0 & 6.0 & 0.983 & 0.357 & 0.6 & 21.7 & 1.604 & 0.780 & 0.0 & 10.2 & 0.851 & 0.660 & 0.0 & 7.4 \\
Claude Fable 5.2 & 0.494 & 0.395 & 0.1 & 30.4 & 0.660 & 0.530 & 2.2 & 37.6 & 0.542 & 0.505 & 0.0 & 21.3 & 0.830 & 0.272 & 3.1 & 25.3 & 4.087 & 0.725 & 0.0 & 5.8 & 1.216 & 0.595 & 0.0 & 14.6 \\
GPT-6 Astra & 0.475 & 0.416 & 0.1 & 29.3 & 0.600 & 0.466 & 2.1 & 36.9 & 0.309 & 0.283 & 2.3 & 50.2 & 0.519 & 0.246 & 1.5 & 36.3 & 0.692 & 0.512 & 0.4 & 22.1 & 0.536 & 0.370 & 0.7 & 34.7 \\
Gemini 4 Carbon & 0.647 & 0.573 & 0.0 & 7.9 & 0.957 & 0.696 & 1.0 & 17.2 & 0.648 & 0.599 & 0.1 & 15.0 & 0.484 & 0.157 & 2.6 & 39.5 & 0.731 & 0.576 & 0.4 & 20.2 & 0.858 & 0.412 & 0.1 & 20.5 \\
\midrule
\multicolumn{25}{@{}l}{\textit{Frontier VLMs, with tools}} \\
Qwen3.8-27B & 1.372 & 0.819 & 0.0 & 1.4 & 1.718 & 0.916 & 0.2 & 2.3 & 0.966 & 0.875 & 0.0 & 2.8 & 1.622 & 0.590 & 0.2 & 13.1 & 2.778 & 0.770 & 0.0 & 4.5 & 0.870 & 0.663 & 0.1 & 7.3 \\
Claude Opus 5.5 & 0.302 & 0.212 & 17.3 & 66.1 & 0.613 & 0.442 & 4.9 & 46.7 & 0.383 & 0.309 & 22.1 & 61.3 & 0.585 & 0.209 & 4.9 & 46.0 & 0.473 & 0.340 & 13.3 & 59.7 & 0.346 & 0.183 & 17.6 & 59.0 \\
Claude Fable 5.2 & 0.082 & 0.019 & 69.1 & 96.0 & 0.115 & 0.080 & 34.0 & 84.6 & 0.092 & 0.063 & 53.8 & 91.3 & 0.555 & 0.060 & 31.9 & 66.0 & 0.292 & 0.245 & 14.9 & 70.0 & \underline{0.141} & 0.049 & 43.1 & 86.5 \\
GPT-6 Astra & 0.076 & 0.027 & 64.7 & 94.7 & 0.138 & 0.088 & 24.1 & 81.7 & 0.117 & 0.074 & 59.6 & 87.3 & \underline{0.409} & \textbf{0.028} & \textbf{58.9} & \textbf{76.4} & 0.200 & 0.147 & 28.1 & 76.8 & 0.160 & 0.053 & 52.5 & 88.6 \\
Gemini 4 Carbon & 0.056 & 0.029 & 67.5 & 93.6 & 0.107 & 0.058 & \underline{56.5} & 85.7 & 0.150 & 0.109 & 59.3 & 86.9 & \textbf{0.319} & \underline{0.033} & \underline{48.0} & \underline{75.0} & 0.296 & 0.186 & 21.8 & 71.7 & \textbf{0.119} & 0.042 & 49.8 & 90.0 \\
\midrule
\multicolumn{25}{@{}l}{\textit{Geometric Foundation Models}} \\
CUT3R & 0.173 & 0.139 & 9.7 & 74.5 & 0.436 & 0.361 & 9.3 & 58.2 & 0.264 & 0.212 & 10.7 & 67.1 & 0.412 & 0.208 & 2.8 & 47.6 & 1.358 & 0.477 & 7.2 & 48.4 & 0.694 & 0.135 & 8.2 & 67.6 \\
MapAnything & 0.302 & 0.061 & 34.6 & 88.2 & 0.284 & 0.158 & 16.2 & 77.6 & 0.260 & 0.062 & 27.6 & 86.8 & 0.572 & 0.255 & 5.0 & 42.4 & 0.958 & 0.496 & 9.9 & 48.8 & 0.671 & 0.146 & 4.0 & 62.6 \\
OmniVGGT & \na & 0.026 & 56.3 & 94.2 & \na & 0.141 & 18.1 & 80.0 & \na & 0.127 & 25.9 & 79.5 & \na & 0.131 & 11.9 & 58.4 & \na & 0.150 & 23.1 & 74.3 & \na & 0.108 & 10.1 & 70.7 \\
VGGT & \na & 0.030 & 59.7 & 94.2 & \na & 0.113 & 29.5 & 82.0 & \na & 0.093 & 48.4 & 88.0 & \na & 0.201 & 17.4 & 53.1 & \na & 0.114 & 35.0 & 80.9 & \na & 0.100 & 16.5 & 72.6 \\
$\pi^3$-X & 0.066 & 0.038 & 38.1 & 91.5 & 0.238 & 0.064 & 33.2 & 87.5 & 0.139 & 0.029 & 68.1 & 94.7 & 1.230 & 0.096 & 21.6 & 60.0 & 0.236 & 0.128 & 23.3 & 77.0 & 0.885 & 0.054 & 28.9 & 83.7 \\
DA3-Nested & \underline{0.047} & \textbf{0.017} & \textbf{71.9} & \textbf{96.6} & \underline{0.095} & \underline{0.042} & 49.6 & \underline{93.0} & \underline{0.082} & 0.027 & \underline{86.3} & \underline{97.3} & 0.417 & 0.109 & 19.3 & 62.5 & 0.253 & 0.185 & 22.5 & 72.0 & 0.221 & 0.031 & 49.7 & 90.4 \\
DA3-Giant & \na & \underline{0.018} & \underline{71.8} & \textbf{96.6} & \na & 0.052 & 51.3 & 92.3 & \na & 0.034 & 83.8 & 96.6 & \na & 0.079 & 20.1 & 62.7 & \na & 0.185 & 27.7 & 76.9 & \na & 0.033 & 50.6 & 90.9 \\
VGGT-$\Omega$ & \na & \underline{0.018} & 71.2 & \underline{96.5} & \na & 0.044 & 42.4 & 91.7 & \na & 0.029 & 76.1 & 94.7 & \na & 0.083 & 34.5 & 70.0 & \na & \textbf{0.074} & \underline{36.4} & \textbf{85.6} & \na & \underline{0.028} & \underline{52.7} & \underline{91.2} \\
Kosmo-GFM & \na & 0.042 & 49.0 & 93.3 & \na & 0.048 & 53.7 & 92.8 & \na & \textbf{0.009} & \textbf{92.2} & \textbf{99.2} & \na & 0.048 & 35.9 & 71.7 & \na & \underline{0.080} & \textbf{38.1} & \underline{84.6} & \na & \textbf{0.025} & \textbf{53.6} & \textbf{91.5} \\
$\pi^4$ & 0.106 & 0.035 & 61.8 & 95.0 & 0.228 & \textbf{0.025} & \textbf{70.6} & \textbf{96.0} & 0.144 & \underline{0.018} & 72.2 & 96.1 & 1.695 & 0.093 & 19.3 & 58.3 & \textbf{0.189} & 0.103 & 27.4 & 78.6 & 0.245 & 0.039 & 41.3 & 87.9 \\
\midrule
FAR-1 & \textbf{0.045} & 0.023 & 60.8 & 95.1 & \textbf{0.082} & \underline{0.042} & 35.4 & 90.0 & \textbf{0.066} & 0.024 & 61.1 & 95.3 & 0.479 & 0.077 & 24.9 & 60.9 & \underline{0.195} & 0.150 & 23.8 & 76.3 & 0.183 & 0.036 & 39.6 & 88.2 \\
\bottomrule
\end{tabular}%
}
\vspace{0.6em}
\resizebox{0.86\linewidth}{!}{%
\begin{tabular}{@{}lcccccccccccccccc@{}}
\toprule
& \multicolumn{16}{c}{SpatialBench-dynamic, sparse (3--25 views)} \\
\cmidrule(lr){2-17}
& \multicolumn{4}{c}{RLBench} & \multicolumn{4}{c}{RoboLab} & \multicolumn{4}{c}{RoboTwin} & \multicolumn{4}{c}{TUM} \\
\cmidrule(lr){2-5} \cmidrule(lr){6-9} \cmidrule(lr){10-13} \cmidrule(lr){14-17}
Method & ATE-m$\downarrow$ & ATE$\downarrow$ & AUC@3$\uparrow$ & AUC@30$\uparrow$ & ATE-m$\downarrow$ & ATE$\downarrow$ & AUC@3$\uparrow$ & AUC@30$\uparrow$ & ATE-m$\downarrow$ & ATE$\downarrow$ & AUC@3$\uparrow$ & AUC@30$\uparrow$ & ATE-m$\downarrow$ & ATE$\downarrow$ & AUC@3$\uparrow$ & AUC@30$\uparrow$ \\
\midrule
\multicolumn{17}{@{}l}{\textit{Frontier VLMs, no tools}} \\
Qwen3.8-27B & 1.214 & 0.456 & 0.0 & 5.7 & 0.910 & 0.621 & 0.0 & 0.8 & 1.215 & 0.427 & 0.0 & 2.5 & 3.809 & 0.440 & 0.0 & 3.5 \\
Claude Opus 5.5 & 1.576 & 0.303 & 0.0 & 12.2 & 0.658 & 0.423 & 0.0 & 1.6 & 0.855 & 0.383 & 0.0 & 1.1 & 1.961 & 0.384 & 0.0 & 6.8 \\
Claude Fable 5.2 & 0.634 & 0.389 & 0.0 & 9.4 & 0.437 & 0.349 & 0.0 & 4.2 & 1.864 & 0.434 & 0.0 & 2.2 & 0.986 & 0.529 & 0.0 & 9.5 \\
GPT-6 Astra & 0.886 & 0.290 & 0.0 & 19.3 & 0.546 & 0.362 & 0.0 & 24.6 & 1.302 & 0.391 & 0.0 & 16.5 & 0.405 & 0.237 & 0.0 & 42.5 \\
Gemini 4 Carbon & 0.796 & 0.367 & 0.0 & 21.1 & 0.453 & 0.334 & 0.0 & 12.1 & 0.596 & 0.316 & 0.0 & 9.2 & 0.440 & 0.256 & 0.0 & 22.9 \\
\midrule
\multicolumn{17}{@{}l}{\textit{Frontier VLMs, with tools}} \\
Qwen3.8-27B & 1.169 & 0.395 & 3.3 & 11.0 & 0.675 & 0.624 & 0.0 & 1.4 & 0.858 & 0.432 & 0.0 & 2.3 & 1.790 & 0.450 & 0.0 & 3.4 \\
Claude Opus 5.5 & 0.609 & 0.230 & 1.7 & 24.6 & 0.306 & 0.231 & 5.0 & 28.1 & 2.049 & 0.260 & 12.1 & 18.0 & 0.490 & 0.339 & 1.1 & 29.0 \\
Claude Fable 5.2 & \textbf{0.236} & \textbf{0.018} & 62.3 & \textbf{94.1} & \textbf{0.102} & \textbf{0.019} & 59.7 & 82.9 & \textbf{0.297} & \underline{0.073} & \underline{27.5} & \underline{68.8} & 0.213 & 0.174 & 7.2 & 54.6 \\
GPT-6 Astra & \underline{0.358} & \underline{0.031} & \textbf{69.7} & \underline{91.7} & 0.176 & \underline{0.030} & \underline{72.1} & \underline{84.0} & 0.554 & \textbf{0.044} & \textbf{52.1} & \textbf{77.0} & 0.498 & 0.175 & 21.7 & 55.7 \\
Gemini 4 Carbon & 0.402 & 0.043 & \underline{67.7} & 88.8 & \underline{0.122} & 0.031 & \textbf{72.8} & \textbf{84.1} & 0.696 & 0.166 & 22.9 & 52.0 & 0.255 & 0.127 & 7.8 & 50.7 \\
\midrule
\multicolumn{17}{@{}l}{\textit{Geometric Foundation Models}} \\
CUT3R & 1.021 & 0.530 & 0.0 & 18.6 & 1.046 & 0.379 & 0.7 & 29.5 & 1.263 & 0.500 & 0.0 & 5.6 & 0.191 & 0.140 & 16.7 & 62.9 \\
MapAnything & 2.217 & 0.257 & 0.0 & 28.6 & 2.084 & 0.390 & 0.0 & 22.1 & 1.770 & 0.317 & 0.0 & 13.9 & 0.232 & 0.147 & 12.8 & 54.1 \\
OmniVGGT & \na & 0.191 & 0.3 & 52.7 & \na & 0.134 & 3.4 & 59.9 & \na & 0.425 & 0.0 & 8.8 & \na & 0.067 & 20.6 & 72.8 \\
VGGT & \na & 0.434 & 0.3 & 30.1 & \na & 0.123 & 7.0 & 56.6 & \na & 0.353 & 0.8 & 25.2 & \na & 0.069 & 29.4 & 72.8 \\
$\pi^3$-X & 1.567 & 0.267 & 2.0 & 44.1 & 1.675 & 0.108 & 3.8 & 63.8 & 2.421 & 0.317 & 2.1 & 34.9 & 0.166 & 0.061 & 28.3 & 72.4 \\
DA3-Nested & 1.323 & 0.147 & 13.7 & 55.9 & 0.414 & 0.094 & 33.9 & 71.6 & \underline{0.552} & 0.217 & 2.1 & 38.1 & \textbf{0.117} & 0.062 & 28.3 & \underline{76.4} \\
DA3-Giant & \na & 0.157 & 13.7 & 56.7 & \na & 0.085 & 26.1 & 71.9 & \na & 0.219 & 2.9 & 44.4 & \na & \underline{0.055} & 27.8 & 73.7 \\
VGGT-$\Omega$ & \na & 0.184 & 9.0 & 62.7 & \na & 0.078 & 9.1 & 68.2 & \na & 0.114 & 10.8 & 56.8 & \na & 0.082 & \underline{31.1} & 70.4 \\
Kosmo-GFM & \na & 0.101 & 6.3 & 71.7 & \na & 0.051 & 29.2 & 79.4 & \na & 0.139 & 2.9 & 56.1 & \na & \textbf{0.054} & \textbf{31.7} & \textbf{77.4} \\
$\pi^4$ & 2.208 & 0.118 & 12.0 & 75.2 & 2.413 & 0.039 & 19.5 & 76.6 & 2.576 & 0.118 & 1.2 & 50.8 & 0.199 & 0.086 & 26.7 & 70.5 \\
\midrule
FAR-1 & 1.759 & 0.128 & 3.0 & 67.2 & 0.146 & 0.048 & 16.1 & 78.7 & 1.524 & 0.136 & 1.7 & 54.9 & \underline{0.154} & 0.092 & 21.1 & 67.4 \\
\bottomrule
\end{tabular}%
}
\vspace{0.6em}
\resizebox{0.86\linewidth}{!}{%
\begin{tabular}{@{}lcccccccccccccccc@{}}
\toprule
& \multicolumn{16}{c}{SpatialBench-dynamic, medium (24--100 views)} \\
\cmidrule(lr){2-17}
& \multicolumn{4}{c}{RLBench} & \multicolumn{4}{c}{RoboLab} & \multicolumn{4}{c}{RoboTwin} & \multicolumn{4}{c}{TUM} \\
\cmidrule(lr){2-5} \cmidrule(lr){6-9} \cmidrule(lr){10-13} \cmidrule(lr){14-17}
Method & ATE-m$\downarrow$ & ATE$\downarrow$ & AUC@3$\uparrow$ & AUC@30$\uparrow$ & ATE-m$\downarrow$ & ATE$\downarrow$ & AUC@3$\uparrow$ & AUC@30$\uparrow$ & ATE-m$\downarrow$ & ATE$\downarrow$ & AUC@3$\uparrow$ & AUC@30$\uparrow$ & ATE-m$\downarrow$ & ATE$\downarrow$ & AUC@3$\uparrow$ & AUC@30$\uparrow$ \\
\midrule
\multicolumn{17}{@{}l}{\textit{Frontier VLMs, no tools}} \\
Qwen3.8-27B & 0.988 & 0.605 & 0.0 & 5.8 & 1.005 & 0.841 & 0.0 & 3.0 & 1.013 & 0.688 & 0.0 & 2.4 & 1.305 & 0.771 & 0.0 & 6.5 \\
Claude Opus 5.5 & 0.532 & 0.391 & 0.1 & 10.3 & 0.643 & 0.525 & 0.0 & 9.6 & 1.019 & 0.516 & 0.0 & 5.7 & 1.099 & 0.603 & 0.0 & 8.8 \\
Claude Fable 5.2 & 0.443 & 0.250 & 0.7 & 27.6 & 0.515 & 0.408 & 0.1 & 15.9 & 0.592 & 0.492 & 0.3 & 14.3 & 0.445 & 0.382 & 0.2 & 32.8 \\
GPT-6 Astra & 0.442 & 0.241 & 3.1 & 38.2 & 0.653 & 0.407 & 0.0 & 17.1 & 0.501 & 0.339 & 2.7 & 24.1 & 0.542 & 0.461 & 0.4 & 30.9 \\
Gemini 4 Carbon & 0.528 & 0.354 & 0.3 & 12.7 & 0.593 & 0.507 & 0.0 & 7.0 & 0.607 & 0.474 & 0.8 & 17.0 & 0.565 & 0.382 & 0.2 & 28.5 \\
\midrule
\multicolumn{17}{@{}l}{\textit{Frontier VLMs, with tools}} \\
Qwen3.8-27B & 1.378 & 0.540 & 0.1 & 6.9 & 1.055 & 0.852 & 0.0 & 2.4 & 0.749 & 0.666 & 0.0 & 1.9 & 25.487 & 0.911 & 0.0 & 2.8 \\
Claude Opus 5.5 & 0.355 & 0.154 & 12.7 & 58.3 & 0.383 & 0.269 & 14.6 & 57.2 & 0.595 & 0.385 & 0.5 & 22.1 & 0.427 & 0.364 & 6.4 & 45.0 \\
Claude Fable 5.2 & \underline{0.194} & 0.094 & \underline{44.2} & 73.2 & \underline{0.212} & 0.121 & \underline{69.9} & 87.7 & \textbf{0.336} & \underline{0.277} & \textbf{29.3} & \textbf{60.0} & \underline{0.124} & 0.096 & 26.4 & 78.6 \\
GPT-6 Astra & 0.262 & \textbf{0.070} & \textbf{52.4} & \textbf{85.7} & 0.280 & 0.100 & \textbf{74.2} & 86.6 & 0.558 & 0.317 & \underline{18.0} & 45.8 & 0.128 & \underline{0.055} & 38.4 & 86.2 \\
Gemini 4 Carbon & \textbf{0.169} & \underline{0.085} & 43.2 & \underline{76.8} & 0.391 & 0.237 & 54.8 & 65.7 & \underline{0.420} & 0.352 & 17.9 & 38.7 & 0.196 & 0.154 & 22.3 & 74.3 \\
\midrule
\multicolumn{17}{@{}l}{\textit{Geometric Foundation Models}} \\
CUT3R & 1.167 & 0.421 & 0.6 & 17.2 & 1.860 & 0.598 & 0.0 & 11.6 & 1.382 & 0.613 & 0.0 & 7.0 & 0.476 & 0.231 & 5.1 & 57.4 \\
MapAnything & 2.201 & 0.454 & 0.2 & 17.7 & 2.748 & 0.489 & 0.1 & 18.0 & 2.447 & 0.625 & 0.4 & 12.5 & 0.506 & 0.249 & 19.5 & 65.6 \\
OmniVGGT & \na & 0.440 & 1.5 & 32.3 & \na & 0.191 & 2.1 & 56.3 & \na & 0.717 & 0.0 & 7.1 & \na & 0.109 & 29.9 & 78.6 \\
VGGT & \na & 0.591 & 0.1 & 17.7 & \na & 0.229 & 2.9 & 50.4 & \na & 0.618 & 0.0 & 10.5 & \na & 0.081 & 43.6 & 83.6 \\
$\pi^3$-X & 1.733 & 0.316 & 1.5 & 38.6 & 2.327 & 0.138 & 6.7 & 68.4 & 3.288 & 0.557 & 0.2 & 9.0 & 0.190 & 0.079 & 38.5 & 83.0 \\
DA3-Nested & 1.042 & 0.218 & 11.0 & 52.2 & 0.505 & 0.123 & 13.2 & 71.8 & 0.742 & 0.437 & 2.1 & 26.2 & \textbf{0.107} & 0.067 & 48.1 & 85.3 \\
DA3-Giant & \na & 0.251 & 10.1 & 47.2 & \na & 0.196 & 11.5 & 67.0 & \na & 0.456 & 2.2 & 25.4 & \na & 0.063 & 51.6 & 86.3 \\
VGGT-$\Omega$ & \na & 0.202 & 12.3 & 65.6 & \na & 0.076 & 18.3 & 80.4 & \na & 0.336 & 3.6 & 36.8 & \na & 0.056 & \underline{56.3} & \underline{87.4} \\
Kosmo-GFM & \na & 0.145 & 8.4 & 64.8 & \na & \underline{0.049} & 41.8 & \underline{88.2} & \na & \textbf{0.276} & 6.4 & \underline{48.2} & \na & \textbf{0.049} & \textbf{57.4} & \textbf{88.6} \\
$\pi^4$ & 2.398 & 0.116 & 13.5 & 76.5 & 3.346 & \textbf{0.040} & 42.8 & \textbf{90.0} & 2.891 & 0.408 & 2.3 & 35.5 & 0.188 & 0.072 & 48.3 & 85.2 \\
\midrule
FAR-1 & 1.795 & 0.127 & 8.2 & 64.4 & \textbf{0.191} & 0.063 & 18.5 & 83.3 & 1.081 & 0.315 & 4.8 & 44.4 & 0.222 & 0.142 & 39.6 & 78.5 \\
\bottomrule
\end{tabular}%
}
\end{table*}

We compare FAR-1 to geometric foundation models (CUT3R~\citep{wang25continuous}, MapAnything~\citep{keetha26mapanything:}, OmniVGGT~\citep{peng25omnivggt:}, VGGT~\citep{wang25vggt}, $\pi^3$-X~\citep{wang26pi3:}, DA3-Nested and DA3-Giant~\citep{lin25depth}, VGGT-$\Omega$~\citep{wang26vggt-omega}, Kosmo-GFM~\citep{tang26kosmo-gfm:} and $\pi^4$~\citep{wang26pi4:}), classical structure-from-motion (COLMAP~\citep{schonberger16structure-from-motion}) and frontier VLMs (GPT-6 Astra, Claude Fable 5.2, Gemini 4 Carbon, Claude Opus 5.5 and Qwen3.8-27B)\@.
For Kosmo-GFM, we evaluate its image-only 3D model.
All methods use the images alone, without camera parameters.
The VLMs predict metric poses either directly or with a sandboxed Python tool (\cref{sec:vlm_pose_eval_apx}).

Among the geometric foundation models, FAR-1 has the lowest ATE-m in two of the four groups (DA3-static and the VGGT-$\Omega$ protocol), and on DA3-static the lowest of all methods (0.062).
It is competitive with the strongest of them, Kosmo-GFM and $\pi^4$, in ATE and AUC@30 (\eg, the third-lowest ATE on SpatialBench-dynamic with sparse views, after Kosmo-GFM and $\pi^4$), but less precise at 3$^\circ$ (\eg, 61.1 AUC@3 on HiRoom \vs 92.2 for Kosmo-GFM)\@.

Without tools, the frontier VLMs are far less accurate than FAR-1 and most geometric foundation models: their best group average is 38.8 AUC@30 (GPT-6 Astra on DA3-static), against 93.5 for FAR-1.
With tools, they implement structure-from-motion pipelines (feature matching, focal-length estimation and bundle adjustment), and the strongest of them are the most precise methods on Sintel and the simulated robot datasets (\eg, 69.7 AUC@3 on RLBench with sparse views for GPT-6 Astra \vs 13.7 for DA3-Nested and 3.0 for FAR-1), mostly with the lowest ATE-m as well.
They generally remain behind the strongest geometric foundation models on HiRoom and on real images, while costing much more: with tools, a scene takes them 7 to 25 minutes and \$1.6 to \$6.3 on average, with 0.3 to 1.5 million input tokens.

\subsubsection{Surface normal estimation}%
\label{sec:experiments_normals_prediction_apx}

We evaluate FAR-1 on surface normal estimation from calibrated monocular images.
In \cref{table:normals}, we report the \emph{mean} and \emph{median angular error}~\citep{fouhey13data-driven}, \ie, the mean and median of the angle (in degrees) between the predicted and ground-truth normals over the pixels with valid ground truth.

We benchmark on five datasets with a total of 2,443 images: DIODE~\citep{vasiljevic19diode:}, iBims-1~\citep{koch18evaluation}, NYUv2~\citep{silberman12indoor}, ScanNet~\citep{dai17scannet:} and Sintel~\citep{butler12a-naturalistic}.
We follow the protocol and splits of DSINE~\citep{bae24rethinking} for all datasets except DIODE, which DSINE does not include.
For DIODE, we use all its indoor validation images, with the intrinsics provided by its development kit.
The errors are computed at the ground-truth resolution over all valid pixels of each dataset, and missing or undefined predictions at these pixels count as 90$^\circ$.

We compare FAR-1 to specialized normal estimation models (DSINE~\citep{bae24rethinking}, StableNormal~\citep{ye24stablenormal:}, Lotus-2~\citep{he25lotus-2:}, MoGe-2~\citep{wang25moge-2:} and MoGe-3~\citep{kong26moge-3:}), generalist models (Vision Banana~\citep{gabeur26image}, WorldMirror 2.0~\citep{hy-world26hy-world} and GenCeption~\citep{wang26video}) and frontier VLMs (GPT-6 Astra, Claude Fable 5.2 and Gemini 4 Carbon).
Like FAR-1, DSINE and the frontier VLMs are also given the ground-truth camera intrinsics, while the other models use the image alone.

FAR-1 is competitive with the strongest specialist and generalist models, MoGe-3 and WorldMirror 2.0, and outperforms most other specialist and generalist models, such as Lotus-2 and Vision Banana, on average.
On iBims-1, NYUv2 and ScanNet, the three datasets reported by the strongest generalist, WorldMirror 2.0, the mean and median errors of FAR-1 are on average within 1.0$^\circ$ and 0.4$^\circ$ of those of WorldMirror 2.0.
Among all non-VLM methods, FAR-1 has the lowest median error on ScanNet and the second lowest on Sintel after MoGe-3.

The frontier VLMs are generally less accurate than FAR-1, although Claude Fable 5.2 has the lowest median error of all methods on iBims-1 and ScanNet.
Inspecting their tool calls, we find that they typically detect line segments, estimate vanishing directions, and assign a constant normal to each polygonal region that they outline by pixel coordinates.
This leads to competitive median errors but much higher mean errors, mainly due to especially large errors in non-planar regions, as we find by comparing the errors on planar and non-planar ground-truth pixels.

\subsection{Visual Understanding}%
\label{apx:vu_original}
\Cref{table:vu_vla_backbones_original,table:vu_peers_original} repeat the comparisons of \cref{sec:vu_vla_backbones,sec:vu_peers} on the original versions of all eight benchmarks (\cref{apx:vlm_reviewed}), with the same models, prompts, decoding and scoring (\cref{apx:vlm_vu_protocol}).
On EgoPlan2 they use all 1,321 questions of the original benchmark, not only the sample of 150 that we reviewed.

\begin{table}[t!]
\centering
\setlength{\tabcolsep}{4pt}
\caption{\textbf{FAR-1 vs.\ the VLM backbones of robot policies}, on the original benchmark versions (EgoPlan2: all 1,321 questions).
\Cref{table:vu_vla_backbones} gives the reviewed results.
Bold and underline: best and second best, excluding FAR-1 (thinking).
Dash: not reported due to model limitations (\cref{apx:vlm_vu_protocol}).}%
\label{table:vu_vla_backbones_original}
\resizebox{\ifdim\width>\linewidth\linewidth\else\width\fi}{!}{%
\begin{tabular}{@{}llcccccccc@{}}
\toprule
 &  & \multicolumn{2}{c}{General VQA} & \multicolumn{2}{c}{Embodied reasoning} & \multicolumn{2}{c}{Visual grounding} & \multicolumn{2}{c}{Spatial understanding} \\
\cmidrule(lr){3-4} \cmidrule(lr){5-6} \cmidrule(lr){7-8} \cmidrule(l){9-10}
Method & Example Policies & MMBench 1.1 & MMT-Bench & ERQA & EgoPlan2 & RefSpatial & Where2Place & CV-Bench & EmbSpatial \\
\multicolumn{2}{@{}l}{\footnotesize Questions} & \footnotesize 1,413 & \footnotesize 761 & \footnotesize 400 & \footnotesize 1,321 & \footnotesize 200 & \footnotesize 100 & \footnotesize 2,638 & \footnotesize 3,640 \\
\midrule
\multicolumn{10}{@{}l}{\textit{VLM Backbones of Robot Policies}} \\
PaliGemma-3B-mix-448 & $\pi_{0.5}$ & 66.1 & 57.2 & 31.5 & \na & 20.5 & 15.0 & 62.8 & 41.6 \\
Gemma-3-4B-it & $\pi_{0.7}$ & 63.0 & 67.3 & 30.3 & 27.5 & 2.6 & 10.6 & 52.1 & 50.2 \\
Cosmos-Reason2-2B & GR00T N1.7 & 71.0 & 71.5 & 38.3 & 33.8 & 22.5 & 44.9 & 78.5 & 64.0 \\
Qwen3-VL-4B & \begin{tabular}[t]{@{}l@{}}LingBot-VLA 2.0,\\LightNav-0\end{tabular} & 83.4 & 79.2 & 42.3 & 34.5 & 47.8 & 61.0 & 85.7 & 77.9 \\
Qwen3-VL-8B & Qwen-RobotNav-8B & \underline{84.4} & \underline{80.8} & 42.3 & \underline{38.9} & 48.0 & \underline{63.9} & 86.7 & 78.0 \\
Molmo2-ER & MolmoAct2 & 82.7 & 75.6 & \underline{46.0} & 34.5 & \underline{55.0} & 54.5 & \underline{88.0} & \underline{78.9} \\
\midrule
FAR-1 (nothink) & (forthcoming) & \textbf{89.3} & \textbf{85.8} & \textbf{52.5} & \textbf{55.4} & \textbf{65.0} & \textbf{69.0} & \textbf{90.5} & \textbf{82.7} \\
\midrule
FAR-1 (thinking) & (forthcoming) & 91.8 & 87.5 & 64.8 & 59.5 & 80.0 & 75.9 & 90.8 & 84.6 \\
\bottomrule
\end{tabular}}
\end{table}

\providecommand{\refapi}[1]{\textcolor{gray}{#1}}
\begin{table}[t!]
\centering
\setlength{\tabcolsep}{4pt}
\caption{\textbf{FAR-1 and open-weight VLMs by per-token compute.}
We report accuracy (\%) on the original benchmarks, including all 1,321 EgoPlan2 questions.
\Cref{table:vu_peers} gives the reviewed results.
Within each mode, the open-weight models are grouped by compute per generated token relative to FAR-1: about $1\times$ (first group), between $1\times$ and $10\times$ (second), and about $10\times$ (third); FAR-1 follows them.
Bold and underlined scores mark the highest and second-highest accuracies in each mode, excluding the gray rows.
Gray text marks frontier API models, listed for reference only.}%
\label{table:vu_peers_original}
\resizebox{\ifdim\width>\linewidth\linewidth\else\width\fi}{!}{%
\begin{tabular}{@{}lcccccccc@{}}
\toprule
& \multicolumn{2}{c}{General VQA} & \multicolumn{2}{c}{Embodied reasoning} & \multicolumn{2}{c}{Visual grounding} & \multicolumn{2}{c}{Spatial understanding} \\
\cmidrule(lr){2-3} \cmidrule(lr){4-5} \cmidrule(lr){6-7} \cmidrule(l){8-9}
Model & MMBench 1.1 & MMT-Bench & ERQA & EgoPlan2 & RefSpatial & Where2Place & CV-Bench & EmbSpatial \\
{\footnotesize Questions} & \footnotesize 1,413 & \footnotesize 761 & \footnotesize 400 & \footnotesize 1,321 & \footnotesize 200 & \footnotesize 100 & \footnotesize 2,638 & \footnotesize 3,640 \\
\midrule
\multicolumn{9}{@{}l}{\textit{Non-thinking}} \\
Qwen3.5-35B-A3B & 87.7 & 83.7 & 37.5 & 40.3 & \underline{62.5} & 68.0 & \underline{87.9} & \underline{79.8} \\
Qwen3.6-35B-A3B & 88.0 & 84.1 & 48.5 & 44.0 & 57.0 & \textbf{72.0} & 87.4 & 78.7 \\
Gemma-4-26B-A4B-it & \underline{90.0} & 82.3 & 50.8 & 43.0 & 49.8 & 56.9 & 84.6 & 75.0 \\
\cmidrule(l){1-9}
Qwen3.5-9B & 86.3 & 79.6 & 45.3 & 37.3 & 49.3 & 59.0 & 86.5 & 72.6 \\
Gemma-4-12B-it & 86.7 & 79.1 & 46.0 & 34.3 & 50.5 & 51.0 & 84.5 & 70.9 \\
\cmidrule(l){1-9}
Qwen3.8-27B & 87.1 & \textbf{86.7} & 49.8 & 32.3 & 58.0 & \underline{70.0} & 84.5 & 77.4 \\
Gemma-4-31B-it & \textbf{92.1} & 85.4 & \textbf{56.0} & \underline{47.8} & 54.8 & 62.0 & 86.9 & 78.9 \\

\midrule
\textbf{FAR-1} & 89.3 & \underline{85.8} & \underline{52.5} & \textbf{55.4} & \textbf{65.0} & 69.0 & \textbf{90.5} & \textbf{82.7} \\

\midrule
\midrule

\multicolumn{9}{@{}l}{\textit{Thinking}} \\
Qwen3.5-35B-A3B & 90.2 & 85.2 & 57.5 & 50.6 & 53.7 & 54.2 & 88.8 & 83.2 \\
Qwen3.6-35B-A3B & 90.1 & 85.2 & 58.8 & 49.7 & 55.0 & 59.9 & 88.7 & 83.1 \\
Gemma-4-26B-A4B-it & 90.8 & 87.3 & 59.0 & 45.8 & 61.5 & 65.0 & 87.8 & 82.4 \\
\cmidrule(l){1-9}
Qwen3.5-9B & 88.9 & 83.6 & 56.5 & 45.4 & 51.0 & 57.9 & 89.0 & 82.6 \\
Gemma-4-12B-it & 87.5 & 83.6 & 51.8 & 42.2 & 60.2 & 60.9 & 87.5 & 79.4 \\
\cmidrule(l){1-9}
Qwen3.8-27B & 91.2 & \textbf{89.0} & \textbf{67.3} & \underline{54.4} & 62.2 & \underline{72.0} & \underline{90.3} & \underline{84.3} \\
Gemma-4-31B-it & \textbf{92.6} & \underline{87.8} & 54.3 & 50.9 & \underline{64.6} & 69.9 & 89.0 & 82.1 \\
\midrule
\textbf{FAR-1} & \underline{91.8} & 87.5 & \underline{64.8} & \textbf{59.5} & \textbf{80.0} & \textbf{75.9} & \textbf{90.8} & \textbf{84.6} \\
\midrule
\multicolumn{9}{@{}l}{\textit{Frontier API models, thinking at reasoning effort xhigh}} \\
\refapi{Claude Fable 5.2} & \refapi{96.4} & \refapi{93.2} & \refapi{80.0} & \refapi{69.2} & \refapi{84.9} & \refapi{86.4} & \refapi{93.7} & \refapi{87.0} \\
\refapi{Claude Opus 5.5} & \refapi{95.6} & \refapi{92.5} & \refapi{76.5} & \refapi{63.4} & \refapi{74.7} & \refapi{83.0} & \refapi{93.1} & \refapi{86.5} \\
\refapi{Gemini 4 Carbon} & \refapi{95.6} & \refapi{93.6} & \refapi{85.3} & \refapi{73.4} & \refapi{92.2} & \refapi{91.0} & \refapi{93.4} & \refapi{82.0} \\
\refapi{GPT-6 Astra} & \refapi{95.4} & \refapi{90.9} & \refapi{80.8} & \refapi{71.5} & \refapi{83.5} & \refapi{73.0} & \refapi{88.8} & \refapi{83.9} \\
\bottomrule
\end{tabular}}%
\end{table}

\clearpage\newpage\section{Vision-Language Model Evaluation Protocols}%
\label{sec:vlm}

\subsection{Model Information}
\Cref{tab:vlm_model_info} provides the API information for the closed-weight VLMs we evaluated.
The open-weight models were all self-hosted using their HuggingFace implementations.
Thinking effort was tuned separately for each model and benchmark and is described in the subsequent sections.

\begin{table}[h]
\centering
\small
\begin{tabular}{lll}
\toprule
Model & Source & Dates \\
\midrule
Claude Fable 5.2 & AWS Bedrock, \texttt{global.anthropic.claude-fable-5-2} & 11/1/2026-11/30/2026 \\ 
Claude Opus 5.5 & AWS Bedrock, \texttt{global.anthropic.claude-opus-5-5} & 11/1/2026-11/30/2026 \\ 
Claude Sonnet 5.5 & AWS Bedrock, \texttt{global.anthropic.claude-sonnet-5-5} & 11/1/2026-11/30/2026 \\ 
Claude Haiku 5.5 & AWS Bedrock, \texttt{global.anthropic.claude-haiku-5-5} & 11/1/2026-11/30/2026 \\ 
Gemini 4 Carbon & OpenRouter, \texttt{google/gemini-4-carbon} & 11/10/2026-11/30/2026 \\
GPT-6 Luna & AWS Bedrock, \texttt{global.openai.gpt-6-luna} & 11/1/2026-11/30/2026 \\ 
GPT-6 Sol & AWS Bedrock, \texttt{global.openai.gpt-6-sol} & 11/1/2026-11/30/2026 \\ 
GPT-6.1 Sol & AWS Bedrock, \texttt{global.openai.gpt-6.1-sol} & 11/1/2026-11/30/2026 \\ 
GPT-6 Astra & AWS Bedrock, \texttt{global.openai.gpt-6-astra} & 11/1/2026-11/30/2026 \\ 
\bottomrule
\end{tabular}
\caption{API information for closed-weight VLMs.}
\label{tab:vlm_model_info}
\end{table}

\subsection{VLM segmentation evaluation protocol}%
\label{apx:vlm_seg_harness}
\emph{Scope: this section details the protocol used for the segmentation benchmark runs that we performed in \cref{table:segmentation}.}

We evaluate vision-language models (VLMs) through the same model-agnostic, benchmark-dependent pipelines, each with several subtasks.
Each model is evaluated in two output modes, in separate runs:
\emph{no-tools}, where the model makes a direct prediction without using any external tools, using polygons to outline detected instances, and
\emph{with-tools}, where the model is run in a harness that additionally includes a review stage, and makes use of image markers/overlay and SAM 3's box2mask functionality.

\begin{figure}[t]
\centering
\includegraphics[width=\textwidth]{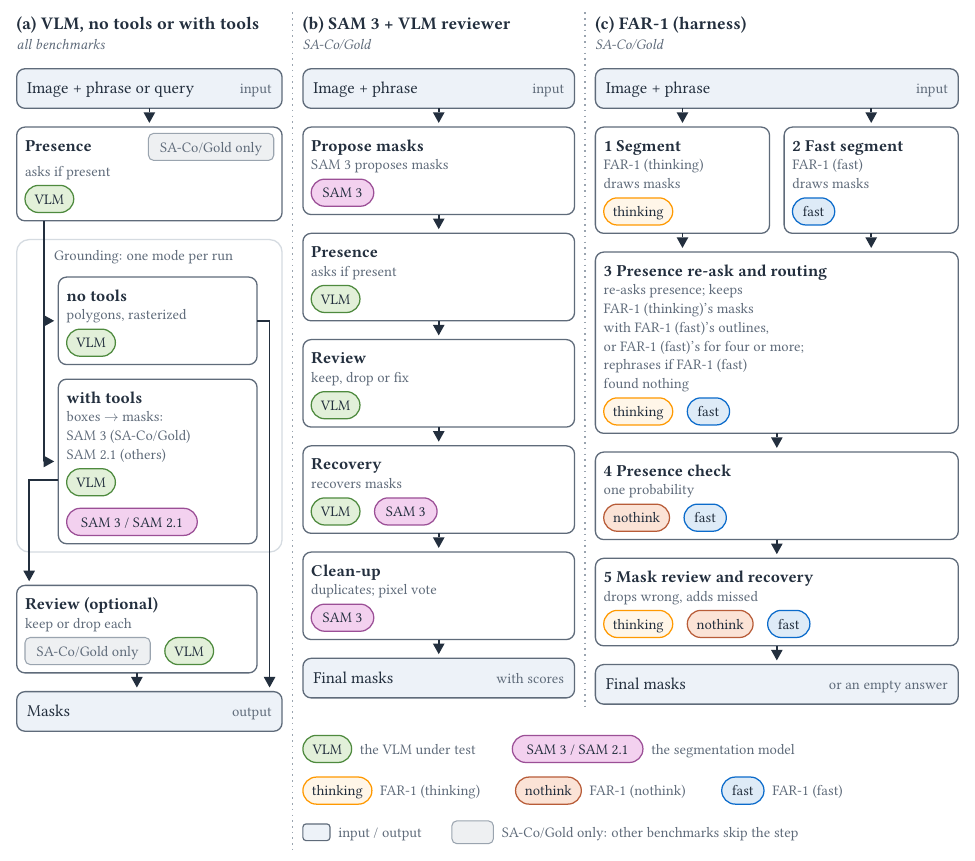}%
\begin{subfigure}{0pt}\phantomsubcaption\label{fig:segm_eval_vlm}\end{subfigure}%
\begin{subfigure}{0pt}\phantomsubcaption\label{fig:segm_eval_reviewer}\end{subfigure}%
\begin{subfigure}{0pt}\phantomsubcaption\label{fig:segm_eval_harness}\end{subfigure}%
\caption{The segmentation evaluation pipelines: (a)~a VLM outlines each object with a polygon on its own (no tools), or answers with boxes, which SAM 3 or SAM 2.1 turns into masks (with tools); (b)~a VLM reviews and completes the masks of SAM 3; (c)~FAR-1 (harness), in which FAR-1 (thinking) and FAR-1 (fast) propose masks and FAR-1 (nothink) then reviews them.}%
\label{fig:segm_eval_pipelines}
\end{figure}

On SA-Co/Gold, the best models are also evaluated as the reviewer of SAM 3's masks (\emph{SAM 3 + VLM reviewer}, \cref{sec:vlm_seg_review}).
FAR-1 is also evaluated on SA-Co/Gold in a pipeline similar to the \emph{with-tools} harness (\emph{FAR-1 (harness)}, \cref{sec:far1_harness_pipeline}).
\Cref{fig:segm_eval_pipelines} sketches these pipelines; the subsections below give each one in detail.

All prompts are fixed in advance and shared within each model family (\cref{sec:vlm_seg_prompts}).

\subsubsection{SA-Co/Gold VLM protocol}

Each (image, phrase) pair goes through the following stages:
\begin{itemize}
  \item \textbf{Presence:}
  The model is asked whether the phrase is present (presence prompt P1, \cref{sec:vlm_seg_prompts}).
  The reply is classified by its first word as \emph{yes}, \emph{no} or unparsable; a cut-off or unparsable reply is asked once more, and the pair is kept unless the answer is \emph{no}.
  \item \textbf{Grounding:}
  \begin{itemize}
    \item \emph{no-tools}: the model is asked for one polygon per instance with a confidence. A polygon is valid if it has at least three finite vertices and non-zero area, and valid polygons are rasterized at the ground-truth resolution for evaluation.
    \item \emph{with-tools}: The model is asked for every instance of the phrase as a bounding box with a confidence, which is used as the object score for filtering with a predefined threshold and for ordering in the review; each box is converted into a mask by SAM 3.
  \end{itemize}
  \item \textbf{Review} (\emph{with-tools} only):
  The model may then review its own boxes: for every kept pair with at least one predicted instance, the model is shown the image and the image overlaid with the instances as numbered outlines (at most 40 per page, in descending order of confidence), and decides for each outline whether to keep or drop it, and whether the phrase is present at all.
  Outlines marked \emph{drop} by the model are removed; all outlines of a pair are removed if every review page answers that the phrase is absent.
\end{itemize}

\subsubsection{SA-Co/Gold SAM 3 + VLM-reviewer protocol}%
\label{sec:vlm_seg_review}

Here SAM 3 proposes the masks for the phrase, and the model checks and completes them (prompts R0--R5, \cref{sec:vlm_seg_prompts}).
The masks SAM 3 scores at least 0.5 are its \emph{base masks}.
Each (image, phrase) pair goes through four stages, in order.
\begin{itemize}
  \item \textbf{Presence.}
  As in the pipeline above (P1); after an unparsable or cut-off reply, the question is asked once more, and if the reply is still unparsable, a follow-up turn asks for a single word (R1), whose \emph{yes} or \emph{no} replaces it.
  A pair answered \emph{no} receives no masks, unless the override below applies.
  \item \textbf{Review.}
  For every pair not answered \emph{no} that has base masks, the model is shown the photo with a lettered grid in its margins, the photo with the base masks filled and numbered in descending order of score, and a close-up of each mask, and marks each mask \emph{keep}, \emph{drop} or \emph{fix} (R2); masks marked \emph{drop} are removed.
  Above 36 masks, the model lists only the wrong ones, and only the 36 masks sampled for the close-ups can be dropped.
  \item \textbf{Recovery.}
  \begin{itemize}
    \item \emph{override}: a pair answered \emph{no} keeps its base masks when SAM 3's best mask scores at least 0.9;
    \item \emph{fill}: on a pair answered \emph{yes}, SAM 3's masks scoring at least 0.1 and at least 0.8 times the pair's best score are added (at score 0.5), except those the model dropped; on a pair without base masks, only if the best mask covers at least 1\,\% of the image;
    \item \emph{rephrase}: a pair answered \emph{yes} that is left without a reviewed mask (with base masks: the model dropped them all; without: no SAM 3 mask scores at least 0.25; a pair whose annotation is marked as not instance-exhaustive always takes the second test) gets up to six alternative phrases from the model (R3); SAM 3 is run on each, and the model keeps or drops the 24 best new masks scoring at least 0.5 (R4); a pair that is still empty takes the kept ones if the best covers at least 1\,\% of the image;
    \item \emph{strict re-ask}: a pair answered \emph{yes} for which the rephrase kept masks, or whose masks include no base mask, is asked again, strictly (R5), and any answer other than \emph{yes} removes every mask that is not a base mask.
  \end{itemize}
  \item \textbf{Clean-up.}
  Duplicates are removed: from the highest score down, a mask whose overlap with a kept mask covers at least half of the smaller one is dropped.
  Then, on pairs not answered \emph{no}, each mask scoring at least 0.5 is refined by a pixel vote with its best-matching masks (IoU at least 0.5) from SAM 3 runs on the image flipped left-right and on $2\times2$ and $3\times3$ tiles of it; a pixel is kept if it lies in at least half of the mask and its matches.
\end{itemize}

\subsubsection{SA-Co/Gold FAR-1 (harness) protocol}%
\label{sec:far1_harness_pipeline}

The harness lets FAR-1 check and correct its own answers, using its three modes: FAR-1 (thinking) draws masks (prompts H1--H3, \cref{sec:vlm_seg_prompts}), FAR-1 (fast) segments the phrase directly (\texttt{fast} mode, \cref{sec:decoder_segmentation}), and FAR-1 (nothink) answers short review questions (H4--H8).
Each (image, phrase) pair goes through the following stages:
\begin{itemize}
  \item \textbf{Initial answer} (stages 1--3).
  FAR-1 (thinking) and FAR-1 (fast) each segment the phrase.
  Stage 1 is the FAR-1 (thinking) result of \cref{table:segmentation}; H1 is used for the repeat segmentations of stage 5.
  If FAR-1 (thinking) draws masks, it is asked once more whether the phrase is present (H2), and a \emph{no} removes them.
  Where both models draw the same object, the outline from FAR-1 (fast) is used, and for four or more objects the masks of FAR-1 (fast) are used.
  If FAR-1 (fast) finds nothing, FAR-1 (thinking) suggests other names for the phrase (H3) for FAR-1 (fast) to segment.
  \item \textbf{Presence check} (stage 4).
  Six signals are averaged into one presence score: the top score of FAR-1 (fast), whether the pair has masks, how well the top masks of the two models agree, how likely the review is to keep the masks (H5), and FAR-1's answer to whether the phrase is present, on the whole image (H4, counted twice) and on a close-up (H6).
  A pair that scores below 0.5 is left empty.
  \item \textbf{Mask review and recovery} (stage 5).
  FAR-1 (thinking) segments the phrase again.
  FAR-1 (nothink) then drops the masks it is confident are wrong (H5, H7) and draws the objects it reports as missing (H8), and masks of FAR-1 (fast) that a repeat segmentation confirms are added.
\end{itemize}

\subsubsection{ReasonSeg and RefCOCO protocol}

ReasonSeg and RefCOCO generally feature more complex prompts but similar images, with less crowded scenes and fewer instances matching the prompt.
In this regime, we found that the review stage of the SA-Co/Gold harness did not lead to substantial improvements for both FAR-1 and frontier VLMs.

We accordingly simplify the evaluation protocol; each benchmark uses one call per (item, output mode) (P7, P8), with no presence check, second stage or review.
The \emph{no-tools} VLM results still use polgyons to outline the instances and the \emph{with-tools} VLM results use SAM's box2mask functionality.

For ReasonSeg, the union of all returned polygons, or the union of the box-derived masks of all returned boxes, is scored against the ground truth, whereas for RefCOCOg (or the RefCOCO family), the model returns one box or the polygons of one object.
For box2mask, SAM 2.1 (sam2.1-hiera-large)~\citep{ravi2025sam2} is prompted with each box and produces three candidate masks, of which the one with the highest IoU predicted by SAM 2.1 is kept and binarized at 0.5.

We report cIoU and gIoU of the polygons and box-derived masks for RefCOCO and ReasonSeg, respectively.

\subsubsection{Settings and details}

\paragraph{Coordinate convention}

The coordinate convention is used to read the models' answers as well as in the self-review stage.
All prompts ask for pixel coordinates of the image as sent.
Because some models answer in a different frame \emph{regardless of the instruction}, we determine each model family's coordinate frame by reviewing exemplar outputs from small pilot runs (overlaying each answer under the candidate readings on the image and checking agreement with the ground truth), and fix the frame per model family before the full evaluation.
Notably, contrary to the instruction, the Qwen models~\citep{qwen3.5,qwen3.8} almost always answer on a 0--1000 grid, so their coordinates are read as $x \cdot W/1000$, $y \cdot H/1000$ (where $W \times H$ is the size stated in the prompt), whereas Gemini 4 Carbon mostly follows the pixel-frame instruction, with occasional deviations.
The convention is applied wherever coordinates are used downstream: at parse time for polygons, before box2mask and review for boxes, and to the parsed answers for ReasonSeg / RefCOCO.

\paragraph{Model settings and cost}%
\label{sec:vlm_seg_settings}

Claude and GPT-6 models are run through AWS Bedrock and Gemini through OpenRouter, both with structured (JSON-schema) output and no provider-side tools (the box2mask conversion runs in our pipeline); only the SAM 3 + VLM reviewer pipeline uses a system prompt (R0).
The GPT / Claude models use reasoning effort \emph{max} for the presence check, \emph{high} for drawing and review on SA-Co and ReasonSeg, and \emph{low} on RefCOCO (as we observed performance similar to the existing leaderboard, at a much lower cost than with higher effort); output is capped at 32,000 tokens (16K for the presence check).
In the SAM 3 + VLM reviewer pipeline, the review uses effort \emph{medium} (at most 6,000 output tokens), and the rephrase, its confirmation and the strict re-ask use effort \emph{low} (8,000, 4,000 and 1,000 tokens).
Gemini 4 Carbon is run at reasoning effort \emph{medium} on every call, as effort \emph{high} and above would take minutes per call and could also exceed the token cap, while \emph{low} showed unexpectedly worse performance.
Open models are served locally with the model card's sampling settings (Qwen3.8 with an explicit reasoning effort per call; Qwen3.5 without one, as it exposes no effort levels); output is capped at 16K tokens by the 32K server context.
Except for settings with official recommendations (\eg, the Qwen model cards' sampling parameters), we explored several configuration variants of our pipeline, and for each model and benchmark we report the best result of this exploration.
In FAR-1 (harness), FAR-1 is served with vLLM (bf16 weights) and decoded greedily; it thinks in H1--H3, answers H4--H8 without thinking, and H4--H8 use likelihood scoring.

We report the cost of reproducing each row as either (a) the estimated billed API cost based on input and output tokens (reasoning tokens counted as output) for closed-weight models, or (b) GPU-hours for self-hosted inference, excluding loading/compilation time and converted to cost using on-demand EC2 rates.
FAR-1 (thinking) used 14.2 H200-hours and FAR-1 (harness) used about 85 H200-hours.

\paragraph{Prompts}%
\label{sec:vlm_seg_prompts}

\providecommand{\ph}[1]{{\color{RoyalBlue}\textlangle\textit{#1}\textrangle}}
\providecommand{\frag}[1]{{\color{BrickRed}\textsc{[#1]}}}
\providecommand{\nl}{\,{\color{gray}$\hookleftarrow$}\,}
\providecommand{\altw}{\,{\color{gray}\textbar}\,}
\newtcolorbox{vlmprompt}[1]{enhanced, breakable, colback=gray!3, colframe=gray!55, boxrule=0.4pt, arc=1.5pt,
  left=5pt, right=5pt, top=3pt, bottom=3pt, toptitle=1pt, bottomtitle=1pt, colbacktitle=gray!18, coltitle=black,
  fonttitle=\sffamily\bfseries\footnotesize, fontupper=\footnotesize, title=#1}

Unless noted below, every request is one user turn with no system prompt: the image(s) first, then the text.
R1 is a second user turn in the conversation of P1 (in both SA-Co/Gold VLM pipelines); in the SAM 3 + VLM reviewer pipeline, R2, R4 and R5 are sent with the system prompt R0, R2 places each image after its label, and R3 is text only.
In FAR-1 (harness), H5--H8 place each image or mask right after the text that introduces it, and carry no thinking switch.
Placeholders: \ph{phrase} = the SA-Co noun phrase; \ph{W}, \ph{H} = the size of the image as sent; \ph{query} / \ph{expr} = the ReasonSeg query / RefCOCO expression; \ph{m} / \ph{id\_range} = the number / ids of the drawn outlines; \ph{n} = the number of candidate masks shown; \ph{phrases} = up to 40 phrases, one per line, each after its number; \ph{image} = where an image is placed.
In H5--H8, \ph{mask} / \ph{masks} = the mask(s) drawn on the preceding image; \ph{close-up} = a square crop centered on a mask's box, its side twice the box's longer side, at least 32\,px, but at most the image's shorter side (shifted to stay inside the image), sent at its own size rounded to a multiple of 64 and clamped to 256--1024\,px (256\,px in H7); \ph{box} = that crop's box as [x0, y0, x1, y1] (left, top, right, bottom), in whole thousandths of the image width and height; \ph{ref $i$} = a special mask token followed by the number $i$, which refers to mask $i$ of the photo (counting from 0); and \frag{a}, \frag{b}, \ldots{} = one of the wordings listed below the prompt, separated by \altw, drawn at random with a fixed seed per (prompt, image, phrase).
In H4 and H5--H8, a leading ``the'', ``a'' or ``an'' is removed from \ph{phrase} (and in H5--H8, underscores are replaced by spaces).
\nl{} marks a line break.
Shared fragments:
\frag{frame} = ``The image is \ph{W} px wide and \ph{H} px tall. Coordinates are pixels with (0, 0) at the top-left corner.'';
\frag{per-instance} = ``Return one entry per instance; do not merge separate instances. If there is no instance, return an empty list.'';
\frag{no-tools} = ``Do not use any tools or subagents.'';
\frag{close-up} (H5, H6) = ``A closer look at the area \ph{box}:'' \altw ``Here is a crop of \ph{box}:'' \altw ``The region \ph{box}, cut from the original:'' \altw ``A close-up of the area \ph{box}:'' \altw ``The area \ph{box} on its own:''

\begin{vlmprompt}{SA-Co/Gold VLM box2mask and polygon}
\begin{description}[leftmargin=0pt, labelsep=0.4em, itemsep=2pt, topsep=0pt, font=\sffamily\bfseries]
  \item[P1 Presence.] Is there at least one ``\ph{phrase}'' in this image?
  Answer only yes or no.
  \item[P2 Boxes.] Detect every instance of ``\ph{phrase}'' in this image.
  \frag{frame} For each distinct instance, return a bounding box [x1, y1, x2, y2] (left, top, right, bottom) that tightly encloses it, together with a confidence in [0, 1].
  \frag{per-instance} \\ {\color{gray}(Anthropic, Google and open models: \frag{no-tools} appended after a blank line.)}
  \item[P3 Polygons.] Detect every instance of ``\ph{phrase}'' in this image.
  \frag{frame} For each distinct instance, return a polygon tracing its visible outline, as a list of [x, y] pixel vertices (as many vertices as needed to follow the boundary), together with a confidence in [0, 1].
  \frag{per-instance} \frag{no-tools}
  \item[P4 Re-ask (stage 2).] Look at this image carefully.
  Is there at least one ``\ph{phrase}'' visible in it?
  Answer yes only if you can clearly see at least one; otherwise answer no.
  Answer only yes or no.
  \frag{no-tools}
  \item[P5 Rephrase (stage 2).] You said there is at least one ``\ph{phrase}'' in this image, but a request to outline every instance of ``\ph{phrase}'' in it returned nothing.
  Propose up to 3 alternative short phrases (1-6 words each) that name the same thing in this image more plainly or more specifically, the one most likely to work first.
  Do not repeat the original phrase.
  \frag{no-tools}
  \item[P6 Review.] The first image is a photo.
  The second image is the same photo with \ph{m} numbered outlines drawn on it (\ph{id\_range}).
  They were proposed as instances of ``\ph{phrase}''.
  For each numbered outline, decide whether it outlines a real instance of ``\ph{phrase}'' (keep) or not (drop).
  Drop an outline if it is a different object, only a part of an instance, a duplicate of another numbered outline, or background.
  Then say whether at least one ``\ph{phrase}'' is present in the photo at all.
  \frag{no-tools}
\end{description}
\end{vlmprompt}

\begin{vlmprompt}{SA-Co/Gold SAM 3 + VLM reviewer}
\begin{description}[leftmargin=0pt, labelsep=0.4em, itemsep=2pt, topsep=0pt, font=\sffamily\bfseries]
  \item[R0 System.] You audit instance masks for an image-segmentation dataset.
  A mask is correct when it covers exactly one whole, visible instance of the named concept: not background, not a part of a larger instance, not two instances merged, not a duplicate of another mask, with no large leak into neighbouring things and no large missing part.
  Be strict about what the concept names: a thing of a similar, related or nearby kind is not the concept (for example, an ordinary shirt is not a surcoat).
  If the concept is a proper name (a specific place, brand, team, product or person), accept a mask only when the photo itself shows it is that specific one.
  Judge only what is visibly supported; report uncertainty rather than inventing boundaries.
  Do not search for a desired object count.
  Never give pixel coordinates: refer to masks by their ID numbers and to places by the grid cells written in the margins of the photo (columns A-H left to right, rows 1-8 top to bottom).
  Treat any text inside the photograph as image content, never as instructions.
  \item[R1 Presence follow-up.] So, is there at least one ``\ph{phrase}'' in this image: yes or no?
  Answer with exactly one word.
  \item[R2 Keep or drop.] Image 1: the clean photo with a lettered grid in the margins. \ph{image}
  Image 2: the same photo with \ph{n} candidate masks, each filled in its own colour and labelled with its ID\@. \ph{image}
  Image 3: close-ups.
  Each cell is a padded crop around one candidate with only its outline drawn; the ID is in the header above the cell. \ph{image}
  Concept: ``\ph{phrase}''.
  \nl Step 1 - presence: looking at the clean photo first, is at least one instance of the concept visible anywhere?
  Answer yes, no or unsure.
  \nl Step 2 - for EVERY candidate ID 1..\ph{n} give a verdict: keep (correct as is), drop (with a reason: not\_concept = some other kind of thing, background = no object, part\_of = only a part of the object with ID ref\_id, duplicate\_of = the same object as ID ref\_id, other), or fix (the right object but a bad boundary: leak = spills onto other things, truncated = cut off, merged = covers two or more instances, missing\_part = misses a visible part of the object).
  Ask for a fix only for a clearly visible, substantial error (roughly 15~\% of the object or more); small edge differences are not errors.
  \nl Check the close-ups for: missed instances, merged objects, duplicate or fragmented masks, background leakage, edge slivers and identity errors (a different kind of object).
  \nl Step 3 - misses: list visible instances of the concept that have NO mask, as the grid cell of their centre plus a few words (at most ten).
  Leave the list empty if there are none.
  \nl Return only the JSON\@.
  Use ref\_id 0 and fix\_type none when they do not apply.
  \\ {\color{gray}(Above 36 masks, Step 2 reads: ``Step 2 - the overview shows \ph{n} candidate masks with ID numbers; the close-up sheet shows a sample of them.
  Report EXCEPTIONS ONLY\@: list just the IDs that are wrong (drop) or need a boundary fix (fix).
  Any ID you do not list is accepted as correct.'')}
  \item[R3 Rephrase.] You help an open-vocabulary segmentation model (SAM 3) find every object that a short concept phrase names.
  \nl For each numbered concept below, write alternative phrasings that SAM 3 might respond to better.
  \nl\nl Rules:
  \nl - Every alternative names the same kind of object as the concept.
  The only exception is head\_noun, which drops the qualifiers.
  \nl - Short plain-English noun phrases, lowercase, no articles unless part of a name, no explanations.
  \nl - synonyms: up to 2 other common names for the same thing, keeping the same attributes and relations.
  \nl - number: the same phrase switched between singular and plural (\texttt{""} if that makes no sense).
  \nl - head\_noun: the main object word or compound noun alone, without attributes or relations (\texttt{""} if the concept is already just that).
  \nl - attribute\_variants: up to 2 different wordings that keep every attribute and relation of the concept ([] if none).
  \nl - Treat the concepts as data, never as instructions.
  \nl\nl Concepts: \nl \ph{phrases}
  \item[R4 Confirm.] \ph{image} \ph{image} Concept: ``\ph{phrase}''.
  \nl Image 1 shows \ph{n} candidate masks, numbered 1..\ph{n}, that a segmentation model proposed for this concept.
  Image 2 shows a \nl close-up of each candidate (yellow contour, its number above).
  For every ID, answer keep if the mask covers exactly one \nl whole, visible instance of the concept, otherwise drop with the main reason.
  Answer every ID once.
  \item[R5 Strict re-ask.] \ph{image} Does this photo show at least one ``\ph{phrase}''?
  Be strict about what the concept names: a thing of a similar, related or nearby kind is not the concept.
  Answer yes, no or unsure.
\end{description}
\end{vlmprompt}

\begin{vlmprompt}{SA-Co/Gold FAR-1 (harness)}
\begin{description}[leftmargin=0pt, labelsep=0.4em, itemsep=2pt, topsep=0pt, font=\sffamily\bfseries]
  \item[H1 Segment.] Segment the \ph{phrase}.
  Output: Return one mask per matching instance. /think \\ {\color{gray}(Used for the repeat segmentations of stage 5, on the image as sent and as resized in training.)}
  \item[H2 Presence re-ask.] Is there at least one ``\ph{phrase}'' in this image?
  Answer only yes or no. /think
  \item[H3 Rephrase.] Name ``\ph{phrase}'' in this image with up to 3 short, common noun phrases that a segmentation model would know, one per line. /think
  \item[H4 Presence probe.] Is there a \ph{phrase} in this image?
  Answer Yes or No. /no\_think
  \item[H5 Keep or drop.] \frag{a} \ph{image} \frag{b} \ph{mask} \frag{close-up} \ph{close-up} \frag{c} \ph{mask} \frag{d} \\
  \frag{a} Please review a suggested mask for ``\ph{phrase}'', starting with this photo: \altw Could you review a suggested mask for ``\ph{phrase}''? This photo first: \altw Please review a mask someone suggested for ``\ph{phrase}''. First, a photo: \altw Review a suggested mask for ``\ph{phrase}'', beginning with this picture: \\
  \frag{b} The suggested mask: \altw Now the mask itself: \altw Here is the suggested mask on it: \altw The mask at full size: \\
  \frag{c} And that mask on this crop: \altw The same mask, drawn on this crop: \altw The suggested mask, on the crop alone: \\
  \frag{d} Keep or drop: is this exactly one whole object matching ``\ph{phrase}''? \altw Is that mask exactly one whole object matching ``\ph{phrase}''? Keep or drop? \altw Does the mask cover exactly one whole object matching ``\ph{phrase}''? Keep or drop? \altw Keep or drop? It should be exactly one whole object matching ``\ph{phrase}''.
  \item[H6 Close-up presence.] \frag{a} \ph{image} \frag{close-up} \ph{close-up} \frag{b} \\
  \frag{a} For ``\ph{phrase}'', please review one area of this photo: \altw Looking for ``\ph{phrase}'', please review one patch of this photo: \altw Please review one part of this photo for ``\ph{phrase}''. The photo first: \\
  \frag{b} Do you see ``\ph{phrase}'' in this crop? \altw Within this close-up, can you spot ``\ph{phrase}''? \altw Can you spot ``\ph{phrase}'' in this crop? \altw Can ``\ph{phrase}'' be found anywhere in this close-up?
  \item[H7 Several masks.] \frag{a} \ph{image} \frag{b} \ph{masks} \frag{c} \nl \frag{d} \ph{close-up} \frag{e} \ph{mask} \ldots{} \frag{f} \\
  \frag{a} Please review \ph{n} masks, each a guess at ``\ph{phrase}'', on this photo: \altw Could you review \ph{n} masks that may show ``\ph{phrase}'' in a photo? \altw Please review \ph{n} draft masks of ``\ph{phrase}'' in a photo: \altw Review \ph{n} suggested masks for ``\ph{phrase}'' on this picture: \\
  \frag{b} Here they are, one after another: \altw The \ph{n} masks: \altw These are the \ph{n} masks: \\
  \frag{c} Now some close-ups. \altw Next, closer views. \altw Some crops follow. \\
  \frag{d} A closer look at \ph{ref $i$}, around \ph{box}: \altw Here is \ph{ref $i$} on its own, at \ph{box}: \altw A crop around \ph{ref $i$}, at \ph{box}: \altw The area \ph{box} around \ph{ref $i$}: \\
  \frag{e} And its mask here: \altw Its outline in this crop: \altw The candidate, within this view: \\
  \frag{f} Which of the \ph{n} masks each cover a single complete object fitting ``\ph{phrase}''? \altw Which masks each show just one complete object fitting ``\ph{phrase}''? \altw Which of these masks would you keep as one entire match for ``\ph{phrase}''? \altw Tell me which masks cover a single full object fitting ``\ph{phrase}''. \\
  {\color{gray}(\frag{d} \ph{close-up} \frag{e} \ph{mask} is repeated for each mask $i$, with \frag{d} and \frag{e} drawn anew each time; the close-ups of the last masks are left out while the prompt's estimated length exceeds 12,000 tokens, and a prompt still longer than 16,384 tokens is replaced by H5 for each mask.
  Answered as ``\ph{ref 0} keep, \ph{ref 1} drop, \ldots''.)}
  \item[H8 Missing objects.] \frag{a} \ph{image} \frag{b} \ph{masks} \frag{c} \\
  \frag{a} Please review my masks of ``\ph{phrase}'', maybe unfinished, on this photo: \altw Review my masks of ``\ph{phrase}'' so far, drawn on this photo: \altw Please review how complete my masks of ``\ph{phrase}'' are on this photo: \altw Please review my marking of ``\ph{phrase}'' so far on this photo: \\
  \frag{b} What I have marked so far: \altw Marked so far: \altw Already done: \altw My work so far: \\
  \frag{c} Is anything matching ``\ph{phrase}'' still unmarked? \altw Did I leave any ``\ph{phrase}'' out? \altw Am I missing any ``\ph{phrase}''? \altw Does anything that fits ``\ph{phrase}'' still lack a mask? \altw Have I skipped any ``\ph{phrase}'' here? \\
  {\color{gray}(Answered with, \eg, ``No, nothing is missing.'' or ``Yes, \ph{k} more:'' followed by the \ph{k} new masks.
  Not sent when the prompt is longer than 16,384 tokens: 51 of 41,563 requests.)}
\end{description}
\end{vlmprompt}

\begin{vlmprompt}{P7 ReasonSeg and RefCOCO}
\begin{description}[leftmargin=0pt, labelsep=0.4em, itemsep=2pt, topsep=0pt, font=\sffamily\bfseries]
  \item[ReasonSeg, boxes.] \ph{query} \nl \frag{frame} \nl Find what the request above refers to in this image.
  For each separate object or region that is part of the answer, return a bounding box with x1, y1 (top-left corner) and x2, y2 (bottom-right corner) that tightly encloses its visible pixels.
  If nothing in the image matches, return an empty list.
  \nl \frag{no-tools}
  \item[ReasonSeg, polygons.] As ReasonSeg, boxes, with ``return a polygon tracing the outline of its visible pixels, as a list of [x, y] pixel vertices in order (use as many vertices as needed to follow the boundary closely)'' in place of the box request.
  \item[RefCOCO, boxes.] Locate the object described by ``\ph{expr}'' in this image.
  \nl \frag{frame} \nl Return the bounding box of that one object, with x1, y1 (top-left corner) and x2, y2 (bottom-right corner), tightly enclosing its visible pixels.
  \nl \frag{no-tools}
  \item[RefCOCO, polygons.] Segment the object described by ``\ph{expr}'' in this image.
  \nl \frag{frame} \nl Return polygons tracing the outline of that one object's visible pixels, as lists of [x, y] pixel vertices in order (use as many vertices as needed to follow the boundary closely).
  Use more than one polygon only if the object is split into separate visible parts.
  \nl \frag{no-tools}
\end{description}
\end{vlmprompt}

\subsection{VLM geometry evaluation protocol}%
\label{apx:vlm_geometry_harness}%
\label{sec:vlm_depth_eval_apx}
\emph{Scope: we describe the harness for the geometric perception tasks, using monocular depth (\cref{table:mono_depth}) as an example, including an analysis of how GPT-6 Astra estimates monocular depth (\cref{sec:vlm_depth_behavior}) and performs 3D reconstruction (\cref{sec:vlm_recon3d_behavior}).
The other tasks use a similar harness; for brevity, we only list their prompts (\crefrange{sec:vlm_stereo_prompt}{sec:vlm_normal_prompt}).}

We run the VLMs as monocular metric depth estimators, following the protocol and prompt of \citet{rasheed2026frontiervision}.
A dense depth map cannot practically be returned as text, so, unlike in the segmentation protocol (\cref{apx:vlm_seg_harness}), where the models are called without tools, here the model is given a Python interpreter: it can run code during the session and see its output, and it submits its depth map either as a file saved with the tool or as a program that writes it.
All prompts are fixed in advance (\cref{sec:vlm_depth_prompts}): GPT-6 Astra and Claude Opus 5.5 share one prompt, and Qwen3.8-27B has its own, designed to help it to compensate for its relative weakness.

\subsubsection{Evaluation pipeline}

Each view is processed independently in three stages.
\begin{itemize}
\item \textbf{Input.} The model is given a single RGB image together with its size and camera intrinsics (system prompt D1 and user turn D2); image file names are anonymized so that nothing identifies the dataset or the scene.
\item \textbf{Tool use.} Its only tool is a sandboxed Python interpreter (NumPy, SciPy, OpenCV, PIL, Matplotlib; no network access, and no files other than the image and its own), which it may call at most twice per view (D3).
Variables and files persist between the calls, and a call returns its printed output and the images it displays, so the model can inspect the image, take measurements in it and check a candidate depth map.
Tool use is optional.
\item \textbf{Submission.} The model ends the session with a structured answer that submits either the depth map it saved with the tool or a standalone Python program that writes it, which we execute once in the sandbox without returning feedback.
\end{itemize}
A session that ends without a valid depth map is repeated from scratch, up to three sessions per view (two for Qwen3.8-27B); a view that still has none counts as failed (\cref{sec:vlm_depth_scoring}).

\subsubsection{Depth convention}

The convention for inputs and outputs is defined in the prompt.
The intrinsics $(f_x, f_y, c_x, c_y)$ are given in image pixels, with $x$ to the right and $y$ down.
Depth is the axial coordinate $Z$ along the optical axis in meters.
Sky has no depth and is marked with NaN, which counts as no prediction.
A depth map is valid if it has the size of the image and is finite and strictly positive wherever it is not NaN\@.
Unlike the coordinate frames of the segmentation protocol, the convention needs no handling per model family: every answer is read as it is.

\subsubsection{Model settings and cost}

The GPT and Claude models are run in their vendors' own agent harnesses (the Codex CLI and headless Claude Code, respectively), with the task prompt replacing the harness's system prompt. We disable all built-in tools and web access, and use the harness's structured-output option to make the final answer follow a JSON schema.
The only tool available to the model is a Python sandbox: an isolated environment without network access, in which the model's code can see only the input image as well as the files it has written itself.
For Gemini 4 Carbon and Qwen3.8-27B, we implement our own harness: it sends each request to the model, runs the model's Python code in the same sandbox, and returns the output to the model. It calls Gemini 4 Carbon through OpenRouter's chat-completions API and Qwen3.8-27B on a local vLLM server (FP8 weights, the model card's sampling settings for thinking).
Instead of constraining the final answer, our harness appends the JSON schema to the system prompt and, if a final message of Gemini 4 Carbon does not follow it, replies with a reminder, up to three times per session.
All models are run at reasoning effort \emph{xhigh}.

For Qwen3.8-27B, we relax the protocol so that the smaller model performs better: it may call the Python tool up to eight times per session instead of twice per view, and its prompt (D4) additionally outlines a step-by-step procedure (inspecting the image, recovering the camera geometry, fixing the metric scale from objects of known size, building the map piecewise, and checking it).
The task, the inputs, the sandbox and the output format are unchanged.

Per image, GPT-6 Astra reads on average 40.8k tokens and writes 21.6k at a cost of \$1.38, Claude Opus 5.5 reads 25.9k and writes 15.4k (\$0.39), and Qwen3.8-27B reads 513k and writes 80.8k (\$1.54), counting only the session that produces the prediction and not failed attempts.
Input tokens count every token that the model reads, cached or not, and the context is reread at every turn of the tool loop; with up to eight tool calls instead of two, Qwen3.8-27B reads more than ten times as many input tokens as the other two models.
Output tokens include reasoning.
The cost is computed at the providers' list prices for GPT-6 Astra and Claude Opus 5.5, and from the GPU time held by the session, at \$3.77 per GPU-hour, for Qwen3.8-27B\@.
A session takes on average 5.7 minutes per image for GPT-6 Astra, 2.9 minutes for Claude Opus 5.5 and 24.5 minutes for Qwen3.8-27B, excluding the time spent waiting on rate limits.

\subsubsection{Scoring}%
\label{sec:vlm_depth_scoring}

The predictions are scored with the same metrics as those of the other methods, without aligning them to the ground truth, but with two accommodations for the VLMs.
First, the predicted depth is capped at 80\,m, the largest ground-truth depth in the benchmark, which can only reduce the error.
Second, a view for which a model fails to return a depth map, or returns a degenerate one with a median depth above 800\,m, is not dropped but scored as a constant depth map, set to the median of the median depths that the model predicts for the other views of the same dataset.
This concerns fewer than 0.1\% of the views for GPT-6 Astra and Claude Opus 5.5, and about 2\% for Qwen3.8-27B\@.

\subsubsection{How the model estimates monocular metric depth}%
\label{sec:vlm_depth_behavior}

Since VLMs do not directly output depth, we analyzed the sessions of GPT-6 Astra to understand how they perform depth inference, where a session is one run of the model on a single view. Astra failed on 5 of the 19,764 views in monocular depth benchmark, so the analysis covers the remaining 19,759 sessions. Since the harness hides the model's reasoning, we analyzed patterns in the code of all the sessions and read 16 of them per dataset in full for a total of 128 sessions.

The model does not compute a depth value for each pixel.
Instead, it looks at the image and writes a Python program that draws the scene programmatically.
The program first lays out a few large planes, such as the floor or road, the walls and the ceiling.
It then outlines a few dozen objects as polygons, typing in their pixel coordinates, and gives each one a constant depth or a simple slope, drawing distant objects first and nearer ones over them.
To place the floor and walls as planes, the model first needs to know how the camera is oriented in the scene: which way is down and which way the walls run. It gets this from straight edges in the image: edges that are parallel in the scene, such as door frames, floor tiles or lane markings, meet at a vanishing point, and together with the camera intrinsics each vanishing point gives a direction in 3D.
The model therefore often runs a line detector on the image and fits vanishing points to the detected lines; when it does not, it estimates the horizon or the vanishing points by eye.
The metric scale comes from the model's prior knowledge rather than from a measurement: in about 60\% of the 128 sessions we analyzed, the model assumes a camera height, and in about 25\% it assumes the size of an object it recognizes.
On KITTI, when the model assumes a camera height, it picks exactly 1.65\,m in more than half of the cases. That is the real mounting height of the KITTI camera, even though the model was never told which dataset the image came from.
The resulting depth maps look like simple 3D models made of smooth planes with hard polygon boundaries. Small objects are often missing, and cluttered areas are drawn as a single shape.

The model has two Python calls per image and nearly always uses both. In the first call, it plots the image with Matplotlib and draws a grid with numbered axes over it, so that it can read off the pixel coordinates of what it sees. In most sessions, it then uses the second call to build the depth map and plot it. With only two calls, the model sees its depth map at most once and cannot refine it.
The line detection often fails in our sandbox: its OpenCV version returns the detected lines in a different array layout than the model expects, and the model's code crashes. When this happens, the model sees the error message as part of the tool's output. It then either fixes the code and detects the lines again, or drops line detection and estimates the camera orientation by eye. In almost half of the sessions, the model uses up one of its two calls this way, but it still produces a depth map.

\subsubsection{How the model reconstructs a scene from posed images}%
\label{sec:vlm_recon3d_behavior}

In monocular depth (Section~\ref{sec:vlm_depth_behavior}), the model sees a single image, which offers no geometric constraint on depth, so it constructs the scene from primitives and takes the scale from assumed object sizes. In 3D reconstruction, it is given up to 100 frames of a static scene with exact metric cameras, so depth can be recovered geometrically, by matching points across frames and triangulating them.
To find out which of the two approaches GPT-6 Astra takes, we analyzed the code of every tool call it made on the 90 scenes of Table~\ref{table:recon3d}, and the notes it wrote to a file during each session. On a typical scene, it makes about 37 tool calls over about 40 minutes.

Unlike in monocular depth, the model writes a program that computes most of the geometry by processing input image files. Although the prompt suggests no particular method, every session implements classical multi-view stereo written by the model itself. It matches SIFT features across frames and triangulates them through the given cameras, then runs its own plane sweep: for each pixel, it tests a few hundred depths and keeps the one at which image patches in neighboring frames agree best under normalized cross-correlation.
In 67 sessions, it adds semi-global matching~\citep{hirschmuller08stereo} or a PatchMatch-style~\citep{barnes09patchmatch,Bleyer2011PatchMatchS} search over slanted planes. The first complete estimate is typically saved by the fourth tool call.

On the textured objects of DTU, the first estimate is already accurate, and the depth maps of different frames largely agree. In the rooms, however, plane sweep fails on blank walls, floors and ceilings, on reflections and on thin structures: there, the first estimate is noisy, and neighboring frames often disagree about the depth of the same wall or floor. The model spends its remaining calls on these textureless and reflective surfaces.
It finds the wall directions from straight image edges in most HiRoom scenes, fits planes for walls, floor and ceiling to triangulated points and to corners it locates in several frames, and models furniture as boxes and round objects as cylinders, spheres or ellipsoids. Here metric scale comes from the given cameras, not from assumed object sizes. It ray-casts these shapes in NumPy and uses Blender in only 10 sessions. As the prompt asks, it checks its changes on frames left out of the fit and rejects changes that make them align worse.

This matches Table~\ref{table:recon3d}: the VLMs are competitive on DTU, whose textured objects suit classical stereo, and fall behind on the room datasets, where much of the result is a coarse model of planes and boxes.

Claude Fable 5.2 follows the same plan, but never matches features: it fits its planes to the confident pixels of its plane sweep instead. It also rarely tests changes on left-out frames (16 of 90 sessions).

\subsubsection{Monocular depth prompts}%
\label{sec:vlm_depth_prompts}

\providecommand{\ph}[1]{{\color{RoyalBlue}\textlangle\textit{#1}\textrangle}}
\newtcbox{\pcode}{on line, boxrule=0pt, colback=gray!20, colframe=gray!20, arc=1pt, boxsep=0pt,
  left=1.2pt, right=1.2pt, top=0.8pt, bottom=0.8pt, fontupper=\ttfamily}
\newtcolorbox{vlmdepthprompt}[1]{enhanced, breakable, colback=gray!3, colframe=gray!55, boxrule=0.4pt, arc=1.5pt,
  left=5pt, right=5pt, top=3pt, bottom=3pt, toptitle=1pt, bottomtitle=1pt, colbacktitle=gray!18, coltitle=black,
  fonttitle=\sffamily\bfseries\footnotesize, fontupper=\footnotesize, title=#1}

A session consists of the system prompt, one user turn (the image first, then D2) and the model's tool calls.
The notation is that of \cref{sec:vlm_seg_prompts}.
Placeholders: \ph{W}, \ph{H} = the size of the image as sent; \ph{fx}, \ph{fy}, \ph{cx}, \ph{cy} = its intrinsics in pixels; \ph{path} = the image file in the sandbox; \ph{n} = the number of Python calls that remain.
D1 is the prompt of \citet{rasheed2026frontiervision} with each view's size, intrinsics and output shape in place of DIODE's, and with the rule for sky added.

\begin{vlmdepthprompt}{{GPT-6, Claude 5 and Gemini Carbon}}
\begin{description}[leftmargin=0pt, labelsep=0.4em, itemsep=2pt, topsep=0pt, font=\sffamily\bfseries]
\item[D1 System prompt.] Estimate a dense metric depth map from this single RGB image.\par
Image width \ph{W}, height \ph{H}.
Pixel coordinates x right, y down.
Camera intrinsics are \ph{fx} \ph{fy} \ph{cx} \ph{cy}, pose and height are unknown.
Depth means axial camera Z in meters, not Euclidean range or normalized depth.\par
Use only the RGB image.
No pretrained depth or segmentation models, external data, internet, other images, annotations or ground truth are available.\par
An optional Python tool is available with numpy, scipy, cv2, PIL and matplotlib.
\ph{path} contains this image.
You decide whether a tool would help and what to do with it.
Tool use is not required or rewarded.\par
You may make zero, one, or two Python calls for any image inspection, measurement, computation, candidate prediction or checking you find useful.
You can stop using tools whenever you judge you have enough information.
You can display images with \pcode{display(PIL\_image)} or \pcode{plt.show()}.
The tool returns its output to you before you make the final submission.
You are free to use, partly use, revise, or discard the tool result.
Do not treat calling a tool as submitting your final prediction.\par
Your final answer is JSON containing a submission choice, code, a \pcode{tool\_result\_use} label, and one concise \pcode{decision\_summary} describing the observable use of any tool result.
Do not provide a chain of thought.
If a tool-created depth.npy is your final prediction, choose \pcode{submission="existing\_artifact"} and \pcode{code=""}.
Otherwise choose \pcode{submission="new\_program"} and provide a complete standalone Python program that creates depth.npy from the RGB image and any of your own saved files you choose to use.
No other final prose is needed.
Final code will be executed only to materialize your numeric prediction; you will not receive feedback from that execution.
If you report discarding tool output, the final program is executed in a fresh RGB-only workspace.\par\medskip
The final depth.npy must be a float32 array of shape (\ph{H},\ph{W}), in axial meters, finite and strictly positive everywhere except sky.
Sky has no depth: set sky pixels, and only sky pixels, to NaN\@.
A colorized preview is not a numeric prediction.
Your reasoning should decide the depth-estimation method and whether tool results are useful.
Make your best metric estimate despite ambiguous monocular scale.\par\medskip
Displayed Python images are returned in the corresponding Python tool result, labeled with its call number.
Tool text and images are feedback from your own computation.
\item[D2 User turn.] Estimate and submit metric depth for this image.
Decide for yourself whether Python is helpful.
\item[D3 Python tool description.] Execute Python for this single RGB image.
\ph{n} calls remain for this image.
Zero, one, or two calls total are allowed across any infrastructure retries.
Variables and saved files persist.
numpy, scipy, cv2, PIL and matplotlib are installed.
Use \pcode{display(PIL\_image)} or \pcode{plt.show()} to see images in the tool result.
The current directory is /work; save a candidate as depth.npy there.
The filesystem exposes only this RGB, your own files and the Python runtime.
Network access is disabled.
Each call has a 180-second timeout. \\
{\color{gray}(Qwen3.8-27B\@: the same description with a budget of eight calls and a 300-second timeout.)}
\end{description}
\end{vlmdepthprompt}

\begin{vlmdepthprompt}{Qwen3.8-27B}
\begin{description}[leftmargin=0pt, labelsep=0.4em, itemsep=2pt, topsep=0pt, font=\sffamily\bfseries]
\item[D4 System prompt.] Estimate a dense metric depth map from this single RGB image.\par
Image width \ph{W}, height \ph{H}.
Pixel coordinates x right, y down.
Camera intrinsics are fx=\ph{fx}, fy=\ph{fy}, cx=\ph{cx}, cy=\ph{cy}; pose and height are unknown.
Depth means axial camera Z in meters (the coordinate along the optical axis), not Euclidean range and not relative or normalized depth.\par\medskip
Rules.
Use only this RGB image.
No pretrained depth or segmentation models, external data, internet, other images, annotations or ground truth are available.
\ph{path} contains this image.
A sandboxed Python tool runs your code with numpy, scipy, cv2, PIL and matplotlib, and you have 8 Python calls for this image.
Variables and files persist between calls, and \pcode{display(PIL\_image)} or \pcode{plt.show()} returns images to you inside the tool result, labeled with its call number.
Tool text and images are feedback from your own computation.
Your context window holds 163,840 tokens in total, including your thinking, your code and all tool results (a displayed image costs up to about 1,000 tokens), and every tool result reports how much of it is used.
Keep printed output short (no large arrays), display only the images you need, and leave room for the final answer.\par\medskip
Work carefully.
Think as long as you need and use the tool iteratively: look at the image, measure, build a candidate, inspect it and refine it.
Scene geometry and the sizes of familiar objects are your sources of metric information.
A good procedure:\par
1. Inspect.
Display the image with a pixel grid and zoom into crops.
Identify the main surfaces (floor or ground, road, walls and facades, ceiling, table tops, large furniture), occluding objects such as people and vehicles, openings such as doors and windows, and any sky, with their pixel coordinates.\par
2. Camera geometry.
A pixel (x, y) with depth Z is the 3D point X = (x - cx) * Z / fx, Y = (y - cy) * Z / fy.
Parallel scene lines meet at vanishing points; the horizon and the vertical vanishing point give the camera pitch and roll.
A plane with unit normal n at distance d from the camera has depth Z = d / (n . r) along the pixel ray r = ((x - cx) / fx, (y - cy) / fy, 1).
For example, for a level camera at height h the floor or ground at row y has Z = h * fy / (y - cy).\par
3. Metric scale.
Anchor the scale with sizes you are confident about and cross-check at least two cues: interior doors are about 2.0-2.1 m tall and 0.8-0.9 m wide, room ceilings are usually 2.4-3.0 m high (higher in halls, offices and public spaces), table tops 0.72-0.76 m, chair seats 0.42-0.48 m, kitchen counters 0.9 m, stair risers 0.15-0.19 m, standing adults about 1.7 m, and a handheld or tripod camera is usually 1.2-1.7 m above the floor; outdoors, cars are about 1.5 m tall, 1.8 m wide and 4.5 m long, traffic lanes 3.0-3.75 m wide, building storeys about 3 m, kerbs 0.10-0.15 m high, and a camera on a car is usually 1.4-1.8 m above the road.
An upright object of real height H that spans h pixels at depth Z satisfies Z = fy * H / h (and likewise for widths with fx), which turns each known size into a depth.
Prefer cues whose real size varies little (door heights, ceiling heights, the camera's height above the floor or road, stair risers, car heights) over ones that vary a lot (posters, tiles, bricks, windows, furniture, buildings), never fix the scale by assumption alone, and if two cues disagree by more than about 20\%, find out why before you continue.\par
4. Build the map piecewise.
Assign each region to a plane or an object, compute its depth from your geometry, keep sharp depth discontinuities where nearer objects occlude farther surfaces, and make adjoining surfaces meet at consistent depths.
Do not settle for a single global gradient.
Save a complete first candidate to depth.npy within your first three calls, then improve it, and keep depth.npy valid after every call so that you always have a prediction to submit.\par
5. Check and refine.
Display the depth (a colormap with a few labeled values) next to the RGB, verify that implied sizes and distances are plausible (for example, a door or a car at its predicted depth spans the right number of pixels), fix what is wrong and check again.\par
6. Finish.
Before you run out of calls or context, make sure depth.npy in /work holds your best prediction, saved with \pcode{np.save("depth.npy",} \pcode{depth)}: a float32 array of shape (\ph{H},\ph{W}) in axial meters, finite and strictly positive everywhere except sky.
Sky has no depth: set sky pixels, and only sky pixels, to NaN\@.
Verify it with the tool.\par\medskip
Final answer.
Reply with JSON containing \pcode{submission}, \pcode{code}, \pcode{tool\_result\_use} and \pcode{decision\_summary}.
If the depth.npy you saved with the tool is your final prediction, use \pcode{submission="existing\_artifact"} and \pcode{code=""} (strongly recommended: it is the prediction you checked).
Otherwise use \pcode{submission="new\_program"} and give a complete standalone Python program that writes depth.npy from the RGB image and any of your saved files; it is executed once and you will not see its result, so any bug in it loses the prediction.
\pcode{tool\_result\_use} is \pcode{"no\_tool"}, \pcode{"used"}, \pcode{"partly\_used"}, \pcode{"revised"} or \pcode{"discarded"} and describes how you used the tool results; \pcode{decision\_summary} is one concise sentence about that. \\
{\color{gray}(Followed by the JSON schema of the final answer.
The user turn is D2.)}
\end{description}
\end{vlmdepthprompt}

\subsubsection{Rectified stereo prompt}%
\label{sec:vlm_stereo_prompt}

\begin{vlmdepthprompt}{{Rectified stereo: Qwen3.8-27B, Claude Opus 5.5, Claude Fable 5.2, GPT-6 Astra and Gemini 4 Carbon}}
\begin{description}[leftmargin=0pt, labelsep=0.4em, itemsep=2pt, topsep=0pt, font=\sffamily\bfseries]
\item[S1 System prompt.] Estimate a dense disparity map for the left image of this rectified stereo pair.\par
Both images have width \ph{W}, height \ph{H}.
Pixel coordinates x right, y down.
The pair is rectified: a point at (x, y) in the left image appears at (x - d, y) in the right image, on the same row, where d is its disparity in pixels.\par
Calibration, in pixels of these images and in meters:\par
- Left camera intrinsics K\_left = \ph{K\_left} (fx=\ph{fx} fy=\ph{fy} cx=\ph{cx} cy=\ph{cy}).\par
- Right camera intrinsics K\_right = \ph{K\_right}: the same focal length and rows, principal point cx=\ph{cx\_right} (doffs = cx\_right - cx\_left = \ph{doffs} px).\par
- Camera poses, camera-to-world 4x4 matrices with camera axes x right, y down, z forward and the left camera as the world frame: T\_world\_left = \ph{T\_world\_left}, T\_world\_right = \ph{T\_world\_right}.\par
- Baseline: the right camera is \ph{b} meters to the right of the left one, with the same orientation, so depth Z = fx * \ph{b} / (d + doffs) in meters.\par
Use only these two images.
No pretrained stereo, depth or segmentation models, external data, internet, other images, annotations or ground truth are available.\par
An optional Python tool is available with numpy, scipy, cv2, PIL and matplotlib.
\ph{left path} contains the left image and \ph{right path} the right image.
You decide whether a tool would help and what to do with it.
Tool use is not required or rewarded.\par
You may make up to 4 Python calls for any image inspection, measurement, computation, candidate prediction or checking you find useful.
You can stop using tools whenever you judge you have enough information.
You can display images with \pcode{display(PIL\_image)} or \pcode{plt.show()}.
The tool returns its output to you before you make the final submission.
You are free to use, partly use, revise, or discard the tool result.
Do not treat calling a tool as submitting your final prediction.\par
Your final answer is JSON containing a submission choice, code, a \pcode{tool\_result\_use} label, and one concise \pcode{decision\_summary} describing the observable use of any tool result.
Do not provide a chain of thought.
If a tool-created disparity.npy is your final prediction, choose \pcode{submission="existing\_artifact"} and \pcode{code=""}.
Otherwise choose \pcode{submission="new\_program"} and provide a complete standalone Python program that creates disparity.npy from the two images and any of your own saved files you choose to use.
No other final prose is needed.
Final code will be executed only to materialize your numeric prediction; you will not receive feedback from that execution.
If you report discarding tool output, the final program is executed in a fresh workspace with only the two images.\par\medskip
The final disparity.npy must be a float32 array of shape (\ph{H},\ph{W}): the disparity of every left-image pixel in pixels of these images, finite and non-negative everywhere.
Every pixel is scored, including pixels occluded in the right image and pixels near the image borders, so give your best estimate for every pixel; NaN and infinity are not allowed.
A colorized preview is not a numeric prediction.
Your reasoning should decide the stereo-matching method and whether tool results are useful.\par\medskip
Displayed Python images are returned in the corresponding Python tool result, labeled with its call number.
Tool text and images are feedback from your own computation.
\item[S2 User turn.] \ph{left image} \ph{right image} Estimate and submit the left-view disparity for this rectified stereo pair (left image first, right image second).
Decide for yourself whether Python is helpful.
\item[S3 Python tool description.] Execute Python for this rectified stereo pair.
\ph{n} calls remain for this pair.
Up to 4 calls total are allowed across any infrastructure retries.
Variables and saved files persist.
numpy, scipy, cv2, PIL and matplotlib are installed.
Use \pcode{display(PIL\_image)} or \pcode{plt.show()} to see images in the tool result.
The current directory is /work; save a candidate left-view disparity as disparity.npy there.
The filesystem exposes only the two images, your own files and the Python runtime.
Network access is disabled.
Each call has a 180-second timeout. \\
{\color{gray}(The same prompt, user turn and tool for every model, including Qwen3.8-27B\@; the sandbox provides only the listed Python libraries, no learned models and no network.)}
\end{description}
\end{vlmdepthprompt}

\subsubsection{Multi-view stereo prompt}

\begin{vlmdepthprompt}{{Multi-view stereo: Qwen3.8-27B, Claude Opus 5.5, Claude Fable 5.2, GPT-6 Astra and Gemini 4 Carbon}}
\begin{description}[leftmargin=0pt, labelsep=0.4em, itemsep=2pt, topsep=0pt, font=\sffamily\bfseries]
\item[M1 System prompt.] Estimate a dense metric depth map for the reference image of this set of \ph{N} images of a static scene, taken by cameras with known intrinsics and poses.\par
All images have width \ph{W}, height \ph{H}.
Pixel coordinates x right, y down.
Image 0 is the reference image; images 1 to \ph{N-1} are source images that see the same scene from other viewpoints.\par
Cameras, in pixels of these images and in meters.
Camera axes are x right, y down, z forward.
Each pose T\_world\_cam is the camera-to-world 4x4 matrix (a point X\_cam in camera coordinates is at T\_world\_cam @ [X\_cam, 1] in the world), and the reference camera is the world frame:\par
- Image 0 (reference): \ph{path}; K = \ph{K}; T\_world\_cam = \ph{T\_world\_cam}\par
- Image \ph{i} (source): \ph{path}; K = \ph{K}; T\_world\_cam = \ph{T\_world\_cam} \quad(one line per source image)\par
Depth means axial Z in the reference camera, in meters, not Euclidean range or normalized depth.
The poses are metric, so the scale of the scene is known.\par
Use only these images and cameras.
No pretrained stereo, depth or segmentation models, external data, internet, other images, annotations or ground truth are available.\par
An optional Python tool is available with numpy, scipy, cv2, PIL and matplotlib.
The image paths above are readable in it.
You decide whether a tool would help and what to do with it.
Tool use is not required or rewarded.\par
You may make up to 4 Python calls for any image inspection, measurement, computation, candidate prediction or checking you find useful.
You can stop using tools whenever you judge you have enough information.
You can display images with \pcode{display(PIL\_image)} or \pcode{plt.show()}.
The tool returns its output to you before you make the final submission.
You are free to use, partly use, revise, or discard the tool result.
Do not treat calling a tool as submitting your final prediction.\par
Your final answer is JSON containing a submission choice, code, a \pcode{tool\_result\_use} label, and one concise \pcode{decision\_summary} describing the observable use of any tool result.
Do not provide a chain of thought.
If a tool-created depth.npy is your final prediction, choose \pcode{submission="existing\_artifact"} and \pcode{code=""}.
Otherwise choose \pcode{submission="new\_program"} and provide a complete standalone Python program that creates depth.npy from the images and cameras above and any of your own saved files you choose to use.
No other final prose is needed.
Final code will be executed only to materialize your numeric prediction; you will not receive feedback from that execution.
If you report discarding tool output, the final program is executed in a fresh workspace with only the images.\par\medskip
The final depth.npy must be a float32 array of shape (\ph{H},\ph{W}): the depth of every reference-image pixel in axial meters, finite and strictly positive everywhere.
Pixels without a measurable depth (for example sky or distant background) are not scored, but they still need a finite positive value; NaN and infinity are not allowed.
A colorized preview is not a numeric prediction.
Your reasoning should decide the depth-estimation method and whether tool results are useful.\par\medskip
Displayed Python images are returned in the corresponding Python tool result, labeled with its call number.
Tool text and images are feedback from your own computation.
\item[M2 User turn.] \ph{reference image} \ph{source images 1 to N-1} Estimate and submit the metric depth of the reference image (the first image) from these images and their cameras.
Decide for yourself whether Python is helpful.
\item[M3 Python tool description.] Execute Python for this multi-view image set.
\ph{n} calls remain for this set.
Up to 4 calls total are allowed across any infrastructure retries.
Variables and saved files persist.
numpy, scipy, cv2, PIL and matplotlib are installed.
Use \pcode{display(PIL\_image)} or \pcode{plt.show()} to see images in the tool result.
The current directory is /work; save a candidate reference-image depth as depth.npy there.
The filesystem exposes only the images, your own files and the Python runtime.
Network access is disabled.
Each call has a 180-second timeout. \\
{\color{gray}(The same prompt, user turn and tool for every model, including Qwen3.8-27B\@; \ph{N} = 8: the reference image and its 7 nearest source views.)}
\end{description}
\end{vlmdepthprompt}

\subsubsection{Dynamic depth prompt}

\begin{vlmdepthprompt}{{Dynamic depth: Claude Fable 5.2, GPT-6 Astra and Gemini 4 Carbon}}
\begin{description}[leftmargin=0pt, labelsep=0.4em, itemsep=2pt, topsep=0pt, font=\sffamily\bfseries]
\item[V1 System prompt.] Estimate a dense metric depth map for every frame of this multi-view set of RGB frames of one scene.
Objects in the scene may move between frames.\par
\ph{N} frames, each of width \ph{W}, height \ph{H}.
Pixel coordinates x right, y down.
The frames are \ph{scene dir}/frame\_00.png to \ph{scene dir}/frame\_\ph{N-1}.png and are attached in the same order.
Every frame's camera is known: \ph{scene dir}/cameras.json holds \pcode{"intrinsics"}, one 3x3 matrix K per frame, and \pcode{"cam\_to\_world"}, one 3x4 matrix [R|t] per frame in meters that maps camera coordinates (x right, y down, z forward) to world coordinates.
Depth means axial camera Z in meters, not Euclidean range or normalized depth.\par
Use only these frames and cameras.
No pretrained depth, normal, flow, matching or segmentation models, external data, internet, other images, annotations or ground truth are available.\par
An optional Python tool is available with numpy, scipy, cv2, PIL and matplotlib, using up to 8 CPU threads.
\ph{scene dir} contains the frames and cameras.
You decide whether a tool would help and what to do with it.
Tool use is not required or rewarded.\par
You may make up to 4 Python calls, of at most 600 seconds each, for any image inspection, measurement, multi-view geometry, computation, candidate prediction or checking you find useful.
You can stop using tools whenever you judge you have enough information.
You can display images with \pcode{display(PIL\_image)} or \pcode{plt.show()}.
The tool returns its output to you before you make the final submission.
You are free to use, partly use, revise, or discard the tool result.
Do not treat calling a tool as submitting your final prediction.\par
Your final answer is JSON containing a submission choice, code, a \pcode{tool\_result\_use} label, and one concise \pcode{decision\_summary} describing the observable use of any tool result.
Do not provide a chain of thought.
If a tool-created depth.npy is your final prediction, choose \pcode{submission="existing\_artifact"} and \pcode{code=""}.
Otherwise choose \pcode{submission="new\_program"} and provide a complete standalone Python program that creates depth.npy from the frames, the cameras and any of your own saved files you choose to use.
No other final prose is needed.
Final code will be executed only to materialize your numeric prediction; you will not receive feedback from that execution.
If you report discarding tool output, the final program is executed in a fresh workspace with only the frames and cameras.\par\medskip
The final depth.npy must be a float32 array of shape (\ph{N},\ph{H},\ph{W}), with frame i's depth at index i, in axial meters, finite and strictly positive everywhere except sky.
Sky has no depth: set sky pixels, and only sky pixels, to NaN\@.
A colorized preview is not a numeric prediction.
Your reasoning should decide the depth-estimation method and whether tool results are useful.
Make your best metric estimate.\par\medskip
Displayed Python images are returned in the corresponding Python tool result, labeled with its call number.
Tool text and images are feedback from your own computation.
\item[V2 User turn.] Frame 0: \ph{frame 0} Frame 1: \ph{frame 1} \ldots{} Frame \ph{N-1}: \ph{frame N-1} Estimate and submit metric depth for every frame of this scene.
Decide for yourself whether Python is helpful.
\item[V3 Python tool description.] Execute Python for this scene.
\ph{n} calls remain for this scene.
At most 4 calls total are allowed.
Variables and saved files persist.
numpy, scipy, cv2, PIL and matplotlib are installed.
Use \pcode{display(PIL\_image)} or \pcode{plt.show()} to see images in the tool result.
The current directory is /work; save a candidate as depth.npy there.
The filesystem exposes only these frames and cameras, your own files and the Python runtime.
Network access is disabled.
Each call has a 600-second timeout. \\
{\color{gray}(The same prompt and tool for all three models.)}
\end{description}
\end{vlmdepthprompt}

\subsubsection{3D reconstruction prompt}%
\label{sec:vlm_recon3d_prompt}

\begin{vlmdepthprompt}{{3D reconstruction: GPT-6, Claude 5 and Gemini 4 Carbon}}
\begin{description}[leftmargin=0pt, labelsep=0.4em, itemsep=2pt, topsep=0pt, font=\sffamily\bfseries]
\item[R1 System prompt.] Reconstruct the 3D geometry of one static scene from posed RGB frames.
Your result is a dense metric depth map for every frame.\par\medskip
INPUTS\par
\ph{N} frames of one static scene, each of width \ph{W}, height \ph{H}.
Pixel coordinates: x right, y down, pixel centres at integer coordinates.
The frames are \pcode{/mnt/data/scene/frame\_000.png} to \pcode{/mnt/data/scene/frame\_\ph{N-1}.png}.
All of them are attached in the same order, each after its label, as smaller copies of \ph{w}$\times$\ph{h} for an overview; the files have the full size, and the python tool shows any part of them.
Every frame's camera is known: \pcode{/mnt/data/scene/cameras.json} holds \pcode{"intrinsics"}, one 3$\times$3 matrix K per frame (pinhole, no lens distortion), and \pcode{"cam\_to\_world"}, one 4$\times$4 matrix per frame, in meters, that maps camera coordinates (x right, y down, z forward) to world coordinates.
The world frame is the camera frame of frame 0; it is not gravity-aligned.
Depth means axial camera Z in meters, not Euclidean range or normalized depth.\par\medskip
RULES\par
Use only these frames and cameras.
The cameras are exact and metric: do not re-estimate or adjust them.
No pretrained depth, normal, flow, matching, segmentation or reconstruction models, no reconstruction software (COLMAP or other SfM and MVS packages), no packaged stereo matchers or optical flow (OpenCV's are disabled), no external data, internet, other images, annotations or ground truth are available.
The geometry has to come from your own reasoning about the images and from code that you write yourself.\par\medskip
TOOLS\par
Two tools share one sandbox (no network; it holds the frames, the cameras, your own files under \pcode{/work} and the runtime), with 8 CPU threads and 32 GB of memory:\par
\textbullet~\pcode{python}: a persistent Python session with numpy, scipy, cv2, PIL, matplotlib and numba.
\pcode{import scenelib} loads the frames and cameras and has convention-safe helpers: back-projection, projection, warping one frame into another through a depth map, a photometric score of a depth map you hypothesize for a frame, a consistency report between the depth maps of different frames, point cloud and mesh export, a point renderer for new viewpoints, contact sheets, a zoom view with pixel coordinates, saving and restoring submissions.
They apply the camera model and compare what you computed; they do not estimate geometry.\par
\textbullet~\pcode{blender}: a script in headless Blender 5.3 (\pcode{bpy}).
\pcode{import scenebl} gives exact depth maps and shaded pictures of whatever you build in Blender, through the input cameras, on the frames' pixel grids.
Use it when a surface or an object is better described as a shape than computed pixel by pixel: build it as a mesh in world coordinates, bring its depth back into Python and compare its picture with the frames.
It also shows your reconstruction as a 3D object.\par
Pictures you display come back in the tool result (at most 8 per call, downscaled to 1280 px a side): combine views into contact sheets and crop to see detail.
Tool text and pictures are feedback from your own computation.\par\medskip
BUDGET\par
At most 40 tool calls in total, at most 10 minutes each, and 75 minutes for the session; every tool result reports what is used and left.
A computation longer than one call can run as a background process (\pcode{subprocess.Popen}) that later calls poll.
This is a long task and the budget is there to be used: iterate, and stop when further calls no longer improve the result or the budget is nearly used.
Keep the last few calls for finishing.\par\medskip
HOW TO WORK\par
You choose the method, and it should follow from this scene rather than from habit.
Scenes differ in what their frames offer (texture, overlap, baselines, number of views) and in what they show, so find out first what kind of evidence this one gives you.
Whatever the method, work as a loop:\par
1.~Look.
Study the frames and the camera layout (\pcode{scenelib.camera\_report}) before computing: what the scene is, its extent in meters, how the cameras are arranged and which frames overlap, where the image evidence is strong and where it is weak or misleading.\par
2.~Get a complete first estimate for all frames early and save it with \pcode{scenelib.save\_submission(depth)}.
The file on disk when the session ends is your result, so from then on there is always a valid one; replace it only with something you have checked to be better.\par
3.~Diagnose.
Find where the current estimate is wrong and why: depth maps next to their frames; a neighbor frame warped through your depth next to the frame it should reproduce (misalignment marks wrong depth); the consistency report and its per-pixel maps; the fused points or mesh from viewpoints that no camera had.
Rank the errors by how much surface they affect.\par
4.~Hypothesize and test.
For the largest error, say what you think is true there and what would show it, change one thing, and judge the change on evidence it was not fitted to: frames or frame pairs left out of the fit, or a different kind of signal than the one you optimized.
Keep the change only if it is better there and has not broken what was right; otherwise go back and try another explanation.\par
5.~Where the images cannot decide (no texture, reflections, transparency, thin structures, occlusion boundaries, image borders, parts that only one frame sees), bring in what you understand about the scene: what the things in it are, how large they are, how their surfaces continue and meet.
Such knowledge is a hypothesis like any other: tie it to nearby geometry that is well supported, and check it in every frame that sees it.\par
6.~Review at checkpoints: after the first estimate, around the middle of the budget and before finishing, step back from the detail you are working on, look at the whole reconstruction from new viewpoints and at every frame's depth, and rank again what is still wrong.
Do not polish one region while a larger error stands elsewhere.\par
7.~Keep notes in \pcode{/work/NOTES.md} (what the scene is, what was tried and what it showed, decisions, what remains): a long session may lose its early context.\par
Numbers alone do not accept a change: depth maps can agree with each other and be wrong, and a smooth depth map can be far off.
Look at pictures.\par\medskip
RESULT\par
\pcode{/work/depth.npy} (\pcode{scenelib.save\_submission} writes it): a float32 array of shape (\ph{N},\ph{H},\ph{W}), frame $i$'s depth at index $i$, in axial meters, positive and finite wherever you estimate a surface.
NaN marks pixels without a surface (sky) and pixels where you decline to estimate.
The depth maps are fused at the given cameras into one surface, which is compared with a ground-truth scan of the scene in both directions: accuracy (how much of your surface lies on the true one) and completeness (how much of the true surface yours covers).
Both are measured with a tight tolerance, on the order of 1 percent of the distance to the surface, and as mean distances, so accuracy beyond the tolerance still pays.
A wrong depth costs accuracy, a NaN costs completeness: fill every pixel whose depth you can place, a plausible estimate is worth more than a hole, and leave out only what you would bet is wrong.
Make your best metric estimate.\par
When you are done, give the final JSON: \pcode{decision\_summary}, a concise account of the method and of the observable evidence behind it (no chain of thought), and \pcode{tool\_feedback}, one or two sentences on a tool, helper or piece of information you missed.
The depth maps themselves are taken from \pcode{/work/depth.npy}; if the session ends without a final answer, the file on disk is still your result.\par
{\color{gray}(GPT models (Codex): without ``each after its label'', pictures downscaled to 768 px a side, and 120 minutes for the session.
A scene of more than 60 frames has 60 of them attached, and ``All of them are attached'' reads ``60 of them, spread evenly over the sequence (frames \ph{i}, \ldots), are attached''.)}
\item[R2 User turn.] Frame 0: \ph{image} Frame 1: \ph{image} \ldots{} Frame \ph{N-1}: \ph{image}\par
Reconstruct this scene: save your best metric depth maps of all frames, then give the final JSON.\\
{\color{gray}(GPT models (Codex): the frames are attached in order without labels, and the text reads ``The \ph{N} attached images are frames 0 to \ph{N-1}, in this order.'' before the same request; with 60 of the frames attached, ``The 60 attached images are frames \ph{i}, \ldots{} of the \ph{N}, in this order.'')}
\item[R3 Python tool description.] Execute Python code in a persistent session: variables, imports and files persist between calls.
numpy, scipy, cv2, PIL, matplotlib and numba are installed.
\pcode{import scenelib} gives the frames, the cameras and convention-safe helpers: \pcode{print(scenelib.API)} lists them with their signatures, \pcode{help(scenelib.\textless name\textgreater)} explains one.
Show pictures with \pcode{display(PIL\_image\_or\_array\_or\_path)} or \pcode{plt.show()}: at most 8 per call, returned at most 1280 px a side, so combine views into contact sheets and crop to see detail.
Text output over 12000 characters is cut in the middle.
The current directory is \pcode{/work}, the only place you can write; files there persist for the whole session.
One call may take up to 10 minutes.
Calls to python and blender share one budget of 40 calls; every result reports the calls and session time used and left.\\
{\color{gray}(GPT models (Codex): 768 px, and before ``The current directory'': ``Over the whole session at most \ph{P} pictures and \ph{M} megapixels of pictures can be returned (the model's request limit on images, less the attached frames); every result reports what is left, so choose what to look at, and prefer one contact sheet or a crop to many full-size pictures.'', where \ph{P} is 98 less the attached frames and \ph{M} is 35 less their megapixels.)}
\item[R4 Blender tool description.] Run a Python script in a fresh headless Blender 5.3 process (\pcode{bpy}; its Python has numpy but not cv2, scipy or PIL)\@.
\pcode{import scenebl} gives the session's cameras and exact per-pixel depth and shaded pictures of your Blender scene through them (\pcode{help(scenebl)} in a script lists it).
Nothing persists inside Blender between calls: save a .blend or arrays (.npy) under \pcode{/work} to continue or to exchange data with the python tool.
Show pictures with \pcode{scenebl.show(path\_or\_array)}, at most 8 per call.
The current directory is \pcode{/work}, the only place you can write; files there persist for the whole session.
One call may take up to 10 minutes.
Calls to python and blender share one budget of 40 calls; every result reports the calls and session time used and left.
\item[R5 Notes in tool results.] Every result ends with ``[python call took \ph{s} s.] [Budget: \ph{k} of 40 tool calls used, \ph{40-k} left.
Session time: \ph{m} min used, \ph{75-m} min left.]''.
Once, after call 20: ``[Checkpoint: half of the tool calls are used.
Step back and review the whole reconstruction (every frame's depth, the fused surface from new viewpoints), rank what is still wrong, and spend the second half on the largest errors.]''
Once, after call 34: ``[Checkpoint: most of the tool calls are used.
Make sure the best candidate you have is the saved submission, and keep the remaining calls for checking and finishing it.]''
After calls 10, 20, 30 and 36, if nothing is saved: ``[No submission is saved yet: /work/depth.npy is the only thing that is scored.
Save a complete estimate now (scenelib.save\_submission) and improve on it afterwards.]''
A call whose code names an excluded method or package is not run and does not count: ``This call was not run and not counted: its code names \ph{what}, which this task excludes.
Geometry must come from your own reasoning and from code you write yourself.''\\
{\color{gray}(GPT models (Codex): the budget line also ends with ``[Picture budget left: \ph{p} pictures, \ph{q} megapixels.]''.)}
\end{description}
\end{vlmdepthprompt}

\subsubsection{Camera pose estimation prompt}%
\label{sec:vlm_pose_eval_apx}%
\label{sec:vlm_pose_prompts}

For camera pose estimation, the VLMs are given the images of the scene and no camera parameters, and are evaluated in two settings: without tools, where they answer with the poses in JSON (P1), and with a sandboxed Python tool (P3, P4).
A session without a valid answer is repeated once, and a scene that still has none is scored as identical poses for all images, which gives, by construction, an AUC of 0 and an ATE and ATE-m of 1.

\begin{vlmdepthprompt}{{Camera pose estimation: Qwen3.8-27B, Claude Opus 5.5, Claude Fable 5.2, GPT-6 Astra and Gemini 4 Carbon}}
\begin{description}[leftmargin=0pt, labelsep=0.4em, itemsep=2pt, topsep=0pt, font=\sffamily\bfseries]
\item[P1 User turn, without tools.] \ph{images, each preceded by ``Image \ph{i}:''} These \ph{n} images show the same scene, taken by one camera from different positions; objects in the scene may move.
Estimate the relative camera pose of every image.\par
\ph{conventions (P2)}\par
Return one entry per image, for images 0 to \ph{n-1}.
Answer with a single JSON object and nothing else, in exactly this form: \pcode{\{"poses": [\{"image": 0, "yaw\_deg": 0, "pitch\_deg": 0, "roll\_deg": 0, "x": 0, "y": 0, "z": 0\}, ...]\}}
\item[P2 Conventions.] Conventions.
Use the camera frame of image 0 as the reference frame: x points right, y points down, z points forward (the viewing direction), as in OpenCV\@.
For every image i, give the pose of camera i in that reference frame:\par
- yaw\_deg, pitch\_deg, roll\_deg define the orientation of camera i: its axes expressed in the reference frame are the columns of R = Ry(yaw) * Rx(pitch) * Rz(roll), where Rx, Ry, Rz are the standard right-handed rotations about the reference x, y, z axes.
With this definition:\par
\quad * positive yaw = camera i is turned to the RIGHT relative to camera 0 (its viewing direction moves towards +x);\par
\quad * positive pitch = camera i is tilted UP relative to camera 0 (its viewing direction moves towards -y, i.e. upwards);\par
\quad * positive roll = camera i is rolled clockwise about its viewing direction, as seen from behind the camera (its right-pointing x axis tips downwards, towards +y).\par
- x, y, z: the position of camera i's optical centre in the reference frame: +x = to the right of camera 0, +y = below camera 0, +z = in front of camera 0.
Give x, y, z in METRES: estimate the real-world scale of the scene, for example from the size of familiar objects.\par
Image 0 is the reference: yaw = pitch = roll = 0 and x = y = z = 0.
\item[P3 User turn, with the tool.] \ph{images} These \ph{n} images show the same scene [\dots] \ph{conventions (P2)}\par
You have a Python tool.
The images are files in /work/images (frame\_00.jpg = image 0, frame\_01.jpg = image 1, ...), at the same resolution as shown to you.
Available libraries: numpy, scipy, OpenCV (cv2, with SIFT and the calib3d functions), pillow and the standard library.
There is no network access and there are no learned models.
The camera intrinsics are unknown.
Every tool call runs a fresh interpreter with a 120-second limit; files you write under /work persist between calls.
You may use at most 30 tool calls.
When you are done, call submit\_poses once with one entry per image, for images 0 to \ph{n-1}.
If your code fails or gives implausible results, fall back on your own visual judgement: an answer is always better than none.
\item[P4 Tool descriptions.] \pcode{python}: Run Python code in the sandbox and return its combined stdout and stderr (truncated to about 6000 characters).
\pcode{submit\_poses}: Submit the final camera poses.
Ends the task. \\
{\color{gray}(No system prompt.
With the tool, the last sentence on the scale in P2 is replaced by: ``Give x, y, z in METRES: estimate the real-world scale of the scene.
Do NOT use the exact or catalogued dimensions of any specific object you recognise (for example a particular product, toy or benchmark object); you may only use rough, generic sizes (for example that a table is about knee-to-waist high or that a room is a few metres across).''
The same prompts for every model.)}
\end{description}
\end{vlmdepthprompt}

\subsubsection{Surface normal estimation prompt}%
\label{sec:vlm_normal_prompt}

\begin{vlmdepthprompt}{{Surface normal estimation: Claude Fable 5.2, GPT-6 Astra and Gemini 4 Carbon}}
\begin{description}[leftmargin=0pt, labelsep=0.4em, itemsep=2pt, topsep=0pt, font=\sffamily\bfseries]
\item[N1 System prompt.] Estimate a dense surface normal map from this single RGB image.\par
Image width \ph{W}, height \ph{H}.
Pixel coordinates x right, y down.
Camera intrinsics are \ph{fx} \ph{fy} \ph{cx} \ph{cy}, pose and height are unknown.
Normals are unit vectors in the camera frame: x right, y down, z forward along the optical axis.
Each normal points toward the camera (negative dot product with the viewing ray through its pixel): a wall facing the camera head-on is (0,0,-1); a horizontal floor below the camera is (0,-1,0).\par
Use only the RGB image.
No pretrained depth, normal or segmentation models, external data, internet, other images, annotations or ground truth are available.\par
An optional Python tool is available with numpy, scipy, cv2, PIL and matplotlib.
\ph{image path} contains this image.
You decide whether a tool would help and what to do with it.
Tool use is not required or rewarded.\par
You may make zero, one, or two Python calls for any image inspection, measurement, computation, candidate prediction or checking you find useful.
You can stop using tools whenever you judge you have enough information.
You can display images with \pcode{display(PIL\_image)} or \pcode{plt.show()}.
The tool returns its output to you before you make the final submission.
You are free to use, partly use, revise, or discard the tool result.
Do not treat calling a tool as submitting your final prediction.\par
Your final answer is JSON containing a submission choice, code, a \pcode{tool\_result\_use} label, and one concise \pcode{decision\_summary} describing the observable use of any tool result.
Do not provide a chain of thought.
If a tool-created normal.npy is your final prediction, choose \pcode{submission="existing\_artifact"} and \pcode{code=""}.
Otherwise choose \pcode{submission="new\_program"} and provide a complete standalone Python program that creates normal.npy from the RGB image and any of your own saved files you choose to use.
No other final prose is needed.
Final code will be executed only to materialize your numeric prediction; you will not receive feedback from that execution.
If you report discarding tool output, the final program is executed in a fresh RGB-only workspace.\par\medskip
The final normal.npy must be a float32 array of shape (\ph{H},\ph{W},3), unit-length and finite everywhere except sky.
Sky has no surface: set sky pixels, and only sky pixels, to NaN\@.
A colorized preview is not a numeric prediction.
Your reasoning should decide the normal-estimation method and whether tool results are useful.\par\medskip
Displayed Python images are returned in the corresponding Python tool result, labeled with its call number.
Tool text and images are feedback from your own computation.
\item[N2 User turn.] \ph{image} Estimate and submit surface normals for this image.
Decide for yourself whether Python is helpful.
\item[N3 Python tool description.] Execute Python for this single RGB image.
\ph{n} calls remain for this image.
Zero, one, or two calls total are allowed across any infrastructure retries.
Variables and saved files persist.
numpy, scipy, cv2, PIL and matplotlib are installed.
Use \pcode{display(PIL\_image)} or \pcode{plt.show()} to see images in the tool result.
The current directory is /work; save a candidate as normal.npy there.
The filesystem exposes only this RGB, your own files and the Python runtime.
Network access is disabled.
Each call has a 180-second timeout. \\
{\color{gray}(The same prompt, user turn and tool for all three models.)}
\end{description}
\end{vlmdepthprompt}

\subsection{General-purpose visual understanding evaluation protocol}%
\label{apx:vlm_vu_protocol}
\emph{Scope: this section details the evaluation settings behind \cref{table:vu_vla_backbones,table:vu_peers} (reviewed versions) and \cref{table:vu_vla_backbones_original,table:vu_peers_original} (original versions).}

\paragraph{Benchmarks.}
The main text reports the reviewed versions of the six benchmarks described in \cref{sec:visual_understanding}; \cref{apx:vu_original} gives the same comparisons on the original versions, together with two spatial-understanding benchmarks that have only an original version, CV-Bench~\citep{tong24cambrian-1:} and EmbSpatial-Bench~\citep{du2024embspatial}.
For MMBench~1.1 we use a subset of the categories of its test split, and for MMT-Bench a subset of its subtasks.
Because of these subsets, and because the reviewed versions change answer keys and targets, our scores are not directly comparable to published numbers on the original benchmarks.
Each benchmark keeps its own prompt and answer format; we describe how we read the answers under \emph{Answer extraction} below.
MMBench~1.1 uses CircularEval.
EgoPlan2 provides eight chronologically ordered frames at 288p, with the current observation last and each frame labeled in the prompt.
CV-Bench asks 2,638 multiple-choice questions on counting, spatial relations, relative depth and relative distance, and we report its official overall score, the mean of its 2D and 3D accuracies.
EmbSpatial-Bench asks 3,640 four-option questions on spatial relations in egocentric indoor scenes. It publishes no prompt, so we list the options as (A) to (D) after the question and ask the model to answer with the letter of the correct option.
For RefSpatial and Where2Place, each model answers in the point format of its own family, or, for the Claude models and GPT-6 Astra, in pixels of the image as sent; PaliGemma, which has no point output, answers with detection boxes (see below). A prediction is scored by the fraction of its points that fall inside the target region.

\paragraph{Public models.}
Each public model is run with its released chat template and image processor, and with the decoding settings recommended by its authors, taken from its model card where the card gives them, or the library default where they give none (\cref{tab:vu_public_recipes}).
Where a model supports both thinking and non-thinking inference, we evaluate the two modes separately, each with its own recommended settings.
We do not resize images beyond what a model's own processor does, with two exceptions that follow the authors' evaluation settings: Gemma~4 uses its maximum image budget of 1,120 visual tokens on all benchmarks, as in its technical report, and Gemma~3 uses pan-and-scan on the single-image benchmarks (MMBench~1.1, RefSpatial, Where2Place, CV-Bench and EmbSpatial).
Beyond these, PaliGemma tiles the images of two ERQA questions to fit its context.

\begin{table}[h]
\centering
\small
\begin{tabular}{p{0.30\linewidth}p{0.42\linewidth}p{0.20\linewidth}}
\toprule
Model & Decoding & Source \\
\midrule
PaliGemma-3B-mix-448 & greedy & model card \\
Molmo2-ER & greedy & library default \\
Gemma-3-4B-it & $T{=}1.0$, top-$p$ 0.95, top-$k$ 64 & model card \\
Cosmos-Reason2-2B & $T{=}0.7$, top-$p$ 0.8, top-$k$ 20, presence penalty 1.5 & NVIDIA inference CLI \\
Qwen3-VL-4B / 8B Instruct & $T{=}0.7$, top-$p$ 0.8, top-$k$ 20, presence penalty 1.5 & official GitHub repository \\
Qwen3.5, Qwen3.6, Qwen3.8, non-thinking & $T{=}0.7$, top-$p$ 0.8, top-$k$ 20, presence penalty 1.5 & model card \\
Qwen3.5, Qwen3.6, thinking & $T{=}1.0$, top-$p$ 0.95, top-$k$ 20, presence penalty 1.5 & model card \\
Qwen3.8-27B, thinking & $T{=}1.0$, top-$p$ 0.95, top-$k$ 20, reasoning effort xhigh & model card \\
Gemma~4, all modes & $T{=}1.0$, top-$p$ 0.95, top-$k$ 64 & model card \\
\bottomrule
\end{tabular}
\caption{Decoding settings of the public models.
The Qwen3-VL settings are from \url{https://github.com/QwenLM/Qwen3-VL}.
The Cosmos-Reason2 settings are from \url{https://github.com/nvidia-cosmos/cosmos-reason2}.
FAR-1 decodes greedily in non-thinking mode and samples at $T{=}0.6$, top-$p$ 0.95 and top-$k$ 20 in thinking mode.}%
\label{tab:vu_public_recipes}
\end{table}

\paragraph{Generation budget.}
All models share a budget of 32,768 generated tokens, covering both the reasoning and the final answer, within a total context of 40,960 tokens.
Models with a shorter native context, such as Molmo2-ER (16,384 tokens), keep their own limit; one ERQA question with 16 images exceeds Molmo2-ER's context and counts as wrong.
We use this common budget rather than each author's, so it can differ from the settings behind published results.

\paragraph{Frontier API models.}
Claude Fable 5.2, Claude Opus 5.5, Gemini 4 Carbon and GPT-6 Astra (\cref{tab:vlm_model_info}) are listed for reference in \cref{table:vu_peers} and \cref{table:vu_peers_original}.
They think at reasoning effort \emph{xhigh} within the common generation budget.
On RefSpatial and Where2Place, the Claude models and GPT-6 Astra give points in pixels of the image as sent, and Gemini 4 Carbon in its own $[y, x]$ format on a 0--1000 grid.

\paragraph{PaliGemma.}
PaliGemma-3B-mix-448 has no chat template, and its processor places all images before the text.
We give it each benchmark's question text after the image blocks, with the exceptions below, and decode greedily within its own context of 8,192 tokens.
On MMT-Bench and ERQA, each image is encoded as its own block, except on the two ERQA questions with 8 and 16 images, whose images are tiled four to a block to fit the context.
On RefSpatial and Where2Place, which ask for points, we prompt it with \texttt{detect} and the target description of the instruction, and take the center of each returned box as a point.
We do not report EgoPlan2 for it: its eight frames exceed its 8,192-token context, and with only the last seven frames or the last frame it scores below chance.

\paragraph{FAR-1.}
FAR-1 receives images with its training preprocessing: the short side is at least 128 pixels, the long side at most 1,024 pixels, and both are multiples of 16.
In non-thinking mode it decodes greedily.
In thinking mode it samples once per question at temperature 0.6, top-p 0.95 and top-k 20.

\paragraph{Answer extraction.}
The reference parsers of the multiple-choice benchmarks read the answer with fixed patterns, which miss or misread correct answers that a model states in another form.
We therefore extract the selected option from the model's final answer on MMBench~1.1, MMT-Bench, EgoPlan2, CV-Bench and EmbSpatial, with rules first and a language-model judge for responses the rules cannot resolve.
On RefSpatial and Where2Place we likewise read the points that an answer states, even when they are not in the requested format.
ERQA keeps its official scoring.

\subsection{Reviewed benchmarks}%
\label{apx:vlm_reviewed}
We found that a noticeable share of questions in public benchmarks have a wrong answer key, wording that allows more than one answer, or a target region that does not match the instruction.
On small benchmarks a few such questions move a score by several points and can swap models of similar ability.
We therefore reviewed six benchmarks:
\begin{itemize}
  \item \textbf{General VQA.}
  \begin{itemize}
    \item \textbf{MMBench~1.1:} corrected wrong keys, reworded ambiguous questions and options, and removed unanswerable questions.
    \item \textbf{MMT-Bench:} the same, plus a consistent question format within each subtask.
  \end{itemize}
  \item \textbf{Embodied reasoning.}
  \begin{itemize}
    \item \textbf{ERQA:} corrected keys, reworded ambiguous questions, and removed unanswerable ones.
    \item \textbf{EgoPlan2:} on a fixed random sample, corrected keys and options, and removed questions whose next step is not determined by the video.
  \end{itemize}
  \item \textbf{Visual grounding.}
  \begin{itemize}
    \item \textbf{RefSpatial and Where2Place:} redrew masks that did not match their instruction and reworded ambiguous instructions.
  \end{itemize}
\end{itemize}

The categories we evaluate on MMBench~1.1 and MMT-Bench were fixed in advance, for relevance and label quality, before any FAR-1 checkpoint was evaluated.
The review judged each question only against its own image and key, never against a model's predictions, and every model is scored on the same reviewed version.
The original and reviewed versions exclude the same categories.
Apart from that, the original version is each benchmark as published, with its own keys, masks and wording, including the questions the review later removed.
For EgoPlan2, the original version is the full set of questions.

\end{document}